\documentclass[10pt,twocolumn,letterpaper]{article}
\usepackage[pagenumbers]{cvpr}
\usepackage{cuted} %

\usepackage{currfile} %

\usepackage{caption} %

\ifdefined\pdfsuppressptexinfo\pdfsuppressptexinfo=-1\fi %
\usepackage{booktabs}
\usepackage{array}
\usepackage{multirow}
\usepackage{enumitem}
\usepackage{graphicx}
\usepackage{amsmath}
\definecolor{cvprblue}{rgb}{0.21,0.49,0.74}
\usepackage[pagebackref,breaklinks,colorlinks,allcolors=cvprblue]{hyperref}
\newcommand{\AbDraws}{20,000}

\newcommand{\AbExclGr}{8}
\newcommand{\AbGrHiTOne}{0.22}
\newcommand{\AbGrHiTTwo}{1.20}
\newcommand{\AbGrLoTOne}{0.04}
\newcommand{\AbGrLoTTwo}{0.88}
\newcommand{\AbGrMOneQFive}{1.09}
\newcommand{\AbGrMOneQOne}{\ensuremath{-}1.48}
\newcommand{\AbGrTOne}{0.13}
\newcommand{\AbGrTTwo}{1.04}

\newcommand{\AbMaxBa}{0.45}
\newcommand{\AbMaxGr}{2.77}
\newcommand{\AbMaxNo}{0.45}
\newcommand{\AbMinBa}{0.17}
\newcommand{\AbMinGr}{2.56}
\newcommand{\AbMinNo}{0.38}

\newcommand{\AbValidGr}{12,156}

\newcommand{\AcDropFourB}{0.46}

\newcommand{\AcShamFourB}{0.61}
\newcommand{\AggHiMacro}{0.154}
\newcommand{\AggHiPooled}{0.279}
\newcommand{\AggLoMacro}{\ensuremath{-}0.104}
\newcommand{\AggLoPooled}{\ensuremath{-}0.012}
\newcommand{\AggMacro}{0.025}
\newcommand{\AggPooled}{0.122}

\newcommand{\AthreeMaxGr}{2.43}

\newcommand{\AthreeMinGr}{2.32}
\newcommand{\AugBadConst}{1.6}
\newcommand{\AugBadMae}{18}
\newcommand{\AugBadUd}{2}

\newcommand{\AugBetaAGr}{0.91}

\newcommand{\AugBetaAUd}{0.27}
\newcommand{\AugBetaBBa}{0.01}
\newcommand{\AugBetaBGr}{0.09}

\newcommand{\AugBetaBNo}{0.11}
\newcommand{\AugBetaBUd}{\ensuremath{-}0.01}

\newcommand{\AugDMaeGr}{0.14}

\newcommand{\AugDMaeHiGr}{0.16}

\newcommand{\AugDMaeLoGr}{0.12}

\newcommand{\AugFoldsUd}{6}
\newcommand{\AugMaeABa}{0.45}
\newcommand{\AugMaeAGr}{1.39}

\newcommand{\AugMaeANo}{0.52}
\newcommand{\AugMaeAUd}{0.79}
\newcommand{\AugMaeBBa}{0.43}
\newcommand{\AugMaeBGr}{1.53}

\newcommand{\AugMaeBNo}{0.59}
\newcommand{\AugMaeBUd}{0.86}

\newcommand{\AugQAugGr}{78.2}

\newcommand{\AugQAugHiGr}{80.0}

\newcommand{\AugQAugLoGr}{76.4}

\newcommand{\AugQAugNo}{27.5}

\newcommand{\AugQNoaugGr}{88.7}

\newcommand{\AugQNoaugNo}{51.2}

\newcommand{\BoneBetaFull}{1.41}
\newcommand{\BoneBetaFullHi}{1.46}
\newcommand{\BoneBetaFullLo}{1.37}
\newcommand{\BoneBetaTwin}{2.58}
\newcommand{\BoneBetaTwinHi}{2.68}
\newcommand{\BoneBetaTwinLo}{2.48}
\newcommand{\BoneDTwin}{11.8}
\newcommand{\BoneDTwinHi}{12.0}
\newcommand{\BoneDTwinLo}{11.5}
\newcommand{\BoneDropFull}{3.1}
\newcommand{\BoneDropHiFull}{3.2}
\newcommand{\BoneDropHiTwin}{4.7}
\newcommand{\BoneDropLoFull}{3.0}
\newcommand{\BoneDropLoTwin}{4.2}
\newcommand{\BoneDropTwin}{4.4}
\newcommand{\BoneExcl}{23}
\newcommand{\BoneMaeConst}{32.9}
\newcommand{\BoneMaeFull}{8.8}
\newcommand{\BoneMaeTwin}{20.5}
\newcommand{\BoneN}{14,013}
\newcommand{\BoneNFemale}{6,419}
\newcommand{\BoneNMale}{7,594}
\newcommand{\BoneOneBetaFull}{0.23}
\newcommand{\BoneOneBetaTwin}{\ensuremath{-}0.03}
\newcommand{\BoneOneMaeFull}{11.9}
\newcommand{\BoneOneMaeTwin}{25.0}
\newcommand{\BoneOneQTwin}{37.9}
\newcommand{\BoneOneQTwinHi}{39.4}
\newcommand{\BoneOneQTwinLo}{36.5}
\newcommand{\BoneQFile}{16.1}
\newcommand{\BoneQFileHi}{17.2}
\newcommand{\BoneQFileLo}{15.0}

\newcommand{\BoneQFrac}{0.1}

\newcommand{\BoneQNat}{29.8}

\newcommand{\BoneQShape}{4.2}

\newcommand{\BoneQTwin}{51.3}
\newcommand{\BoneQTwinFemale}{45.4}
\newcommand{\BoneQTwinFemaleHi}{47.3}
\newcommand{\BoneQTwinFemaleLo}{43.5}
\newcommand{\BoneQTwinHi}{52.5}
\newcommand{\BoneQTwinLo}{50.2}
\newcommand{\BoneQTwinMale}{55.7}
\newcommand{\BoneQTwinMaleHi}{57.1}
\newcommand{\BoneQTwinMaleLo}{54.2}
\newcommand{\BoneRelN}{14,036}

\newcommand{\BoneTwinOverNat}{21.5}
\newcommand{\BoneTwinOverNatHi}{23.1}
\newcommand{\BoneTwinOverNatLo}{20.0}

\newcommand{\CayBetaBaMr}{0.04}
\newcommand{\CayBetaBaUn}{0.16}

\newcommand{\CayBetaNoMr}{0.13}
\newcommand{\CayBetaNoUn}{0.13}

\newcommand{\CayMaeBaMr}{0.34}
\newcommand{\CayMaeBaUn}{0.40}

\newcommand{\CayMaeNoMr}{0.76}
\newcommand{\CayMaeNoUn}{0.73}
\newcommand{\CayMaeResBa}{0.34}
\newcommand{\CayMaeResNo}{0.48}

\newcommand{\CayResBetaBa}{\ensuremath{-}0.13}

\newcommand{\CayResBetaNo}{0.15}
\newcommand{\CellsBa}{15}
\newcommand{\CellsUe}{15}
\newcommand{\CfBetaAUd}{0.49}

\newcommand{\CfBetaCfUd}{0.39}

\newcommand{\CfCorrA}{0.20}
\newcommand{\CfCorrCf}{0.36}

\newcommand{\CfDGcUe}{0.10}

\newcommand{\CfGcAUd}{0.12}
\newcommand{\CfGcAUe}{0.65}
\newcommand{\CfGcCfUd}{0.60}
\newcommand{\CfGcCfUe}{0.75}

\newcommand{\CfRefUd}{0.43}

\newcommand{\CfSeedDHiOneOhOne}{+0.36}
\newcommand{\CfSeedDHiThirteen}{+0.18}
\newcommand{\CfSeedDHiThirtySeven}{+0.27}
\newcommand{\CfSeedDLoOneOhOne}{\ensuremath{-}0.16}
\newcommand{\CfSeedDLoThirteen}{\ensuremath{-}0.11}
\newcommand{\CfSeedDLoThirtySeven}{+0.05}
\newcommand{\CfSeedDOneOhOne}{+0.15}
\newcommand{\CfSeedDThirteen}{\ensuremath{-}0.002}
\newcommand{\CfSeedDThirtySeven}{+0.18}
\newcommand{\CfSeedSig}{one}

\newcommand{\CfsBetaUd}{\ensuremath{-}0.06}

\newcommand{\CfxGateDiscs}{51}
\newcommand{\CfxGateIn}{0.95}
\newcommand{\CfxGateInHi}{1.02}
\newcommand{\CfxGateInLo}{0.88}
\newcommand{\CfxGateIns}{0.88}
\newcommand{\CfxGateInsHi}{0.98}
\newcommand{\CfxGateInsLo}{0.76}
\newcommand{\CfxInA}{0.17}
\newcommand{\CfxInAF}{0.16}
\newcommand{\CfxInAHi}{0.25}
\newcommand{\CfxInAL}{0.23}
\newcommand{\CfxInALo}{0.11}

\newcommand{\CfxInCs}{0.97}
\newcommand{\CfxInCsHi}{1.09}
\newcommand{\CfxInCsLo}{0.84}
\newcommand{\CfxInD}{0.06}
\newcommand{\CfxInDHi}{0.11}

\newcommand{\CfxInDLo}{0.004}

\newcommand{\CfxInP}{0.13}
\newcommand{\CfxInPD}{\ensuremath{-}0.04}
\newcommand{\CfxInPDHi}{\ensuremath{-}0.02}
\newcommand{\CfxInPDLo}{\ensuremath{-}0.08}

\newcommand{\CfxInsA}{0.76}
\newcommand{\CfxInsAF}{0.55}
\newcommand{\CfxInsAHi}{0.89}
\newcommand{\CfxInsAL}{0.81}
\newcommand{\CfxInsALo}{0.58}

\newcommand{\CfxInsD}{0.04}
\newcommand{\CfxInsDHi}{0.24}
\newcommand{\CfxInsDLo}{\ensuremath{-}0.17}

\newcommand{\CfxInsP}{0.83}
\newcommand{\CfxInsPD}{0.07}
\newcommand{\CfxInsPDHi}{0.23}
\newcommand{\CfxInsPDLo}{\ensuremath{-}0.05}

\newcommand{\CombBeyondAlone}{14}

\newcommand{\ConstMaeBa}{1.26}

\newcommand{\CsTwoBGammaC}{0.12}
\newcommand{\CsTwoBGammaCHi}{0.62}
\newcommand{\CsTwoBGammaCLo}{\ensuremath{-}0.35}

\newcommand{\CsTwoBMaeNative}{1.81}
\newcommand{\CsTwoBMaeTwo}{5.79}

\newcommand{\CsTwoMaeNative}{2.72}
\newcommand{\CsTwoMaeTwo}{5.73}

\newcommand{\CstrdLossEightB}{2.07}

\newcommand{\CstrdMaeB}{2.54}

\newcommand{\CstrdSlopeB}{0.88}

\newcommand{\CstrdSlopeHiB}{1.06}

\newcommand{\CstrdSlopeLoB}{0.72}
\newcommand{\CueBaAgeCorr}{\ensuremath{-}0.87}

\newcommand{\CueBaPairs}{206}
\newcommand{\CueBaSameSource}{96}
\newcommand{\CueBaSameSourceN}{197}

\newcommand{\CueBaSources}{9}

\newcommand{\CueEqCtrlShareGr}{15.2}

\newcommand{\CueEqCtrlWoutGr}{0.13}

\newcommand{\CueEqDropDinoGr}{33.4}
\newcommand{\CueEqDropGr}{34.2}
\newcommand{\CueEqDropHiDinoGr}{41.5}
\newcommand{\CueEqDropHiGr}{42.7}

\newcommand{\CueEqDropLoDinoGr}{24.8}
\newcommand{\CueEqDropLoGr}{25.9}

\newcommand{\CueEqPairsGr}{1,500}
\newcommand{\CueEqPairsNo}{238}

\newcommand{\CueEqShareGr}{43.1}

\newcommand{\CueEqShareNo}{2.4}

\newcommand{\CuePairsGr}{1,500}
\newcommand{\CuePairsNo}{655}

\newcommand{\CueResEqShareSixHundred}{36.8}
\newcommand{\CueResEqShareTwoTwoFour}{44.0}

\newcommand{\CueResShareSixHundred}{66.3}
\newcommand{\CueResShareTwoTwoFour}{80.3}

\newcommand{\DbBetaAGr}{0.91}
\newcommand{\DbBetaGr}{0.96}
\newcommand{\DbHGr}{+0.044}
\newcommand{\DbHGrHi}{+0.066}
\newcommand{\DbHGrLo}{+0.022}
\newcommand{\DinoLowMaeBa}{0.47}
\newcommand{\DinoLowMaeGr}{1.38}
\newcommand{\DinoLowMaeNo}{0.47}
\newcommand{\DinoLowMaeUd}{0.65}
\newcommand{\DinoLowMaeUe}{1.06}
\newcommand{\DinoMaeBa}{0.47}
\newcommand{\DinoMainMaeBa}{0.68}
\newcommand{\DinoMainMaeGr}{1.63}
\newcommand{\DinoMainMaeNo}{0.61}

\newcommand{\DtGrBetaMAug}{0.91}
\newcommand{\DtGrBetaMVal}{0.94}
\newcommand{\DtGrBetaSeven}{0.73}
\newcommand{\DtGrBetaThirteen}{0.74}
\newcommand{\DtGrImages}{8,875}
\newcommand{\DtGrIntMax}{0.43}
\newcommand{\DtGrIntMin}{0.33}
\newcommand{\DtGrMaeDiff}{0.026}
\newcommand{\DtGrMaeDiffHi}{0.047}
\newcommand{\DtGrMaeDiffLo}{0.005}
\newcommand{\DtGrSevenAugEight}{\ensuremath{-}0.140}
\newcommand{\DtGrSevenAugEightHi}{\ensuremath{-}0.114}
\newcommand{\DtGrSevenAugEightLo}{\ensuremath{-}0.167}
\newcommand{\DtGrSevenAugInt}{\ensuremath{-}0.345}
\newcommand{\DtGrSevenAugIntHi}{\ensuremath{-}0.318}
\newcommand{\DtGrSevenAugIntLo}{\ensuremath{-}0.372}
\newcommand{\DtGrSevenAugOne}{0.205}
\newcommand{\DtGrSevenAugOneHi}{0.231}
\newcommand{\DtGrSevenAugOneLo}{0.179}
\newcommand{\DtGrSevenLeadEight}{0.227}
\newcommand{\DtGrSevenMae}{1.59}
\newcommand{\DtGrSevenValEight}{\ensuremath{-}0.227}
\newcommand{\DtGrSevenValEightHi}{\ensuremath{-}0.200}
\newcommand{\DtGrSevenValEightLo}{\ensuremath{-}0.254}
\newcommand{\DtGrSevenValInt}{\ensuremath{-}0.427}
\newcommand{\DtGrSevenValIntHi}{\ensuremath{-}0.399}
\newcommand{\DtGrSevenValIntLo}{\ensuremath{-}0.453}
\newcommand{\DtGrSevenValOne}{0.199}
\newcommand{\DtGrSevenValOneHi}{0.225}
\newcommand{\DtGrSevenValOneLo}{0.174}
\newcommand{\DtGrThirteenAugEight}{\ensuremath{-}0.156}
\newcommand{\DtGrThirteenAugEightHi}{\ensuremath{-}0.129}
\newcommand{\DtGrThirteenAugEightLo}{\ensuremath{-}0.183}
\newcommand{\DtGrThirteenAugInt}{\ensuremath{-}0.335}
\newcommand{\DtGrThirteenAugIntHi}{\ensuremath{-}0.306}
\newcommand{\DtGrThirteenAugIntLo}{\ensuremath{-}0.363}
\newcommand{\DtGrThirteenAugOne}{0.179}
\newcommand{\DtGrThirteenAugOneHi}{0.203}
\newcommand{\DtGrThirteenAugOneLo}{0.155}
\newcommand{\DtGrThirteenValEight}{\ensuremath{-}0.243}
\newcommand{\DtGrThirteenValEightHi}{\ensuremath{-}0.215}
\newcommand{\DtGrThirteenValEightLo}{\ensuremath{-}0.271}
\newcommand{\DtGrThirteenValInt}{\ensuremath{-}0.417}
\newcommand{\DtGrThirteenValIntHi}{\ensuremath{-}0.387}
\newcommand{\DtGrThirteenValIntLo}{\ensuremath{-}0.446}
\newcommand{\DtGrThirteenValOne}{0.173}
\newcommand{\DtGrThirteenValOneHi}{0.198}
\newcommand{\DtGrThirteenValOneLo}{0.149}
\newcommand{\FdAddBa}{\ensuremath{-}0.042}

\newcommand{\FdAddHiBa}{\ensuremath{-}0.003}
\newcommand{\FdAddHiNo}{+0.014}
\newcommand{\FdAddLoBa}{\ensuremath{-}0.086}
\newcommand{\FdAddLoNo}{\ensuremath{-}0.002}
\newcommand{\FdAddNo}{+0.006}

\newcommand{\FdNatAddBa}{+0.004}
\newcommand{\FdNatAddHiBa}{+0.011}
\newcommand{\FdNatAddHiNo}{\ensuremath{-}0.009}
\newcommand{\FdNatAddLoBa}{+0.0002}
\newcommand{\FdNatAddLoNo}{\ensuremath{-}0.059}
\newcommand{\FdNatAddNo}{\ensuremath{-}0.034}

\newcommand{\FileDBaDino}{0.26}
\newcommand{\FileDBaPOne}{0.14}

\newcommand{\FileDHiBaDino}{0.49}
\newcommand{\FileDHiBaPOne}{0.36}

\newcommand{\FileDLoBaDino}{\ensuremath{-}0.08}
\newcommand{\FileDLoBaPOne}{\ensuremath{-}0.13}

\newcommand{\FileMaeBa}{0.73}

\newcommand{\FrameN}{166}

\newcommand{\GenIpDiscs}{20}
\newcommand{\GenIpImages}{50}
\newcommand{\GenIpMax}{21}
\newcommand{\GenLocDMax}{15}
\newcommand{\GenLocDMin}{4}
\newcommand{\GenLocMax}{2}

\newcommand{\GenQwDiscs}{8}
\newcommand{\GenQwImages}{20}
\newcommand{\GenQwMax}{13}
\newcommand{\GenQwPeakMax}{15.4}
\newcommand{\GenQwPeakMin}{5.6}

\newcommand{\GeoQ}{55.2}
\newcommand{\GeoQHi}{77.8}
\newcommand{\GeoQLo}{32.7}
\newcommand{\GrFlatPadDino}{0.43}
\newcommand{\GrFlatPadHiDino}{0.44}
\newcommand{\GrFlatPadHiMOne}{0.21}
\newcommand{\GrFlatPadLoDino}{0.42}
\newcommand{\GrFlatPadLoMOne}{0.19}
\newcommand{\GrFlatPadMOne}{0.20}
\newcommand{\GrMOneMae}{1.40}

\newcommand{\GrPadDino}{0.81}
\newcommand{\GrPadMOne}{0.94}
\newcommand{\GrRtDino}{0.06}

\newcommand{\GrRtMOne}{\ensuremath{-}0.09}
\newcommand{\HolmBaImage}{7}
\newcommand{\HolmBaUnit}{1}
\newcommand{\HolmCells}{15}
\newcommand{\HolmPairTests}{54}
\newcommand{\HolmPairs}{8}

\newcommand{\HrBetaFullSixHundredGr}{0.68}

\newcommand{\HrBetaFullTwoTwoFourGr}{0.94}

\newcommand{\HrBetaTwinSixHundredGr}{1.03}

\newcommand{\HrDFullFourFourEightUd}{0.15}

\newcommand{\HrDFullHiFourFourEightUd}{0.29}

\newcommand{\HrDFullLoFourFourEightUd}{0.01}

\newcommand{\HrDqFourFourEightUd}{18.4}

\newcommand{\HrDqHiFourFourEightUd}{37.5}

\newcommand{\HrDqLoFourFourEightUd}{\ensuremath{-}0.3}

\newcommand{\HrMaeFullFourFourEightGr}{1.41}
\newcommand{\HrMaeFullFourFourEightUd}{0.66}
\newcommand{\HrMaeFullSixHundredGr}{1.41}

\newcommand{\HrMaeFullTwoTwoFourUd}{0.80}

\newcommand{\HrQFourFourEightGr}{87.6}
\newcommand{\HrQFourFourEightUd}{51.7}

\newcommand{\HrQHiFourFourEightUd}{62.6}

\newcommand{\HrQLoFourFourEightUd}{39.6}

\newcommand{\HrQSixHundredGr}{86.3}

\newcommand{\HrcBetaTwinTwoTwoFourGr}{1.16}

\newcommand{\HsDgMax}{0.05}
\newcommand{\HsDgMin}{\ensuremath{-}0.04}
\newcommand{\HsPairs}{66}

\newcommand{\HsShareMax}{78}
\newcommand{\HsShareMin}{60}
\newcommand{\HsTauMin}{0.71}
\newcommand{\JackBaPairs}{2}
\newcommand{\JackBaQFile}{61.2}
\newcommand{\JackBaQFileHi}{83.5}
\newcommand{\JackBaQFileLo}{38.9}
\newcommand{\JackBaQTwin}{58.3}
\newcommand{\JackBaQTwinHi}{77.1}
\newcommand{\JackBaQTwinLo}{39.4}
\newcommand{\JackFGammaC}{0.68}
\newcommand{\JackFGammaCHi}{1.29}
\newcommand{\JackFGammaCLo}{0.06}
\newcommand{\JackUdQTwin}{71.1}
\newcommand{\JackUdQTwinHi}{92.9}
\newcommand{\JackUdQTwinLo}{49.2}

\newcommand{\LabAbsSum}{10}

\newcommand{\LabChanged}{9}
\newcommand{\LabDeltaMae}{0.100}
\newcommand{\LabTotal}{64}

\newcommand{\LadQNoFrac}{29.5}

\newcommand{\LadQNoNat}{62.3}

\newcommand{\LadQUdNat}{\ensuremath{-}5.3}

\newcommand{\LnCvAdv}{25}
\newcommand{\LnCvAll}{36}
\newcommand{\LnCvNeeded}{16.5}
\newcommand{\LotoDropMax}{4.01}
\newcommand{\LotoDropMin}{2.74}
\newcommand{\LotoGammaCMax}{0.89}
\newcommand{\LotoGammaCMin}{0.52}
\newcommand{\LowCorrF}{0.08}
\newcommand{\LowCorrL}{0.29}
\newcommand{\LowDGc}{\ensuremath{-}0.07}
\newcommand{\LowDGcHi}{0.04}
\newcommand{\LowDGcLo}{\ensuremath{-}0.17}

\newcommand{\LrEndBa}{14}
\newcommand{\LrEndUe}{13}

\newcommand{\LrrRecipe}{0.0004}
\newcommand{\LrrRecipeHi}{0.028}
\newcommand{\LrrRecipeLo}{\ensuremath{-}0.028}
\newcommand{\LrrRowAugEight}{\ensuremath{-}0.340}
\newcommand{\LrrRowAugEightHi}{\ensuremath{-}0.322}
\newcommand{\LrrRowAugEightLo}{\ensuremath{-}0.357}
\newcommand{\LrrRowAugInt}{\ensuremath{-}0.335}
\newcommand{\LrrRowAugIntHi}{\ensuremath{-}0.313}
\newcommand{\LrrRowAugIntLo}{\ensuremath{-}0.356}
\newcommand{\LrrRowAugOne}{\ensuremath{-}0.005}
\newcommand{\LrrRowAugOneHi}{0.012}
\newcommand{\LrrRowAugOneLo}{\ensuremath{-}0.023}
\newcommand{\LrrRowValEight}{\ensuremath{-}0.427}
\newcommand{\LrrRowValEightHi}{\ensuremath{-}0.407}
\newcommand{\LrrRowValEightLo}{\ensuremath{-}0.446}
\newcommand{\LrrRowValInt}{\ensuremath{-}0.416}
\newcommand{\LrrRowValIntHi}{\ensuremath{-}0.393}
\newcommand{\LrrRowValIntLo}{\ensuremath{-}0.439}
\newcommand{\LrrRowValOne}{\ensuremath{-}0.010}
\newcommand{\LrrRowValOneHi}{0.007}
\newcommand{\LrrRowValOneLo}{\ensuremath{-}0.028}

\newcommand{\MoenMseOne}{2.99}
\newcommand{\MoenMsePair}{2.65}
\newcommand{\MoenPairs}{164}
\newcommand{\MseGrOne}{3.47}
\newcommand{\MseGrPair}{3.17}
\newcommand{\MsePairsN}{4,109}

\newcommand{\NestChanged}{10}
\newcommand{\NestShift}{0.11}
\newcommand{\NestSlots}{56}

\newcommand{\NorthGroupsTwo}{4}

\newcommand{\NorthRelN}{660}

\newcommand{\NorthRhoMax}{0.90}
\newcommand{\NorthRhoMin}{0.81}

\newcommand{\OnAbAGr}{2.71}
\newcommand{\OnAbGr}{2.24}
\newcommand{\OnAbGrHi}{2.36}
\newcommand{\OnAbGrLo}{2.10}
\newcommand{\OnDGamma}{\ensuremath{-}0.02}
\newcommand{\OnDGammaHi}{0.02}
\newcommand{\OnDGammaLo}{\ensuremath{-}0.06}

\newcommand{\OnGamma}{0.20}
\newcommand{\OnGammaA}{0.22}
\newcommand{\OnMaeAUd}{0.79}
\newcommand{\OnMaeUd}{0.67}

\newcommand{\PlDGc}{0.03}
\newcommand{\PlDGcHi}{0.10}
\newcommand{\PlDGcLo}{\ensuremath{-}0.09}
\newcommand{\PlDropFour}{3.50}
\newcommand{\PlFDGc}{0.07}
\newcommand{\PlFDGcHi}{0.13}
\newcommand{\PlFDGcLo}{0.01}
\newcommand{\PlFGcA}{0.68}

\newcommand{\PlFGcP}{0.75}

\newcommand{\PlGc}{0.68}
\newcommand{\PlGcHi}{1.03}
\newcommand{\PlGcLo}{0.17}
\newcommand{\PlMae}{0.96}

\newcommand{\PlShamFour}{0.38}
\newcommand{\PmMacroMFive}{98.89}
\newcommand{\PmMacroMOne}{96.70}
\newcommand{\PmPooledMFive}{98.96}
\newcommand{\PmPooledMOne}{99.05}
\newcommand{\ProtBeyond}{12}

\newcommand{\ProtPairs}{19}

\newcommand{\RenderBgMax}{0.09}

\newcommand{\RenderPadScaleMax}{0.009}
\newcommand{\RenderRoundtripMax}{0.022}

\newcommand{\ResImageBa}{7}

\newcommand{\ResImageUd}{1}
\newcommand{\ResPairsBa}{10}
\newcommand{\ResPairsGr}{10}
\newcommand{\ResPairsNo}{10}
\newcommand{\ResPairsUd}{3}
\newcommand{\ResUnitBa}{3}
\newcommand{\ResUnitGr}{8}
\newcommand{\ResUnitNo}{7}
\newcommand{\ResUnitUd}{2}
\newcommand{\RhoBa}{0.72}
\newcommand{\RhoHiBa}{0.85}
\newcommand{\RhoHiNo}{0.85}
\newcommand{\RhoLoBa}{0.47}
\newcommand{\RhoLoNo}{0.78}
\newcommand{\RhoNo}{0.82}
\newcommand{\RnBiasAGr}{2.71}
\newcommand{\RnBiasRGr}{2.11}
\newcommand{\RnBiasRGrHi}{2.23}
\newcommand{\RnBiasRGrLo}{1.99}
\newcommand{\RnDinoQMax}{107.1}
\newcommand{\RnDinoQMin}{92.9}

\newcommand{\RnGammaCAUe}{0.75}
\newcommand{\RnGammaCDUe}{\ensuremath{-}0.11}
\newcommand{\RnGammaCDUeHi}{0.18}
\newcommand{\RnGammaCDUeLo}{\ensuremath{-}0.31}
\newcommand{\RnGammaCRUe}{0.64}

\newcommand{\RnMaeAGr}{1.39}
\newcommand{\RnMaeRGr}{1.49}
\newcommand{\RnQBa}{90.3}

\newcommand{\RnQUd}{108.0}

\newcommand{\RtNegN}{8}
\newcommand{\RtNegSizeBelow}{6}

\newcommand{\RtPosMax}{0.07}
\newcommand{\RtPosN}{7}

\newcommand{\RtPosSizeMax}{1.04}
\newcommand{\RtPosSizeMin}{0.07}

\newcommand{\ScaleBetaHiNoMFive}{\ensuremath{-}0.09}
\newcommand{\ScaleBetaHiNoMOne}{0.12}

\newcommand{\ScaleBetaLoNoMFive}{\ensuremath{-}0.11}
\newcommand{\ScaleBetaLoNoMOne}{0.09}

\newcommand{\ScaleBetaNoMFive}{\ensuremath{-}0.10}
\newcommand{\ScaleBetaNoMOne}{0.10}

\newcommand{\ScaleCells}{17}

\newcommand{\ScaleGrDinoMOneEight}{\ensuremath{-}0.243}
\newcommand{\ScaleGrDinoMOneHiEight}{\ensuremath{-}0.215}
\newcommand{\ScaleGrDinoMOneHiOne}{0.198}
\newcommand{\ScaleGrDinoMOneLoEight}{\ensuremath{-}0.271}
\newcommand{\ScaleGrDinoMOneLoOne}{0.149}
\newcommand{\ScaleGrDinoMOneOne}{0.173}
\newcommand{\ScaleGrFolds}{5}
\newcommand{\ScaleGrRepEight}{0.156}

\newcommand{\ScaleGrRepOne}{0.179}

\newcommand{\ScaleGrRevFolds}{4}
\newcommand{\ScaleMaeGrDinoEight}{2.31}
\newcommand{\ScaleMaeGrDinoOne}{1.57}
\newcommand{\ScaleMaeGrMOneEight}{2.55}

\newcommand{\ScaleNegKept}{3}
\newcommand{\ScaleNoMOneMFiveEight}{0.071}
\newcommand{\ScaleNoMOneMFiveHiEight}{0.122}
\newcommand{\ScaleNoMOneMFiveHiOne}{0.039}
\newcommand{\ScaleNoMOneMFiveLoEight}{0.021}
\newcommand{\ScaleNoMOneMFiveLoOne}{\ensuremath{-}0.020}
\newcommand{\ScaleNoMOneMFiveOne}{0.010}
\newcommand{\ScalePairs}{27}

\newcommand{\ScalePairsInter}{18}

\newcommand{\ScalePairsSig}{8}

\newcommand{\ScaleShiftGrDinoEight}{\ensuremath{-}1.73}
\newcommand{\ScaleShiftGrDinoUp}{2.44}
\newcommand{\ScaleShiftGrMOneEight}{\ensuremath{-}2.20}
\newcommand{\ScaleShiftGrMOneUp}{2.56}

\newcommand{\ScaleShiftHiGrMOneEight}{\ensuremath{-}2.18}
\newcommand{\ScaleShiftHiGrMOneUp}{2.58}

\newcommand{\ScaleShiftLoGrMOneEight}{\ensuremath{-}2.23}
\newcommand{\ScaleShiftLoGrMOneUp}{2.53}
\newcommand{\ScaleUpNGr}{7,189}
\newcommand{\SdRConstMax}{1.8}
\newcommand{\SdRConstMin}{1.6}

\newcommand{\SdRMOneNo}{1.00}
\newcommand{\SdRMOneNoHi}{1.06}
\newcommand{\SdRMOneNoLo}{0.95}
\newcommand{\SdRMaxGr}{0.93}
\newcommand{\SdRMinGr}{0.88}
\newcommand{\SdRTwinGr}{0.74}
\newcommand{\SdSlopeMOneGr}{1.18}

\newcommand{\SeedCiWidthMinUd}{34}
\newcommand{\SeedMaeFullBa}{0.37}
\newcommand{\SeedMaeFullNo}{0.52}
\newcommand{\SeedQThirteenBa}{59.8}
\newcommand{\SeedQThirteenNo}{49.4}
\newcommand{\SeedQThirteenUd}{70.1}
\newcommand{\SeedRangeOtoMax}{4.1}
\newcommand{\SeedRangeUd}{18.2}
\newcommand{\SeedsBaImgOneOhOne}{8}
\newcommand{\SeedsBaImgThirteen}{7}
\newcommand{\SeedsBaImgThirtySeven}{9}
\newcommand{\SeedsBaSameImg}{6}
\newcommand{\SeedsBaSameSrc}{7}
\newcommand{\SeedsBaSrcOneOhOne}{3}
\newcommand{\SeedsBaSrcThirteen}{3}
\newcommand{\SeedsBaSrcThirtySeven}{4}

\newcommand{\SeedsChOneOhOne}{14}
\newcommand{\SeedsChThirteen}{14}
\newcommand{\SeedsChThirtySeven}{12}
\newcommand{\SeedsGrHiOneOhOne}{\ensuremath{-}0.21}
\newcommand{\SeedsGrHiThirteen}{\ensuremath{-}0.39}
\newcommand{\SeedsGrHiThirtySeven}{\ensuremath{-}0.37}
\newcommand{\SeedsGrLoOneOhOne}{\ensuremath{-}0.26}
\newcommand{\SeedsGrLoThirteen}{\ensuremath{-}0.44}
\newcommand{\SeedsGrLoThirtySeven}{\ensuremath{-}0.41}
\newcommand{\SeedsGrOneOhOne}{\ensuremath{-}0.24}
\newcommand{\SeedsGrThirteen}{\ensuremath{-}0.42}
\newcommand{\SeedsGrThirtySeven}{\ensuremath{-}0.39}
\newcommand{\SeedsMaeGrDino}{1.38, 1.37}
\newcommand{\SeedsMaeMaxBa}{0.46}
\newcommand{\SeedsMaeMaxNo}{0.51}
\newcommand{\SeedsMaeMinBa}{0.39}
\newcommand{\SeedsMaeMinNo}{0.46}
\newcommand{\SeedsPairs}{21}
\newcommand{\SeedsSame}{13}

\newcommand{\ShiftAgeTestSaithe}{6.7}
\newcommand{\ShiftAgeTrainSaithe}{4.7}
\newcommand{\ShiftDDinoCod}{0.16}

\newcommand{\ShiftDMOneCod}{0.22}

\newcommand{\ShiftMOneMax}{0.22}

\newcommand{\ShiftOverMOneCod}{0.25}
\newcommand{\ShiftRMOneHaddock}{0.44}

\newcommand{\ShiftTestWhiting}{37}

\newcommand{\ShiftTrainSaithe}{244}

\newcommand{\ShiftYrAgeTest}{5.1}
\newcommand{\ShiftYrAgeTrain}{11.8}

\newcommand{\SrBaFracNine}{1st}

\newcommand{\SrBaRatioFrac}{1.2}
\newcommand{\SrBaRatioNat}{1.7}
\newcommand{\SrGrFracEight}{8th}
\newcommand{\SrGrFracNine}{19th}

\newcommand{\SrGrRatioFrac}{2.0}

\newcommand{\SrNoFracNine}{8th}

\newcommand{\SrNoRatioFrac}{1.4}
\newcommand{\SrNoRatioNat}{2.0}

\newcommand{\StEndsHiNo}{0.65}

\newcommand{\StEndsLoNo}{0.34}
\newcommand{\StEndsNo}{0.49}

\newcommand{\StLargeGr}{0.51}

\newcommand{\StMidGr}{\ensuremath{-}0.03}

\newcommand{\StMidHiGr}{\ensuremath{-}0.0003}

\newcommand{\StMidLoGr}{\ensuremath{-}0.06}

\newcommand{\StSmallGr}{0.20}

\newcommand{\StopMeanBa}{\ensuremath{-}0.102}
\newcommand{\StopMeanUe}{\ensuremath{-}0.231}

\newcommand{\StrBoneMae}{29.8}
\newcommand{\StrBoneMaeTwin}{32.6}
\newcommand{\StrLeadGr}{0.020}
\newcommand{\StrLeadHiGr}{0.038}
\newcommand{\StrLeadLoGr}{0.002}
\newcommand{\StrMaeGr}{1.38}

\newcommand{\StrMaeTwinGr}{1.55}
\newcommand{\StrQGr}{92.2}
\newcommand{\StrQHiGr}{93.4}
\newcommand{\StrQLoGr}{91.0}

\newcommand{\StripBetaAGr}{0.91}
\newcommand{\StripBetaSOneGr}{0.59}
\newcommand{\StripBetaSTwoGr}{0.26}
\newcommand{\StripBetaTwinGr}{0.86}
\newcommand{\StripBetaUGr}{0.07}

\newcommand{\StripBiasUpMaxNo}{0.48}
\newcommand{\StripBiasUpMinNo}{0.21}
\newcommand{\StripDGcHiUeSOne}{\ensuremath{-}0.17}
\newcommand{\StripDGcHiUeSTwo}{0.05}
\newcommand{\StripDGcHiUeU}{0.17}
\newcommand{\StripDGcLoUeSOne}{\ensuremath{-}0.99}
\newcommand{\StripDGcLoUeSTwo}{\ensuremath{-}0.35}
\newcommand{\StripDGcLoUeU}{\ensuremath{-}0.38}
\newcommand{\StripDGcUeSOne}{\ensuremath{-}0.67}
\newcommand{\StripDGcUeSTwo}{\ensuremath{-}0.16}
\newcommand{\StripDGcUeU}{\ensuremath{-}0.15}
\newcommand{\StripFoldFailMae}{18.26}
\newcommand{\StripFoldXImages}{85}
\newcommand{\StripFoldXMae}{0.76}
\newcommand{\StripFoldXMaeA}{0.79}
\newcommand{\StripFoldXQ}{103.7}
\newcommand{\StripGcUdA}{\ensuremath{-}0.11}

\newcommand{\StripGcUdSTwo}{0.15}
\newcommand{\StripGcUdU}{0.15}

\newcommand{\StripShiftMax}{0.55}

\newcommand{\SurAge}{16}

\newcommand{\SurGroup}{2}
\newcommand{\SurGroupDesign}{3}
\newcommand{\SurHuman}{12}
\newcommand{\SurHumanClaim}{7}
\newcommand{\SurHumanQuant}{5}
\newcommand{\SurMulti}{14}
\newcommand{\SurN}{33}
\newcommand{\SurNInd}{7}
\newcommand{\SurOto}{17}

\newcommand{\SurRef}{5}
\newcommand{\SurRelMeasured}{5}
\newcommand{\SurRelNone}{17}

\newcommand{\SurTree}{16}
\newcommand{\SurTune}{12}

\newcommand{\SynTest}{1,600}
\newcommand{\SynTrain}{4,000}
\newcommand{\SynVal}{800}

\newcommand{\TwinRefDBa}{0.19}
\newcommand{\TwinRefDGr}{0.38}
\newcommand{\TwinRefDHiBa}{0.41}
\newcommand{\TwinRefDHiGr}{0.42}
\newcommand{\TwinRefDHiNo}{0.34}
\newcommand{\TwinRefDHiUd}{0.22}
\newcommand{\TwinRefDLoBa}{0.03}
\newcommand{\TwinRefDLoGr}{0.35}
\newcommand{\TwinRefDLoNo}{0.17}
\newcommand{\TwinRefDLoUd}{\ensuremath{-}0.03}

\newcommand{\TwinRefDNo}{0.25}

\newcommand{\TwinRefDUd}{0.09}
\newcommand{\UeConstOofMae}{3.73}
\newcommand{\UeCorrF}{0.21}
\newcommand{\UeCorrL}{0.23}
\newcommand{\UeFDropFour}{3.36}
\newcommand{\UeFGamma}{0.79}
\newcommand{\UeFGammaC}{0.68}
\newcommand{\UeFGammaCHi}{1.06}
\newcommand{\UeFGammaCLo}{0.17}
\newcommand{\UeFGammaHi}{1.16}
\newcommand{\UeFGammaLo}{0.35}
\newcommand{\UeFImages}{22}
\newcommand{\UeFShamFour}{0.53}
\newcommand{\UeFTrees}{7}
\newcommand{\UeHeightMae}{3.59}
\newcommand{\UeLImagesAll}{27}
\newcommand{\UeLShamFourAll}{1.66}

\newcommand{\UeSourceMae}{0.91}
\newcommand{\UeSourceXHeightMae}{0.51}
\newcommand{\UeWithinFDino}{1.36}
\newcommand{\UeWithinFMed}{1.06}
\newcommand{\UeWithinLDino}{0.95}
\newcommand{\UeWithinLMed}{0.74}

\newcommand{\UnitsNo}{656}

\newcommand{\ValDTwinGr}{0.23}

\newcommand{\ValDTwinHiGr}{0.26}
\newcommand{\ValDTwinHiNo}{0.97}

\newcommand{\ValDTwinLoGr}{0.20}
\newcommand{\ValDTwinLoNo}{0.80}

\newcommand{\ValDTwinNo}{0.89}

\newcommand{\ValMaeConstBa}{1.26}
\newcommand{\ValMaeConstGr}{3.50}
\newcommand{\ValMaeConstMeanBa}{1.07}

\newcommand{\ValMaeConstUe}{3.67}
\newcommand{\ValMaeFrozenBa}{0.35}
\newcommand{\ValMaeFrozenGr}{1.40}
\newcommand{\ValMaeFrozenNo}{0.50}
\newcommand{\ValMaeFrozenUd}{0.82}
\newcommand{\ValMaeFrozenUe}{1.16}
\newcommand{\ValMaeRetrainGr}{1.39}
\newcommand{\ValMaeRetrainUe}{1.25}

\newcommand{\ValMaeTwinGr}{1.63}

\newcommand{\ValQTwinBaMeanC}{47.2}
\newcommand{\ValQTwinGr}{89.1}
\newcommand{\ValQTwinGrRe}{88.7}

\newcommand{\ValQTwinMaxR}{89}
\newcommand{\ValQTwinMeanCShiftOther}{0.3}

\newcommand{\ValQTwinMinR}{49}

\newcommand{\ValRhoFlatBaMax}{31.1}
\newcommand{\ValRhoFlatBaMin}{10.8}

\newcommand{\ValRhoFlatBaPTwo}{48.9}
\newcommand{\ValRhoFlatGrDinoRe}{62.3}
\newcommand{\ValRhoFlatGrMOneRe}{\ensuremath{-}34.8}

\newcommand{\ValRhoFlatHiBaPTwo}{56.5}
\newcommand{\ValRhoFlatHiGrDinoRe}{64.8}

\newcommand{\ValRhoFlatHiUdPcOne}{42.6}

\newcommand{\ValRhoFlatLoBaPTwo}{34.6}
\newcommand{\ValRhoFlatLoGrDinoRe}{59.7}

\newcommand{\ValRhoFlatLoUdPcOne}{3.2}

\newcommand{\ValRhoFlatNoMax}{\ensuremath{-}8.1}
\newcommand{\ValRhoFlatNoMin}{\ensuremath{-}28.5}
\newcommand{\ValRhoFlatNoN}{5}

\newcommand{\ValRhoFlatNoSig}{4}

\newcommand{\ValRhoFlatUdPcOne}{22.8}

\newcommand{\ValuFlatPad}{0.02}
\newcommand{\ValuHiFlatPad}{0.06}

\newcommand{\ValuHiRtTwo}{0.33}
\newcommand{\ValuHiScale}{\ensuremath{-}0.07}
\newcommand{\ValuLoFlatPad}{\ensuremath{-}0.03}

\newcommand{\ValuLoRtTwo}{0.01}
\newcommand{\ValuLoScale}{\ensuremath{-}0.43}
\newcommand{\ValuMaeFlat}{3.60}
\newcommand{\ValuMaeOrig}{1.25}

\newcommand{\ValuRtTwo}{0.16}
\newcommand{\ValuScale}{\ensuremath{-}0.25}

\newcommand{\VbDinoNo}{27.0}
\newcommand{\VbMFiveNo}{37.4}
\newcommand{\VbPairs}{12}
\newcommand{\VbRev}{3}
\newcommand{\VfAdmitUd}{92}
\newcommand{\VfAdmitUe}{51}

\newcommand{\VfDropFourUdCs}{2.38}

\newcommand{\VfGammaCHiUdCs}{0.00}

\newcommand{\VfGammaCHiUeCs}{0.90}
\newcommand{\VfGammaCHiUeDino}{0.97}
\newcommand{\VfGammaCLoUdCs}{\ensuremath{-}0.34}

\newcommand{\VfGammaCLoUeCs}{0.32}
\newcommand{\VfGammaCLoUeDino}{0.22}
\newcommand{\VfGammaCMaxUd}{0.06}
\newcommand{\VfGammaCMinUd}{\ensuremath{-}0.12}
\newcommand{\VfGammaCUdCs}{\ensuremath{-}0.18}

\newcommand{\VfGammaCUeCs}{0.61}
\newcommand{\VfGammaCUeDino}{0.65}

\newcommand{\VfImgUd}{78}
\newcommand{\VfImgUe}{42}

\newcommand{\VfPithProxy}{0.08}
\newcommand{\VfShamFourUdCs}{2.36}

\newcommand{\VfStretchUd}{2.55}
\newcommand{\VfStretchUe}{1.60}
\newcommand{\WarmBa}{13}

\newcommand{\WgPairs}{66}
\newcommand{\WgRev}{1}

\newcommand{\WgTauMin}{0.81}
\newcommand{\WildBaRad}{1}

\newcommand{\WildBaWebb}{2}

\newcommand{\XcodImagesBn}{194}
\newcommand{\XcodImagesNb}{1,155}
\newcommand{\XcodMOneBn}{+0.93}

\newcommand{\XcodMOneNb}{+0.07}

\newcommand{\XcodSeTwinBn}{\ensuremath{-}2.13}
\newcommand{\XcodSeTwinNb}{+2.63}
\newcommand{\XcodTwinBn}{+1.12}

\newcommand{\XcodTwinMOneBn}{+0.18}

\newcommand{\XcodTwinMOneHiBn}{+0.35}
\newcommand{\XcodTwinMOneHiNb}{+2.21}
\newcommand{\XcodTwinMOneLoBn}{+0.03}
\newcommand{\XcodTwinMOneLoNb}{+1.32}
\newcommand{\XcodTwinMOneNb}{+1.82}

\newcommand{\XcodTwinNb}{+1.89}

\newcommand{\SupBsFile}{10.62}
\newcommand{\SupBsFileHi}{13.59}
\newcommand{\SupBsFileLo}{8.23}
\newcommand{\SupBsFrac}{5.16}
\newcommand{\SupBsFracHi}{9.65}
\newcommand{\SupBsFracLo}{1.15}
\newcommand{\SupBsMOne}{3.04}
\newcommand{\SupBsMOneHi}{26.12}
\newcommand{\SupBsMOneLo}{\ensuremath{-}2.18}
\newcommand{\SupBsOffMax}{0.07}
\newcommand{\SupBsOffMin}{\ensuremath{-}0.05}
\newcommand{\SupExLabelBa}{3}
\newcommand{\SupExLabelGr}{11}
\newcommand{\SupExLabelNo}{6}
\newcommand{\SupExLabelUd}{19}
\newcommand{\SupExLabelUdRm}{22}
\newcommand{\SupExLabelUe}{20}

\newcommand{\SupLnBiasFifteen}{2.23}
\newcommand{\SupLnBiasTen}{1.11}
\newcommand{\SupLnBiasTwenty}{3.38}
\newcommand{\SupLnPlugFifteen}{2.11}

\newcommand{\SupLnSpreadFifteen}{0.90}

\newcommand{\SupPairApeExcl}{24}

\newcommand{\SupPairDelta}{0.06}
\newcommand{\SupPairDeltaHi}{0.08}
\newcommand{\SupPairDeltaLo}{0.03}
\newcommand{\SupPairMae}{\ensuremath{-}0.01}
\newcommand{\SupPairMaeHi}{0.01}
\newcommand{\SupPairMaeLo}{\ensuremath{-}0.03}
\newcommand{\SupPairsImages}{8,218}
\newcommand{\SupPairsN}{4,109}
\newcommand{\SupPhDinoMae}{1.03}
\newcommand{\SupPhHeightMae}{0.26}
\newcommand{\SupPhImages}{102}

\newcommand{\SupPhLowMae}{0.65}

\newcommand{\SupPhPcOneMae}{1.01}

\newcommand{\SupPhTrees}{24}
\newcommand{\SupPrBaCells}{15}

\newcommand{\SupPrBaNeg}{8}
\newcommand{\SupPrBaNonPos}{4}
\newcommand{\SupPrBaPos}{11}

\newcommand{\SupPrCells}{48}

\newcommand{\SupPrImages}{8,622}

\newcommand{\SupPrNoPos}{15}

\newcommand{\SupResRatioMax}{9.9}
\newcommand{\SupResRatioMin}{4.0}
\newcommand{\SupSurCells}{330}

\newcommand{\iv}[2]{\,[#1,\,#2]}            %

\title{Predictive Cues Versus Used Cues in Growth-Ring Age Estimation}
\author{%
Jiuyi Zheng \qquad Zhiguang Liu \qquad Yi Shang\\
University of Missouri, Columbia, MO, USA\\
{\tt\small \{j.zheng, lz7fd, shangy\}@missouri.edu}
}

\begin{document}
\maketitle
\begin{abstract}
Deep learning models achieve high accuracy in estimating fish and tree ages from growth-ring images, but conventional benchmarks cannot determine whether these models actually use growth rings or rely on alternative visual cues, such as object size and shape.
Because these correlations may vary across populations and imaging conditions, high prediction accuracy does not necessarily indicate reliable growth-ring recognition or generalization.
To address this limitation, we develop a systematic evaluation framework that distinguishes predictive information available in an image from visual cues actually used by a trained model.
Our framework combines ring-free baselines, controlled image interventions validated with positive and negative controls, and robustness and statistical analyses of model comparisons.
Experiments across five public growth-ring benchmarks and multiple neural architectures show that silhouette-only models recover \ValQTwinMinR--\ValQTwinMaxR\% of the full-image models' improvement over a median baseline on four benchmarks.
Controlled interventions reveal different cue dependencies across datasets and demonstrate that plain ring removal can elicit counter-like responses from a model trained without per-image ring counts.
Furthermore, rescaling the object can reverse model rankings, while accounting for independent collection sources substantially reduces statistically significant performance differences on Baltic cod.
Our findings demonstrate the limitations of accuracy-only evaluation and provide a reproducible protocol for more reliable assessment of growth-ring age-estimation models.
\end{abstract}

\section{Introduction}
\label{sec:intro}

\begin{figure*}[t]
\centering
\includegraphics[width=\textwidth]{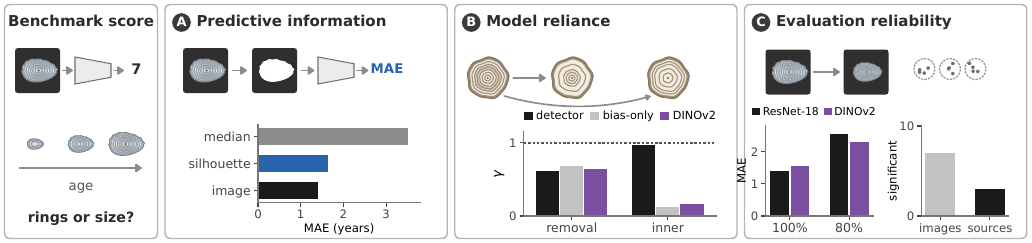}
\caption{\textbf{The evaluation framework.}
Left: the object grows with its rings, so a score cannot show whether a network reads rings or size.
(A)~On Greenland halibut, a model trained on the silhouette alone nearly matches ResNet-18 on the image (\cref{sec:twin}).
(B)~Rings removed, or inner rings removed so the outer band stays: the response per edited ring $\gamma$ (dashed: exact counter) of a ring detector, a bias-only model and DINOv2 on UruDendro: removal alone does not separate the detector from the other two, inner removal does (\cref{sec:known}).
(C)~An otolith shrunk to 80\% reverses ResNet-18 and DINOv2 on Greenland halibut, and resampling Baltic cod sources instead of images leaves fewer of 10 differences significant (\cref{sec:outline}).
Drawings are schematic; \cref{fig:inputs} shows real examples.}
\label{fig:teaser}
\end{figure*}

The age of a fish or a tree is read from its growth rings: an otolith lays down one band a year and a trunk one ring a season, and fish stock assessments rest on such ages~\cite{campana2001accuracy}.
Deep networks trained on otolith images and tree cross-sections now estimate these ages~\cite{moen2018otolith,politikos2021multitask,martinsen2022age,fabijanska2018deepdendro}, and public benchmarks compare them by their error against a human reader's count.
Yet the object grows as its rings are added, so its size and shape covary with age and predict it without any ring being identified; a low error is consistent both with reading the rings and with reading the size.

The difference matters once a model is used beyond its benchmark.
Readers count rings rather than measure size because the relation of size and shape to age can change across populations~\cite{campana1993shape}: a relation between otolith size and age fitted in one area can fail in another and is recalibrated year by year~\cite{francis2004otolith}.
A model that reads size inherits this failure and also responds to magnification, camera distance and cropping, which change the apparent size and not the age.
Shortcut learning describes models that use such an alternative cue~\cite{geirhos2020shortcut}; in growth-ring images the cue is the object itself, whose size grows together with its rings, so telling the two apart takes edits of the image rather than another split of the data.
Earlier otolith studies measured what ring-free inputs predict and where in the otolith a network's relevance lies~\cite{ordonez2020explaining,moore2021hoki}, and in our survey more papers compare their models with human readers than with a predictor that reads no ring (\cref{sec:s-survey}).

We develop an evaluation framework that separates the predictive information in an image from the cues a trained model uses, tests whether a model's response to edited rings shows that it counts them, and tests how far comparisons between models can be trusted (\cref{fig:teaser}).
\emph{Predictive information} (\cref{fig:teaser}A) is measured with ring-free baselines: hand-crafted baselines on measurements of the object and on metadata, and the \emph{silhouette-only model}, a partial-input baseline~\cite{poliak2018hypothesis,feng2019misleading} in which the reference network of each benchmark, the \emph{full-input model}, is retrained on the object's binary silhouette alone.
\emph{Model reliance} (\cref{fig:teaser}B) is measured with edits of test images that keep every label: rings removed or inserted inside an unchanged outline, each compared with a sham warp that keeps every ring and first checked on a ring detector and on a model trained only on group-level counts, and a cue conflict that places the interior of one otolith in the outline of another.
\emph{Evaluation reliability} (\cref{fig:teaser}C) is tested with a rescale that shrinks the object and keeps its label and every ring, and with intervals that resample the independent units, fish, groups, collection sources or trees, instead of the images.

Across five public otolith and tree-disc benchmarks and several architectures, the silhouette-only model reaches about half or more of the full-input model's MAE gain over a median baseline on four (\cref{tab:ladder}).
This share does not reveal which cue the full-input model uses: on synthetic discs whose size grows with their ring count, the silhouette reaches about two thirds of the gain, yet ResNet-18 follows edited rings almost one for one; on North Sea otoliths ResNet-18 responds mainly to the interior, and on Greenland halibut mainly to the otolith's size and outline (\cref{sec:known,sec:follow}).
The controls show that counter-like responses to plain ring removal arise without individual ring-count supervision: a bias-only model~\cite{clark2019dont}, trained only on the median count of each tree disc's plantation, follows removed and inserted rings much as a ring detector does, and only a removal that leaves the outer band in place separates the two; DINOv2 on UruDendro responds to it as the bias-only model does (\cref{sec:known,sec:remove}).

Comparisons between models move with the object's scale: on Greenland halibut, a 20\% smaller otolith reverses the order of ResNet-18 and DINOv2 trained with the same recipe (\cref{sec:scalepairs}).
They also depend on the resampled unit: on Baltic cod, resampling its ten collection sources instead of its images leaves fewer than half as many method differences significant (\cref{sec:resolution}).

Our contributions are
(i)~an evaluation framework for growth-ring age estimation, with code that scores a new method against the same baselines, folds and units (\cref{sec:protocol});
(ii)~ring edits validated on positive and negative controls, which show that inner removal, unlike plain ring removal, separates a ring detector from a bias-only model (\cref{sec:known});
(iii)~evidence on five public benchmarks that the cues a model uses vary across benchmarks in ways its predictive information does not reveal (\cref{sec:ringfree}); and
(iv)~evidence that rescaling the object can reverse model rankings and that the resampled unit changes which differences are significant (\cref{sec:outline}).

\section{Related work}
\label{sec:related}

\begin{table*}[t]
\centering
\caption{\textbf{Predictors that read no ring reach much of the full-input model's MAE gain, and on the tree discs the sampling height and the plantation exceed it.}
Each cell gives the share $q$ of the gain over the median baseline in percent: 0 is the median baseline and 100 the full-input model, whose MAEs are given, so a share above 100 marks a predictor more accurate than the full-input model. Grey: the 95\% cluster-bootstrap interval reaches zero; intervals in \cref{tab:s-ladder-ci}, MAE differences in \cref{tab:s-delta}.
Network input: baselines on the geometry of the $224{\times}224$ input; outside the input: baselines on information the network does not receive.
MAEs are in years for otoliths, rings for trees and months for bone age.
--: not available.
$^\S$Sampling year on Greenland halibut, species on North Sea, sampling height on UruDendro4, plantation on UruDendro, sex on RSNA bone age; on Baltic cod no test source appears in training.
$^\dagger$MAEs averaged over three seeds before $q$ is formed.}
\label{tab:ladder}
\footnotesize
\setlength{\tabcolsep}{2.6pt}
\begin{tabular}{@{}lllcc|c|cc|cccc@{}}
\toprule
 & & Full-input & \multicolumn{2}{c|}{MAE} & Silhouette & \multicolumn{2}{c|}{Network input} & \multicolumn{4}{c}{Outside the input} \\
Benchmark & Units & model & Full & Median & only & Area fraction & Shape indices & Native area & File $W{\times}H$ & File $W$, $H$ & Metadata$^\S$ \\
\midrule
Greenland halibut & 4,766 fish & ResNet-18 & 1.40 & 3.50 & \textbf{89.1} & 70.9 & 69.1 & 80.6 & \textcolor{gray}{\ensuremath{-}0.2} & \textcolor{gray}{\ensuremath{-}0.4} & 43.4 \\
North Sea & 656 groups & ResNet-18 & 0.50 & 2.23 & \textbf{48.8} & 29.5 & 34.2 & 62.3 & 61.0 & 47.1 & 12.8 \\
Baltic cod & 10 sources & ResNet-18 & 0.35 & 1.26 & \textbf{58.3} & 30.5 & 37.6 & 52.0 & 57.8 & 61.2 & -- \\
UruDendro4 & 24 trees & ResNet-18 & 0.82 & 1.67 & \textbf{71.1} & \textcolor{gray}{10.6} & 60.5 & \textcolor{gray}{\ensuremath{-}5.3} & \textcolor{gray}{\ensuremath{-}8.2} & \textcolor{gray}{\ensuremath{-}4.5} & 164.8 \\
UruDendro$^\dagger$ & 14 trees & DINOv2 & 1.16 & 3.67 & \textcolor{gray}{\textbf{1.0}} & \textcolor{gray}{14.4} & \textcolor{gray}{8.1} & \textcolor{gray}{10.5} & \textcolor{gray}{9.7} & \textcolor{gray}{7.9} & 110.1 \\
\midrule
RSNA bone age & 14,013 images & ResNet-18 & 8.8 & 32.9 & \textbf{51.3} & \textcolor{gray}{0.1} & 4.2 & 29.8 & 16.1 & 13.9 & 6.4 \\
\bottomrule
\end{tabular}

\end{table*}

\paragraph{Growth-ring age estimation.}
Networks estimate fish age from whole otolith images~\cite{moen2018otolith,politikos2021multitask,politikos2022deepotolith,martinsen2022age}, detect or count the rings of tree cross-sections~\cite{fabijanska2018deepdendro,gillert2023inbd,marichal2025deepcstrd} and read bone age from hand radiographs~\cite{spampinato2017bone,larson2018bone,halabi2019rsna}; other readers first locate each increment, in ice cores~\cite{winstrup2012ice}, varves~\cite{fabijanska2020varve}, otoliths~\cite{cayetano2024fish,bojesen2024annotating} or hand bones~\cite{thodberg2009bonexpert}.
Their age and count predictions are scored by their error against a human reading; we ask what that error rests on.

\paragraph{Ring-free age information.}
Otolith weight has estimated fish age for decades~\cite{francis2004otolith,cardinale2000otolith}, as have fish length and capture data~\cite{martinsen2022age,zheng2025wacvw,stewart2024garfish}.
Networks reach the same information: \citet{ordonez2020explaining} trained on binary and size-standardised Greenland halibut otoliths and used relevance maps to show which parts of the otolith a prediction draws on, \citet{moore2021hoki} found that hoki silhouettes reach the test error of raw images, and \citet{moen2018otolith,moen2023cod} related CNN predictions to the otolith's pixel area.
These studies show what a ring-free input predicts and where a network's relevance lies; we test with validated ring edits whether a model counts the rings, and relate the cues it uses to method comparisons.

\paragraph{Shortcut learning and partial-input baselines.}
Shortcut learning names a model's reliance on a cue correlated with the label instead of the intended one~\cite{geirhos2020shortcut}; which predictive feature a network uses depends on how easily it is extracted~\cite{hermann2024foundations}, and mitigating one shortcut can amplify another~\cite{li2023whac}.
A partial-input baseline, which sees only part of the input~\cite{feng2019misleading}, measures what a benchmark rewards without the skill it names~\cite{gururangan2018annotation,poliak2018hypothesis,chen2024mmstar,welch2019radiomic}, and for continuous targets shortcut use is scored within groups~\cite{xu2026shortcut}.
In growth-ring images the information such a baseline finds lies in the object itself, which grows with the label; we use the silhouette-only model to measure it and test reliance separately.

\paragraph{Measuring model reliance.}
Reliance is measured by intervening on the input or the representation: cue-conflict images combine one class's texture with another's shape~\cite{geirhos2019texture}, backgrounds are swapped between classes~\cite{xiao2021noise}, amnesic probing removes a property from a representation~\cite{elazar2021amnesic}, and what a probe decodes can differ from what drives the output~\cite{hermann2020shapes,grobner2026representation}; a bias-only model shows how a predictor of a known bias behaves~\cite{clark2019dont}.
These interventions recombine a cue with another label; in a growth-ring image the number of rings, their spacing and the outline change together.
Our edits change the rings inside an unchanged outline and keep the label, and each is first checked on reference readers; this check shows that a plain ring removal moves a bias-only model much as it moves a ring detector (\cref{sec:known}).

\paragraph{Reliability of comparisons.}
Splits and intervals have to follow the individual~\cite{kapoor2023leakage,roberts2017cv,paplham2024call}, resampling test cases changes challenge winners~\cite{maierhein2018rankings}, networks detect how an image was cropped or captured~\cite{vanhoorick2021crops,stojnic2026invisible}, and apparent object size affects accuracy~\cite{touvron2019fixres}.
We bring these together for growth-ring benchmarks: comparisons are repeated under a label-preserving rescale of the object, and their intervals resample fish, groups, sources or trees.

\section{Benchmarks, network input and baselines}
\label{sec:setup}

\begin{figure}[t]
\centering
\includegraphics[width=\linewidth]{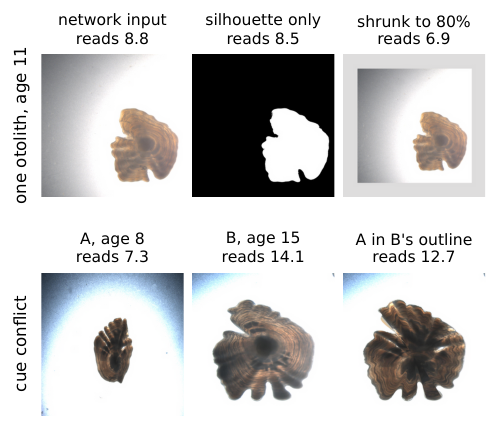}
\caption{\textbf{What the network receives, and what it reads from it.}
Top: a Greenland halibut otolith of the median recorded age at the network input, as its silhouette, the input of the silhouette-only model, and shrunk to 80\% with every ring kept, centred on a canvas of its border colour.
The otolith is smaller than most otoliths of its age, and ResNet-18 and the silhouette-only model both read it more than two years young; ResNet-18 reads the shrunk otolith younger still.
Bottom: a cue conflict (\cref{sec:follow}): ResNet-18 reads otolith A's interior inside otolith B's outline nearer B's age than A's.
Titles give recorded ages and the age read in years, by ResNet-18 and, for the silhouette, by the silhouette-only model.}
\label{fig:inputs}
\end{figure}

The three components of the framework (\cref{fig:teaser}) share the benchmarks, folds, network input and baselines defined in this section.
\Cref{sec:ringfree} measures predictive information, validates the ring edits on controls and applies them to the full-input models, \cref{sec:outline} tests how comparisons hold under a rescale and under resampling of independent units, and \cref{sec:protocol} assembles the three components into one framework.

\paragraph{Benchmarks and units.}
Greenland halibut otoliths come from 4,766 fish, most of which contribute two otolith images that share one age reading~\cite{moen2018otolith,moen2018data}.
The North Sea release~\cite{cayetano2023north} holds \NorthRelN{} otolith images of four gadoid species~\cite{cayetano2024fish} in \UnitsNo{} recorded groups, and the Baltic cod release~\cite{cayetano2023baltic} holds 1,155 images from 10 collection sources.
UruDendro4 has 102 cross-section images of 24 trees cut at five heights~\cite{marichal2025urudendro4}, and UruDendro has 64 images of 14 trees from two plantations~\cite{marichal2024urudendro}; both are released for ring delineation and annotate every ring, which lets us remove rings, and we score whole-disc ring-count regression on them with the background removed (\cref{sec:s-background} of the supplement).
RSNA pediatric bone age~\cite{halabi2019rsna} labels public, de-identified hand radiographs with a radiologist's bone age in months; we use the \BoneN{} of its \BoneRelN{} training and validation images with a published hand mask~\cite{rassmann2024deeplasia,rassmann2023masks}, with the image as unit because the release has no patient field.
The independent unit (fish, group, source, tree or image) defines every fold and every bootstrap draw, so on Baltic cod every test image comes from a source unseen in training (\cref{tab:s-recipes}).

\paragraph{Methods and network input.}
On the three otolith benchmarks we compare ResNet-18~\cite{he2016resnet}, ViT-B/16~\cite{dosovitskiy2021vit}, fine-tuned DINOv2~\cite{oquab2024dinov2} and ridge probes on frozen ViT-B/16 and DINOv2 features; UruDendro4 has ResNet-18, ViT-B/16 and DINOv2, UruDendro DINOv2 with three seeds, and bone age ResNet-18.
We train every method on each benchmark's folds and score its out-of-fold predictions (\cref{sec:s-recipes}).
All methods share one training recipe, the \emph{original recipe}, except DINOv2 on the otolith benchmarks, which is fine-tuned at lower learning rates, the \emph{low-learning-rate recipe}.
The full-input model, the reference network against which the ring-free baselines are scored, is ResNet-18, except on UruDendro, where only DINOv2 is trained.
Every network receives the whole image resized to $224{\times}224$, or $512{\times}512$ on bone age, without preserving aspect ratio, its \emph{network input} (\cref{fig:inputs}), so the file's original width and height lie outside it.

\paragraph{MAE, baselines and $q$.}
Errors are MAEs in the label's unit, years for otoliths, rings for tree discs and months for bone age, pooled over test images.
The \emph{median baseline} predicts the training-fold median label.
A \emph{hand-crafted baseline} reads no ring: it regresses the label on measurements of the object, as otolith measurements have long been used to infer age~\cite{francis2004otolith,fablet2006statistical,bermejo2014otolith}, or on metadata.
It is fitted on the training folds and scored on the same test folds as the models.
Two use only the network input: the \emph{area fraction} (the object's area as a fraction of the image) and five \emph{shape indices} (area fraction, perimeter, major and minor axis, aspect ratio) of a mask recomputed from the $224{\times}224$ image.
The others use information outside it: the object's area in pixels of the original image (\emph{native area}), the file's width~$\times$~height or its width and height, and metadata (sampling year, species, sampling height, plantation or sex; \cref{tab:ladder}).
A method's MAE gain $\Delta$ over a predictor is the predictor's MAE minus the method's on the same test folds.
A predictor's share $q$ is its MAE gain over the median baseline as a percentage of the full-input model's, or of another network where named, so that the median baseline sits at 0 and that network at 100\%; it is the ratio of the two MAE skill scores $1-\mathrm{MAE}/\mathrm{MAE}_\text{med}$, and differences of $q$ are in percentage points.

\paragraph{Silhouette-only model.}
The silhouette-only model has the full-input model's architecture, network input, folds and training recipe, and differs only in the image: each image is replaced by the binary silhouette of the object mask that the hand-crafted baselines also use (\cref{sec:s-delta}).

\paragraph{Intervals.}
Intervals are 95\% percentiles of 20,000 draws of a cluster bootstrap~\cite{cameron2008bootstrap} that resamples whole units, so the two otoliths of one fish and the discs of one tree always enter a draw together, with every predictor in an interval resampled on the same draws; a difference is called significant when its interval excludes zero (Holm-corrected counts in \cref{sec:s-sensitivity}).

\section{Predictive information and model reliance}
\label{sec:ringfree}

\subsection{What predicts age without rings}
\label{sec:twin}

Without seeing a ring, the silhouette-only model reaches about half or more of the full-input model's MAE gain on the four growth-ring benchmarks where ResNet-18 is the full-input model (\cref{tab:ladder}); on UruDendro, with 14 trees, its share of DINOv2's gain is not significantly above zero.
A silhouette scaled to one size keeps most of this share, and the share holds at larger inputs and against DINOv2 (\cref{sec:s-twin}).
On RSNA pediatric bone age, whose label is read from skeletal maturity, the silhouette-only ResNet-18 also reaches more than half of the gain (\cref{sec:s-bone}).

\label{sec:ladder}\label{sec:file}
Hand-crafted baselines on the network input reach a third or more of the gain on four of the five benchmarks, and on the otolith benchmarks the silhouette-only model has a lower MAE than each of them.
Information outside the input can do better still.
In the North Sea and Baltic releases each image is cropped to its otolith~\cite[Tab.~S5]{cayetano2024fish}, so the file's area alone reaches more than half of ResNet-18's gain, an acquisition trace like those behind other shortcuts~\cite{zech2018pneumonia,degrave2021shortcuts}, and on the tree discs the sampling height and the plantation predict the count better than the full-input model (\cref{tab:ladder}).

\begin{table}[t]
\centering
\caption{\textbf{Against the strongest hand-crafted baseline instead of the median baseline, every method's MAE gain $\Delta$ shrinks; it is no longer significant for three Baltic cod methods and is negative on the tree discs.}
$\Delta$: baseline MAE minus method MAE, with 95\% cluster-bootstrap intervals. Strongest: the hand-crafted baseline, on the network input or outside it, with the lowest MAE on the other folds, per test fold (on the network input alone in \cref{tab:s-protocol}; $\pm1$-year agreement in \cref{tab:s-pm1}). Bold: the interval reaches zero or below. $^\dagger$Mean over three seeds.}
\label{tab:protocol}
\footnotesize
\setlength{\tabcolsep}{3pt}
\begin{tabular}{@{}lccc@{}}
\toprule
 & & \multicolumn{2}{c}{$\Delta$ over} \\
\cmidrule(l){3-4}
Method & MAE & median baseline & strongest baseline \\
\midrule
\multicolumn{4}{@{}l}{\emph{Greenland halibut}\quad strongest: native area} \\
\quad ResNet-18 & 1.40 & 2.10{\scriptsize\,[2.02, 2.18]} & 0.41{\scriptsize\,[0.37, 0.45]} \\
\quad ViT-B/16 & 1.41 & 2.09{\scriptsize\,[2.01, 2.17]} & 0.40{\scriptsize\,[0.35, 0.44]} \\
\quad DINOv2 & 1.38 & 2.12{\scriptsize\,[2.04, 2.20]} & 0.43{\scriptsize\,[0.38, 0.47]} \\
\quad ViT-B/16 probe & 1.55 & 1.95{\scriptsize\,[1.88, 2.03]} & 0.26{\scriptsize\,[0.22, 0.30]} \\
\quad DINOv2 probe & 1.53 & 1.97{\scriptsize\,[1.90, 2.05]} & 0.28{\scriptsize\,[0.24, 0.32]} \\
\midrule
\multicolumn{4}{@{}l}{\emph{North Sea}\quad strongest: native area} \\
\quad ResNet-18 & 0.50 & 1.73{\scriptsize\,[1.63, 1.84]} & 0.65{\scriptsize\,[0.58, 0.73]} \\
\quad ViT-B/16 & 0.49 & 1.74{\scriptsize\,[1.63, 1.86]} & 0.66{\scriptsize\,[0.59, 0.74]} \\
\quad DINOv2 & 0.47 & 1.76{\scriptsize\,[1.64, 1.87]} & 0.68{\scriptsize\,[0.60, 0.76]} \\
\quad ViT-B/16 probe & 0.70 & 1.53{\scriptsize\,[1.42, 1.65]} & 0.45{\scriptsize\,[0.37, 0.54]} \\
\quad DINOv2 probe & 0.78 & 1.45{\scriptsize\,[1.34, 1.57]} & 0.37{\scriptsize\,[0.29, 0.45]} \\
\midrule
\multicolumn{4}{@{}l}{\emph{Baltic cod}\quad strongest: file $W$, $H$} \\
\quad ResNet-18 & 0.35 & 0.91{\scriptsize\,[0.62, 1.25]} & 0.35{\scriptsize\,[0.21, 0.45]} \\
\quad ViT-B/16 & 0.47 & 0.79{\scriptsize\,[0.42, 1.23]} & \textbf{0.23{\scriptsize\,[\ensuremath{-}0.06, 0.44]}} \\
\quad DINOv2 & 0.47 & 0.78{\scriptsize\,[0.42, 1.21]} & \textbf{0.23{\scriptsize\,[\ensuremath{-}0.14, 0.47]}} \\
\quad ViT-B/16 probe & 0.59 & 0.67{\scriptsize\,[0.41, 0.88]} & \textbf{0.11{\scriptsize\,[\ensuremath{-}0.16, 0.33]}} \\
\quad DINOv2 probe & 0.45 & 0.81{\scriptsize\,[0.56, 1.05]} & 0.25{\scriptsize\,[0.06, 0.40]} \\
\midrule
\multicolumn{4}{@{}l}{\emph{UruDendro4}\quad strongest: sampling height} \\
\quad ResNet-18 & 0.82 & 0.85{\scriptsize\,[0.68, 1.00]} & \textbf{\ensuremath{-}0.55{\scriptsize\,[\ensuremath{-}0.71, \ensuremath{-}0.40]}} \\
\quad ViT-B/16 & 0.87 & 0.80{\scriptsize\,[0.65, 0.94]} & \textbf{\ensuremath{-}0.60{\scriptsize\,[\ensuremath{-}0.74, \ensuremath{-}0.47]}} \\
\quad DINOv2 & 1.03 & 0.64{\scriptsize\,[0.42, 0.83]} & \textbf{\ensuremath{-}0.77{\scriptsize\,[\ensuremath{-}0.97, \ensuremath{-}0.57]}} \\
\midrule
\multicolumn{4}{@{}l}{\emph{UruDendro$^\dagger$}\quad strongest: plantation} \\
\quad DINOv2 & 1.16 & 2.51{\scriptsize\,[1.36, 3.65]} & \textbf{\ensuremath{-}0.25{\scriptsize\,[\ensuremath{-}0.46, \ensuremath{-}0.07]}} \\
\bottomrule
\end{tabular}

\end{table}

Against the strongest hand-crafted baseline instead of the median baseline, every method's MAE gain shrinks (\cref{tab:protocol}); ResNet-18's on Greenland halibut falls to a fifth against native area and to a tenth against a gradient-boosted combination of all hand-crafted measurements and metadata (\cref{sec:s-delta}).
\ProtBeyond{} of \ProtPairs{} method--benchmark gains stay significant, also when the combination joins the candidates; the others are three Baltic cod methods against the file dimensions and every tree-disc method against the sampling height or the plantation.

Ring-free information is also tied to the population, as the relation between otolith shape and age is for human readers~\cite{campana1993shape}.
With saithe left out of North Sea training, the silhouette-only model's MAE on saithe rises by more than a year and ResNet-18's by a fraction of that, and between the cod of the two releases it rises more than ResNet-18's in both directions.
On the other held-out species and years it rises no more than ResNet-18's (\cref{sec:s-shift}).

\label{sec:shapefree}
The interior predicts age as well: ResNet-18 trained on the \emph{shape-free input}, which warps every outline to the same circle while each ray keeps its rings in order, like the shape-free patch of an active appearance model~\cite{cootes2001aam}, reaches about the whole gain (\cref{sec:s-twin}).
Outline and interior each lower the error far below the median baseline, so a model can draw on either, and which one a trained model uses has to be measured by intervening on the image.

\subsection{Validating the ring edits on positive and negative controls}
\label{sec:known}

\begin{table*}[t]
\centering
\caption{\textbf{Removal and insertion move the bias-only model about as much as the ring detector CS-TRD; only inner removal separates them, and DINOv2 on UruDendro responds as the bias-only model does.} $q$, $\beta$ and $\gamma$ as defined in \cref{sec:setup,sec:scale,sec:known}; outline share: weight of the outline's age in the cue conflict (\cref{sec:follow}), over all pairs / between otoliths of the same size. --: not measured. Intervals in \cref{tab:s-synth,tab:s-cue} and \cref{sec:s-remove}.}
\label{tab:known}
\scriptsize
\setlength{\tabcolsep}{4pt}
\begin{tabular}{@{}llcccccc@{}}
\toprule
 & & & & \multicolumn{3}{c}{Response to edited rings $\gamma$} & \\
\cmidrule(lr){5-7}
Reader & Expected cue & $q$ (\%) & $\beta$ & removal & insertion & inner removal & Outline share (\%) \\
\midrule
\multicolumn{8}{@{}l}{\emph{Positive and negative controls}} \\
\quad ResNet-18, synthetic discs, size independent of count & rings & 0.1 & \ensuremath{-}0.06 & 0.91 & 0.90 & 1.01 & -- \\
\quad ResNet-18, synthetic discs, size grows with count & rings & 64.8 & 0.11 & 0.86 & 0.93 & 1.00 & -- \\
\quad Silhouette-only model, the same discs & size & -- & 2.31 & 0.00 & 0.00 & 0.00 & -- \\
\quad CS-TRD, UruDendro & rings & -- & -- & 0.61 & 0.98 & \textbf{0.97} & -- \\
\quad Bias-only model, UruDendro & plantation & -- & -- & 0.68 & 0.83 & \textbf{0.13} & -- \\
\midrule
\multicolumn{8}{@{}l}{\emph{Full-input models under test}} \\
\quad DINOv2, UruDendro & & 1.0 & \ensuremath{-}0.25 & 0.65 & 0.76 & \textbf{0.17} & -- \\
\quad ResNet-18, Greenland halibut & & 89.1 & 0.94 & -- & -- & -- & 77.3 / 43.1 \\
\quad ResNet-18, North Sea & & 48.8 & 0.10 & -- & -- & -- & 1.8 / 2.4 \\
\bottomrule
\end{tabular}

\end{table*}

The ring edits change test images and keep every label (\cref{fig:teaser}B).
\emph{Removal} takes out $j\in\{1,2,4\}$ consecutive rings from the middle of a disc's annotated rings by stretching the outer rings inward over the gap, \emph{insertion} repeats them, and \emph{inner removal} takes them out by stretching the inner rings outward, so that the outer band is unchanged; every other pixel is copied, so the outline stays the same.
A \emph{sham warp} for each edit stretches the same band by the same factor and keeps every ring.
The \emph{response to edited rings} $\gamma$ is the change in prediction per edited ring after subtracting the sham warp's change on the same disc: 1 for an exact counter and 0 for a predictor that ignores the rings.

The controls respond as their construction implies (\cref{tab:known}).
On synthetic discs ResNet-18 tracks the edited count: it follows all three edits almost one for one and barely responds to size, also when the disc grows with its count and the silhouette-only model reaches about two thirds of its gain.
That silhouette-only model responds to size and to none of the edits (\cref{sec:s-synth}).
CS-TRD~\cite{marichal2025cstrd}, a ring detector without learned parameters, follows insertion and inner removal almost exactly on UruDendro.

Plain ring removal, the most direct test of counting, gives misleading evidence in two ways.
First, the warp that closes the gap changes the image by itself: on UruDendro4 the sham warp, which keeps every ring, costs CS-TRD as many rings as removal does, so the drop under removal mixes the removed rings with the effect of the warp; we therefore subtract the sham warp and read the edits on UruDendro, whose discs need a smaller stretch (\cref{sec:s-remove}).
Second, with the sham warp subtracted, the bias-only model~\cite{clark2019dont}, DINOv2 trained with the same recipe on its plantation's median count instead of each disc's count, follows removal and insertion about as much as CS-TRD does.
It still sees the rings and may use ring features that tell the plantations apart; the experiment thus shows that counter-like responses arise without individual ring-count supervision.
Only inner removal, which leaves the outer band in place, separates the two: CS-TRD follows it almost one for one and the bias-only model barely responds.

\subsection{What the full-input models use}
\label{sec:follow}
\label{sec:remove}

\begin{figure}[t]
\centering
\IfFileExists{figures/fig6_removal.pdf}{\includegraphics[width=\linewidth]{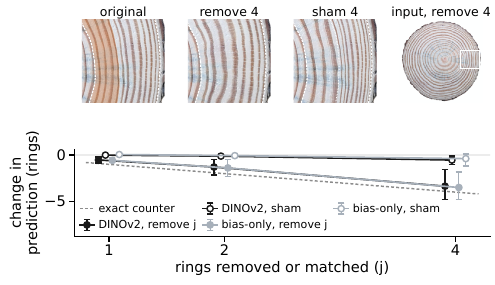}}{\fbox{\parbox{0.95\linewidth}{\centering Fig.\ 6 placeholder}}}
\caption{\textbf{Removing rings inside an unchanged outline lowers DINOv2's prediction on UruDendro as much as that of a bias-only model trained only on the plantation's median count; a sham warp that keeps every ring moves both far less.}
Top: one disc of the older plantation, original (shaded: the four rings that are removed), with four rings removed, and with the sham warp, which keeps every ring and stretches the inner half of the band by the same factor; white lines: the boundaries of the warped band, the same in every panel. Right: the whole disc with four rings removed at the model's $224\times224$ input, box marking the crop.
Bottom: mean change in prediction of DINOv2 (black) and the bias-only model (grey) on the \UeFImages{} discs of the older plantation, from \UeFTrees{} trees, with 95\% intervals over trees, against the rings removed $j$ or, for the sham warp, the $j$ whose stretch it matches; dashed: exact counter.}
\label{fig:removal}
\end{figure}

On UruDendro, DINOv2 responds to the three edits as the bias-only model does (\cref{tab:known}).
Removing four rings on the older plantation, the only one whose discs can lose four rings within the training labels, lowers DINOv2's mean prediction by more than three rings and the sham warp by about half a ring, and the bias-only model responds about as much (\cref{fig:removal}); to inner removal both respond little.
Under removal alone, DINOv2 would pass for a counter.
Within each plantation its predictions barely follow the count, and the low-learning-rate DINOv2, with a lower MAE, has about the same $\gamma$ (\cref{sec:s-remove}).
Occluding each disc's interior with its mean colour returns DINOv2's MAE to near the median baseline, but the occluded disc still shows its plantation, which alone predicts the count better than DINOv2 (\cref{tab:ladder}, \cref{sec:s-p1r}).

The otolith benchmarks annotate no ring, so we test their full-input models with a \emph{cue conflict}~\cite{geirhos2019texture}: the interior of one test otolith is warped into the outline of another, which also scales its rings to the second otolith's size (\cref{fig:inputs}, bottom), and a least-squares fit of the prediction on the two ages gives the second otolith's share of the weight, a measure of the model's relative sensitivity to the outline and the interior.
On Greenland halibut, where the frame fixes the scale, the age of the otolith that gives the outline takes about three quarters of the weight in ResNet-18's prediction; on North Sea, where each image is cropped to its otolith, it takes almost none, and ResNet-18 responds mainly to the interior (\cref{tab:known}).
Between otoliths of the same size, where the warp leaves the ring spacing nearly unchanged, the outline keeps less than half of the weight on Greenland halibut, more than in a control that warps each interior back into its own outline.
Matching size thus lowers the outline's weight, and what remains goes with the shape of the outline, its background and the uneven stretch of the warp, which this analysis does not separate.
The outline keeps most of the weight at larger inputs and for DINOv2, and on Baltic cod ResNet-18 responds mainly to the interior, as on North Sea (\cref{sec:s-cue}).

The silhouette's share therefore does not reveal which cue the model uses: the model tracks the edited count on synthetic discs, where the silhouette predicts two thirds of the gain, responds mainly to the interior on North Sea, where it predicts about half, and mainly to the outline on Greenland halibut, where it predicts most.

\section{Reliability of model comparisons}
\label{sec:outline}

A comparison between two models can fail for two different reasons: models that rely on different cues respond differently when the object is rescaled, a property of the models and the imaging (\cref{sec:scale,sec:scalepairs}); and the interval around their difference depends on the resampled unit, a property of how the benchmark was sampled (\cref{sec:resolution}).

\subsection{Rescaling the object moves the predictions}
\label{sec:scale}

The rescale changes the apparent size of the object and keeps every ring and the label (\cref{fig:inputs}, top right): for a factor $s<1$, the native image is shrunk by $s$ and centred on a canvas of its own border colour, so that the frame keeps its size and the object fills less of it.
Shrinking also lowers the object's effective resolution and the spacing of its rings in pixels; the resolution round trip and the occluded interior below control for these.
The \emph{size sensitivity} $\beta$ is the mean shift in prediction, in the label's unit, for an object that looks 10\% larger, fitted over $s\in\{0.8,0.9,1\}$.
Making the object look smaller shifts the mean prediction in all but two of the method--benchmark combinations, also when the padded margin shows no edge (\cref{fig:s-scale}, \cref{sec:s-rescale}).

The shift is largest on Greenland halibut, where ResNet-18 responds mainly to the otolith's size and outline (\cref{sec:follow}): a 20\% smaller otolith moves its predictions by more than its MAE.
ResNet-18 on synthetic discs, which tracks the edited count, barely responds (\cref{tab:known}).
Blur explains little of it: a round trip through a lower resolution at the $224\times224$ input blurs the rings and keeps the apparent size, and for every method with a positive sensitivity it gives a smaller shift than the rescale (\cref{tab:s-numbers5}).
Apparent size also reaches a counter through resolution: CS-TRD finds about two fewer rings on UruDendro4 when the disc is 20\% smaller.

Methods with nearly the same MAE can shift in opposite directions: on North Sea, a larger-looking otolith reads older to ResNet-18 and younger to ViT-B/16, whose MAEs differ by a hundredth of a year (\cref{sec:s-reversal}).
Most negative sensitivities are on North Sea and Baltic cod, whose images are cropped to the otolith, so that a shrunk otolith no longer fills the frame as in training~\cite{touvron2019fixres}; most of them lose significance once the interior is occluded at every $s$ (\cref{tab:s-negcells}).

\subsection{Rescaling changes method comparisons}
\label{sec:scalepairs}

\begin{figure}[t]
\centering
\includegraphics[width=\linewidth]{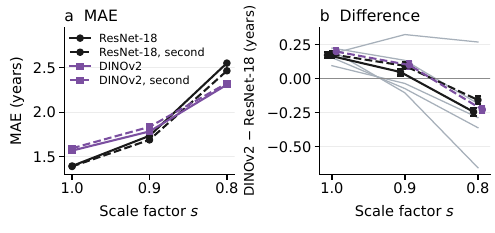}
\caption{\textbf{Shrinking the otolith by 20\% favours DINOv2 over ResNet-18 on Greenland halibut, and under the original recipe reverses their order.}
(a)~Pooled MAE of ResNet-18 and the original-recipe DINOv2 as the otolith is shrunk; dashed: the second retrained ResNet-18 instance and an original-recipe DINOv2 trained with seed 37.
(b)~DINOv2 minus ResNet-18 in MAE with 95\% intervals over fish; solid: the first instances; dashed: the second ResNet-18 (black) and the second DINOv2 (purple); thin lines: the five folds of the first pair, each a separately trained pair of models.}
\label{fig:reversal}
\end{figure}

Because methods respond to the rescale by different amounts, their differences move with it.
Of the \ScalePairs{} method pairs compared on the same images, \ScalePairsInter{} change their MAE difference significantly when the object is 10 or 20\% smaller and \HolmPairs{} after a Holm correction for the number of pairs; with each of two further seeds of every learned method, more than half of the otolith pairs still do (\cref{sec:s-seeds,sec:s-sensitivity}).

The largest change is on Greenland halibut (\cref{fig:reversal}), where ResNet-18's MAE rises faster than DINOv2's as the otolith shrinks: a 20\% smaller otolith lowers DINOv2's MAE relative to ResNet-18's in all six pairings of trained instances, each significantly (\cref{tab:s-reversal}).
Whether their order reverses depends on DINOv2's training recipe.
With the original recipe, DINOv2 has the higher MAE on the original images and the lower one at 80\%, both significantly, as in most of the separately trained fold pairs; with the low-learning-rate recipe, its more accurate one, it matches ResNet-18 on the original images and is better at 80\% (\cref{tab:s-numbers5}).
A comparison on a benchmark whose label grows with the object thus holds at the object scale at which it was measured, which changes between acquisitions with magnification, camera distance and cropping.

\subsection{Independent units set the uncertainty of a difference}
\label{sec:resolution}

The resampled unit changes no model's MAE, only the interval around a difference.
On Baltic cod, whose images come from ten collection sources, resampling sources instead of images reduces the significant method differences from \ResImageBa{} to \ResUnitBa{} of \ResPairsBa{} (\cref{sec:s-resolution}).
The reduction holds under a wild cluster bootstrap built for few clusters and with two further seeds of every learned method (\cref{sec:s-sensitivity,sec:s-seeds}).
With ten sources these intervals are themselves uncertain, and on Baltic cod the most stable evidence comes from the differences that stay significant under every variant.
On North Sea and Greenland halibut, whose units are hundreds of groups and thousands of fish, the count does not change, and on UruDendro4 it rises by one pair (\cref{sec:s-resolution}).

\section{A framework for reliable evaluation of growth-ring age estimation}
\label{sec:protocol}
\label{sec:survey}

Published scores on these tasks rarely report what the framework measures.
Of the \SurN{} learning-based papers on otolith age and tree-ring counting that we surveyed, \SurMulti{} use more than one image per individual and \SurGroup{} of these state that an individual never appears on both sides of a split; only \SurRef{} of the otolith papers compare their model with a ring-free baseline~\cite{ordonez2020explaining,moore2021hoki,martinsen2022age,moen2023cod,zheng2025wacvw}, and none breaks errors down by size (\cref{sec:s-survey}).

\subsection{The framework}
\label{sec:protocolitems}

\begin{table}[t]
\centering
\caption{\textbf{The framework: what each component measures and what accuracy alone leaves open.}}
\label{tab:items}
\scriptsize
\setlength{\tabcolsep}{3pt}
\begin{tabular}{@{}p{0.30\linewidth}p{0.52\linewidth}l@{}}
\toprule
Measure & Accuracy leaves open & Sec. \\
\midrule
\multicolumn{3}{@{}l}{\emph{Predictive information}} \\
Ring-free baselines & how much of the gain needs no ring & \ref{sec:twin} \\
\multicolumn{3}{@{}l}{\emph{Model reliance}} \\
Ring edits, sham warp, controls & how the prediction responds to edited rings, read against controls & \ref{sec:known}, \ref{sec:remove} \\
Cue conflict & relative sensitivity to the outline and the interior & \ref{sec:follow} \\
\multicolumn{3}{@{}l}{\emph{Evaluation reliability}} \\
Label-preserving rescale & whether a comparison holds at another object scale & \ref{sec:scale}, \ref{sec:scalepairs} \\
Independent units & which differences are significant & \ref{sec:resolution} \\
\bottomrule
\end{tabular}
\end{table}

The framework reports a method's accuracy together with three components, taken in the order of the questions that accuracy leaves open (\cref{tab:items}).
Predictive information comes first, because it shows how much of the gain needs no ring.
Model reliance comes next, because what predicts the label does not show what the method uses; the ring edits are read only after a ring detector follows them and a bias-only model responds little to inner removal.
Evaluation reliability comes last, because methods that rely on different cues can change order when the object is rescaled, and the resampled unit changes which differences are significant.
\label{sec:strata}
The rescale needs no label, whereas errors stratified by size within a recorded age mix size with reading error, since with reading error a larger otolith of one recorded age can be truly older (\cref{sec:s-strata,sec:s-readerr}).
The method under test needs no retraining: it is evaluated on edited and rescaled test images, the baselines and controls are trained once per benchmark, and the supplementary code applies the framework to a new method on the same folds and units.

\subsection{What the framework adds to a score}

Together, the components separate benchmarks on which accuracy alone looks alike.
ResNet-18 lowers the median baseline's MAE by a wide margin on both Greenland halibut and North Sea, but on Greenland halibut a fifth of that gain remains beyond native area, the model responds mainly to size and outline, and its order against DINOv2 depends on the otolith's scale; on North Sea more than a third remains and the model responds mainly to the interior.
On UruDendro, DINOv2 has no gain beyond the plantation and responds to the ring edits as the bias-only model does, and on Baltic cod fewer than half of the method differences remain significant once its sources are resampled.

\subsection{Toward readers that count rings}
\label{sec:remedies}

Changing the input lowers the size sensitivity but leaves much of the ring-free gain.
Random-scale augmentation~\cite{moen2018otolith} brings ResNet-18's $\beta$ on Greenland halibut close to zero, yet a silhouette-only model trained the same way still reaches most of its gain, as mitigating one shortcut leaves others~\cite{li2023whac}; the size-standardised input of \citet{ordonez2020explaining} leaves the rescale nothing to act on, while the outline's shape and the finer rings of a larger otolith remain (\cref{sec:s-training}).
Training DINOv2 on pairs of discs, one with rings removed and the label lowered, the other sham-warped, raises its $\gamma$ on UruDendro by \CfDGcUe{} on average over three seeds, significantly for one, without a significant change in MAE (\cref{sec:s-training}).
Readers that locate and count increments~\cite{cayetano2024fish} still read a larger-looking otolith as older on North Sea and Baltic cod, and a release with images on a fixed canvas, a recorded pixel scale and an identifier per individual removes or exposes the ring-free routes of \cref{sec:file,sec:resolution}.

\raggedbottom
\section{Conclusion}
\label{sec:conclusion}

Accuracy on a growth-ring benchmark does not show whether a model reads the rings, because the object grows with them.
We developed an evaluation framework that separates the predictive information in an image from the cues a trained model responds to, and tests how far comparisons between models hold.
On five public benchmarks, ring-free predictors reach much of the full-input model's gain, and the cues the models respond to differ between benchmarks in ways this share does not reveal.
Plain ring removal elicits counter-like responses from a model without individual ring-count supervision, and inner removal, checked on positive and negative controls, separates such a model from a ring detector.
Model rankings change when the object is rescaled, and which differences are significant depends on the independent unit.

The ring edits need an annotation of each ring, which only the tree discs have, the bias-only control a group label that predicts the count, and the silhouette-only model and the rescale an object mask; most full-input models are single trained instances, and population shift is tested on held-out species and years and on one cross-release transfer.

The same questions arise wherever the label grows with the object, as in bone age, and wherever images of one individual or source are not independent.
There, a score supports a claim about what a model reads when it comes with ring-free baselines, validated interventions and intervals over independent units.

\section*{LLM Usage Statement}
We used LLM tools (Claude, Codex and ChatGPT) to help write and edit the text, write and run code, and code the papers in the survey.
The authors designed the study, checked the results, and take full responsibility for the content.

{
    \small
    \bibliographystyle{ieeenat_fullname}
    \bibliography{main}
}

\clearpage
\twocolumn[{\begin{center}{\Large\bf Supplementary Material\par}\end{center}\vspace{1.5em}}]
\setcounter{section}{0}\setcounter{table}{0}\setcounter{figure}{0}
\renewcommand{\thesection}{S\arabic{section}}\renewcommand{\theHsection}{S\arabic{section}}
\renewcommand{\thetable}{S\arabic{table}}\renewcommand{\theHtable}{S\arabic{table}}
\renewcommand{\thefigure}{S\arabic{figure}}\renewcommand{\theHfigure}{S\arabic{figure}}
\renewcommand{\topfraction}{0.85}
\renewcommand{\dbltopfraction}{0.85}
\renewcommand{\floatpagefraction}{0.6}
\renewcommand{\dblfloatpagefraction}{0.6}

\Cref{sec:s-examples} shows the inputs and edits on fixed examples.
Sections~\ref{sec:s-north}--\ref{sec:s-contract} give the data and training, \ref{sec:s-delta}--\ref{sec:s-synth} predictive information and model reliance (Sec.~\ref{sec:ringfree}), \ref{sec:s-rescale}, \ref{sec:s-reversal} and \ref{sec:s-resolution} the rescale and independent units (Sec.~\ref{sec:outline}), \ref{sec:s-strata} and \ref{sec:s-readerr} size strata, unit weighting, label versions and the size-at-age bias, and \ref{sec:s-survey}--\ref{sec:s-training} the survey, the framework applied to every method and the changes to the input and the training (Sec.~\ref{sec:protocol}).
\Cref{sec:s-sensitivity} checks the sensitivity of the counts, and \cref{tab:s-numbers,tab:s-numbers5} list the numbers behind Sections~\ref{sec:ringfree} to \ref{sec:protocol}.
\Cref{tab:s-p1r} gives separately trained DINOv2 models, and \cref{sec:s-pairs} the agreement between the two otoliths of one fish.
Section numbers without the prefix S refer to the main paper.
Intervals are 95\% percentiles of 20,000 cluster-bootstrap draws of independent units unless stated otherwise.

\begin{table*}[t]
\centering
\caption{\textbf{Terms and symbols of the main paper and this supplement.}}
\label{tab:s-notation}
\footnotesize
\begin{tabular}{@{}>{\raggedright\arraybackslash}p{0.2\textwidth}>{\raggedright\arraybackslash}p{0.77\textwidth}@{}}
\toprule
Symbol or term & Meaning \\
\midrule
MAE & mean absolute error in the label's unit (years, rings, months), pooled over test images \\
Network input & the image a network receives after its transforms (here the whole image resized to $224{\times}224$, or $512{\times}512$ on bone age) \\
Training recipe & candidate grid, augmentations, early stopping and selection rule of a training run \\
Full-input model & the benchmark's trained network: ResNet-18, DINOv2 on UruDendro, ResNet-18 on bone age \\
Silhouette-only model & a partial-input baseline: the full-input model's architecture, network input, folds and training recipe, trained on the object mask \\
Median baseline & training-fold median label; MAE$_\text{med}$ \\
Hand-crafted baseline & ring-free regression on measurements of the object or on metadata, fitted on training folds, either on the network input or on information outside it \\
Area fraction, shape indices & object area over image area; area fraction, perimeter, major and minor axis and aspect ratio of the $224{\times}224$ mask \\
Native area & object area in pixels of the original image \\
Ring-free baselines & the silhouette-only model and the hand-crafted baselines \\
Bias-only model & a model trained only on a known bias~\cite{clark2019dont}: DINOv2 trained on each disc's plantation median instead of its count, so it is never asked to tell discs of one plantation apart \\
Positive control & a reader whose output follows the ring count: ResNet-18 trained on synthetic discs, and the ring detector CS-TRD~\cite{marichal2025cstrd} on UruDendro \\
Negative control & a predictor that sees no ring or has no per-image count to learn: the silhouette-only model on synthetic discs, and the bias-only model \\
$\Delta$ & $\mathrm{MAE}_X-\mathrm{MAE}_\text{method}$, a method's MAE gain over a predictor $X$, in the label's unit \\
A minus B & $\mathrm{MAE}_A-\mathrm{MAE}_B$ \\
$q$ & share of $B$'s MAE gain over the median baseline that $X$ reaches, $(\mathrm{MAE}_\text{med}-\mathrm{MAE}_X)/(\mathrm{MAE}_\text{med}-\mathrm{MAE}_B)$ in \%; $B$ the full-input model unless named \\
$s$, $\beta$ & scale factor; size sensitivity, the mean least-squares slope of the prediction on $\log s$, $s\in\{0.8,0.9,1\}$, scaled to an object 10\% larger, in the label's unit \\
$\beta_\text{rt}$ & $\beta$ with a resolution round trip at the same apparent size in place of the rescale, at the network input unless stated \\
$j$, $\gamma$ & number of edited rings; response to edited rings, the least-squares slope through the origin of the change in prediction on $-j$ ($+j$ for insertion), after subtracting the sham warp's change for the same disc and $j$ \\
Sham warp & sham control for each ring edit: a warp with the edit's stretch factor that keeps every ring; for removal it stretches the inner half of the band \\
Size-at-age bias & mean signed error of the largest fifth by native area minus that of the smallest, within ages \\
Significant & a difference whose 95\% cluster-bootstrap interval excludes zero \\
Size-standardised input & object cropped to its mask box, background set to black and long edge scaled to 896 pixels, as the standardised images of~\cite{ordonez2020explaining} \\
Shape-only model & silhouette-only model trained on the size-standardised silhouette \\
Shape-free input & image warped along rays from its centre so that every outline becomes the same circle, as the shape-free patch of~\cite{cootes2001aam} \\
Occluded interior & object interior replaced by its mean colour, outline kept \\
Cue conflict & interior of one otolith warped into the outline of another~\cite{geirhos2019texture} \\
Native strip, scaled strip, unwrapped & radial cross-sections: a $10^\circ$ wedge at native scale, the same wedge with each ray scaled to the outline, and the whole object unwrapped with each ray scaled to the outline \\
Radial counters T1, T2 & training-free ring counters: peaks of a polar intensity profile (T1) and ring candidates linked across neighbouring rays (T2) \\
ViT-B/16 probe, DINOv2 probe & ridge regression on frozen ViT-B/16 and DINOv2 features \\
\bottomrule
\end{tabular}

\end{table*}

\Cref{tab:s-notation} collects the terms of the main paper and this supplement.

\section{Inputs and edits by example}
\label{sec:s-examples}

\begin{figure*}[t]
\centering
\IfFileExists{figures/figS_inputs.pdf}{\includegraphics[width=\textwidth]{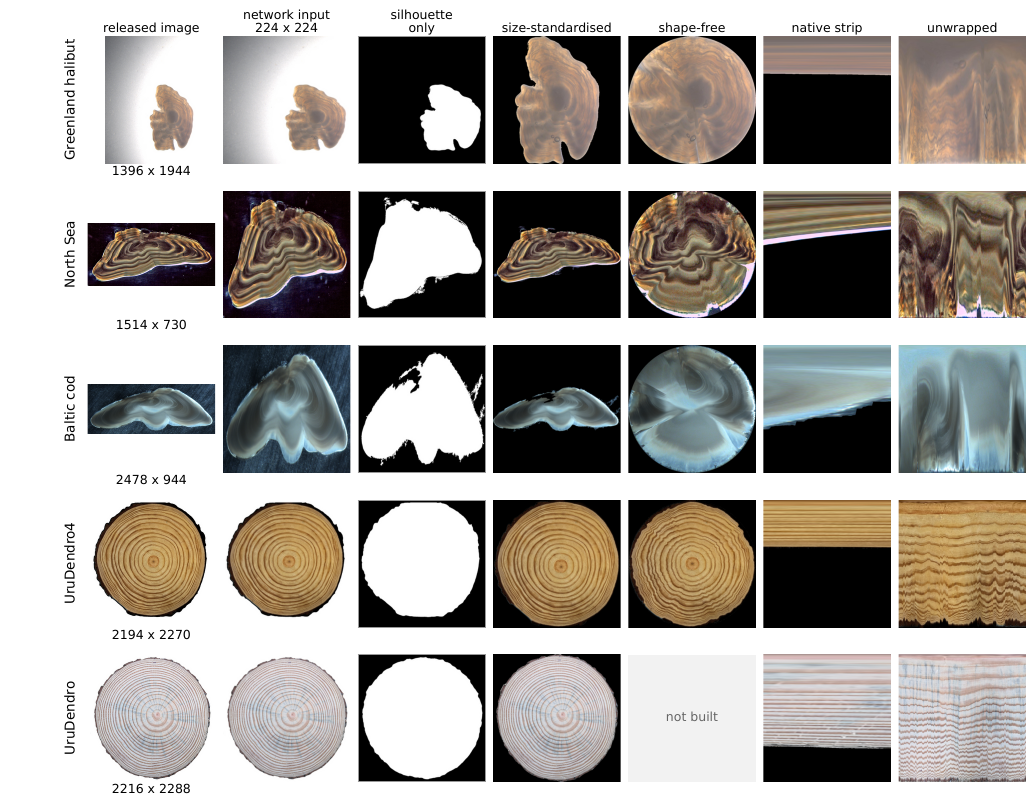}}{\fbox{\parbox[c][4.6in][c]{0.95\textwidth}{\centering \texttt{\detokenize{figS_inputs}}}}}
\caption{\textbf{The silhouette keeps the object's outline and size; the size-standardised input removes the size, and the shape-free input the outline.} Columns: the released image, with its size in pixels; the full-input model's $224\times224$ input, the whole image resized without keeping the aspect ratio; the silhouette-only model's input, the binary silhouette at the same size; the size-standardised input of Sec.~\ref{sec:remedies}; the shape-free input of Sec.~\ref{sec:shapefree}, not built for UruDendro; and the native strip and the unwrapped object of \cref{sec:s-training} at the first of their eight angles. Each image is, in the first test fold, the first by identifier whose label equals the benchmark's median label: \SupExLabelGr, \SupExLabelNo{} and \SupExLabelBa{} years on the otolith benchmarks, \SupExLabelUd{} and \SupExLabelUe{} rings on UruDendro4 and UruDendro.}
\label{fig:s-inputs}
\end{figure*}

\begin{figure*}[t]
\centering
\IfFileExists{figures/figS_cue.pdf}{\includegraphics[width=\textwidth]{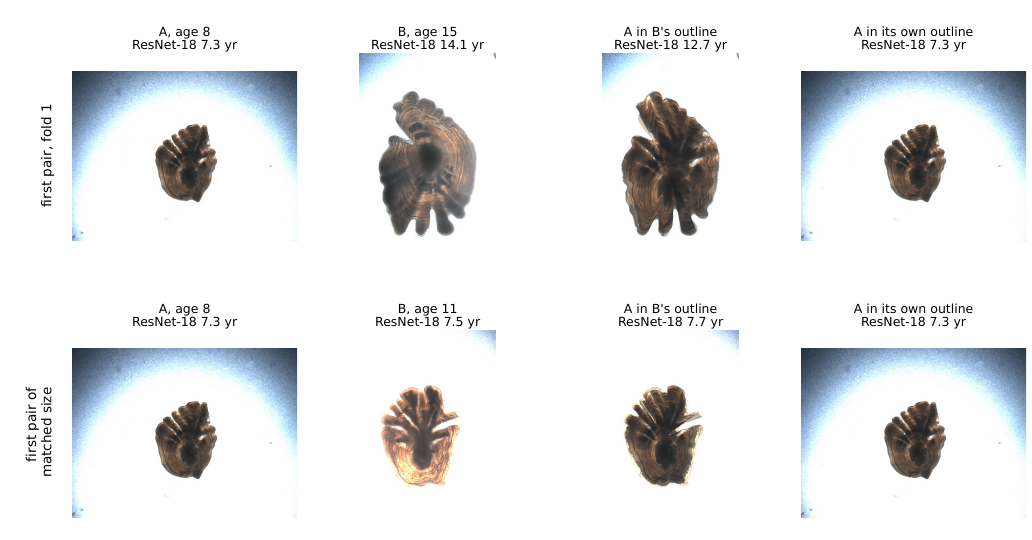}}{\fbox{\parbox[c][2.6in][c]{0.95\textwidth}{\centering \texttt{\detokenize{figS_cue}}}}}
\caption{\textbf{Cue conflict on Greenland halibut: A's interior inside B's larger outline is read nearer B's age than A's.} Otolith A, otolith B, A's interior warped into B's outline, and A warped into its own outline (the control), for the first pair of the first fold (top) and the first pair of matched size (bottom), where the warp leaves the ring spacing nearly unchanged. Titles give the recorded ages and ResNet-18's prediction in years.}
\label{fig:s-cue}
\end{figure*}

\begin{figure*}[t]
\centering
\IfFileExists{figures/figS_ringedits.pdf}{\includegraphics[width=\textwidth]{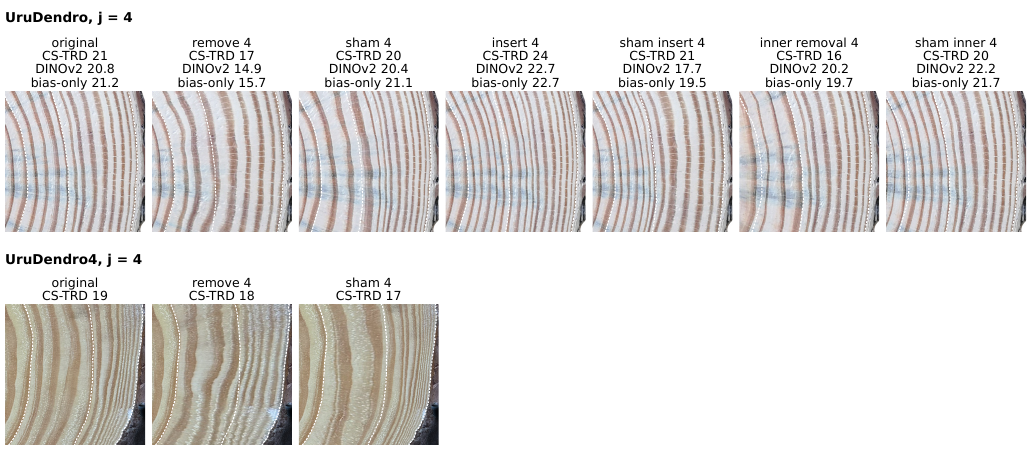}}{\fbox{\parbox[c][3.6in][c]{0.95\textwidth}{\centering \texttt{\detokenize{figS_ringedits}}}}}
\caption{\textbf{On UruDendro, removing four rings lowers DINOv2 and the bias-only model alike; on UruDendro4, the sham warp also lowers CS-TRD's count.} Top: one disc of the older UruDendro plantation, the disc of \cref{fig:removal}, labelled \SupExLabelUe{} rings, with $j=4$: removal (outer rings stretched over the gap), its sham warp, insertion (a copy of four rings, outer band compressed), its sham warp, inner removal (inner rings stretched outward) and its sham warp; lines mark the annotated rings $a$, $a+j$ and $n$. Titles give CS-TRD's count at native resolution and the mean prediction over three seeds of DINOv2 and of the bias-only model of Sec.~\ref{sec:known}. Bottom: the first UruDendro4 disc by identifier that enters ring removal at $j=4$, labelled \SupExLabelUdRm{} rings, under removal and its sham warp, which stretch the outer band further than on UruDendro.}
\label{fig:s-ringedits}
\end{figure*}

\begin{figure*}[t]
\centering
\IfFileExists{figures/figS_size.pdf}{\includegraphics[width=\textwidth]{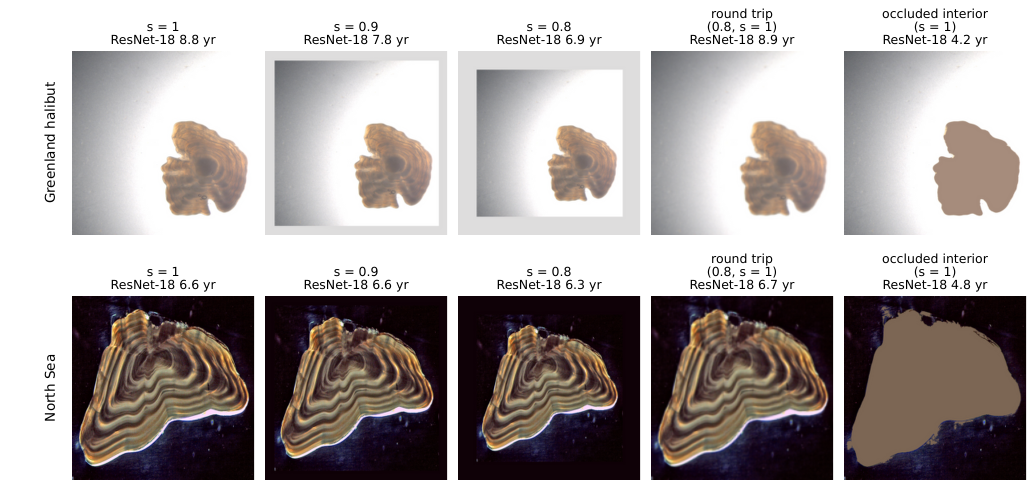}}{\fbox{\parbox[c][2.6in][c]{0.95\textwidth}{\centering \texttt{\detokenize{figS_size}}}}}
\caption{\textbf{Shrinking the otolith lowers ResNet-18's prediction on Greenland halibut; a resolution round trip at full size does not.} The Greenland halibut and North Sea images of \cref{fig:s-inputs}, recorded ages \SupExLabelGr{} and \SupExLabelNo{} years, at the network input: shrunk to $s=0.9$ and $0.8$ and padded with the border colour, after a round trip through the resolution of $s=0.8$ at full apparent size, and with the interior occluded by its mean colour. Titles give the prediction in years of the ResNet-18 used for the rescale (\cref{tab:s-instances}).}
\label{fig:s-size}
\end{figure*}

\Cref{fig:s-inputs} shows the inputs of the main paper on fixed examples; the cue conflict, the ring edits and the rescale are shown in \cref{fig:s-cue,fig:s-ringedits,fig:s-size}, next to their analyses. RSNA radiographs are not shown.

\section{The North Sea release and its four species}
\label{sec:s-north}

\begin{table*}[t]
\centering
\caption{\textbf{Within each species of the North Sea release, file area tracks age.}
Images / groups: released images and recorded groups.
$\rho$: Spearman correlation of file area with age, with an interval over recorded groups.
MAEs in years for the median baseline, the full-input model ResNet-18 and the file-area baseline, all scored within the species; $q$ is the share of ResNet-18's MAE gain over the median baseline that the file-area baseline reaches.}
\label{tab:s-north}
\scriptsize
\setlength{\tabcolsep}{3pt}
\begin{tabular}{@{}lccccccc@{}}
\toprule
Species & Images / groups & Ages & $\rho$ (file area, age) & Median & ResNet-18 & File area & $q$ of file area (\%) \\
\midrule
Cod & 194 / 192 & 1--11 & 0.88{\scriptsize\,[0.84, 0.91]} & 2.61 & 0.50 & 1.33 & 60.5{\scriptsize\,[52.2, 67.9]} \\
Saithe & 351 / 349 & 2--11 & 0.90{\scriptsize\,[0.86, 0.92]} & 2.03 & 0.46 & 0.92 & 70.8{\scriptsize\,[65.5, 75.8]} \\
Haddock & 78 / 78 & 1--11 & 0.81{\scriptsize\,[0.71, 0.88]} & 2.03 & 0.59 & 1.74 & 19.8{\scriptsize\,[\ensuremath{-}8.2, 42.0]} \\
Whiting & 37 / 37 & 1--10 & 0.84{\scriptsize\,[0.69, 0.93]} & 2.54 & 0.65 & 1.56 & 51.8{\scriptsize\,[9.1, 75.6]} \\
\bottomrule
\end{tabular}

\end{table*}

The North Sea release holds \NorthRelN{} otolith images of four gadoid species.
The species of each image comes from the authors' species map~\cite{cayetano2024fish}.
Folds and bootstrap draws follow the recorded group, the released identifier without its trailing age; the \NorthRelN{} images form \UnitsNo{} groups, \NorthGroupsTwo{} of them with two images.

File area tracks age within each species as well (\cref{tab:s-north}): the file-area baseline reaches more than half of ResNet-18's gain on cod, saithe and whiting, and about a fifth, with an interval that includes zero, on haddock.

\section{Tree discs and bone age}
\label{sec:s-background}

Both tree benchmarks are scored on cross-section images with the background removed, the input of their benchmark models; the disc mask of the silhouette-only model and the hand-crafted baselines is the alpha channel of these images.
Removing the background leaves the frame in place.
The original photograph and the background-removed image have the same width and height, and on all but one of the \FrameN{} images the disc occupies the same pixels; on the remaining UruDendro image it is shifted by a few pixels, so the silhouettes from the original photographs are the same up to this shift.

\paragraph{RSNA bone age.}
\label{sec:s-bone}
RSNA pediatric bone age~\cite{halabi2019rsna} releases \BoneRelN{} labelled training and validation radiographs of the hand, each with a bone age in months and the patient's sex and no patient identifier, so the image is the unit of folds and intervals.
The radiographs are public and de-identified, so this secondary analysis had no IRB review.
The silhouettes come from the Efficient-UNet hand masks published with Deeplasia~\cite{rassmann2024deeplasia,rassmann2023masks}.
\BoneN{} images have a mask with the image's identifier and native width and height; the other \BoneExcl{} are left out of both models.
The masks follow the hand, with local errors at fingers and forearm.
Five folds are stratified by bone-age quintile.
ResNet-18 and its silhouette-only model are trained with the recipe for hand radiographs of \cref{tab:s-recipes}, at a $512{\times}512$ input; the hand-crafted baselines on the network input are computed at $224{\times}224$ as on the other benchmarks.
With the recipe of the other benchmarks at $224{\times}224$, ResNet-18 reaches an MAE of \BoneOneMaeFull{} months and its silhouette-only model \BoneOneMaeTwin, a share of $\BoneOneQTwin\%\iv{\BoneOneQTwinLo}{\BoneOneQTwinHi}$; the recipe for hand radiographs lowers the two MAEs by $\BoneDropFull\iv{\BoneDropLoFull}{\BoneDropHiFull}$ and $\BoneDropTwin\iv{\BoneDropLoTwin}{\BoneDropHiTwin}$ months on the same images and gives the bone-age row of \cref{tab:ladder}.
The hand-crafted baselines are those of \cref{tab:ladder}, fitted by the same rules, plus the training-fold median bone age of each sex; sex is not a network input.

The silhouette-only model's $q$ exceeds that of every hand-crafted baseline significantly, by at least $\BoneTwinOverNat\iv{\BoneTwinOverNatLo}{\BoneTwinOverNatHi}$ percentage points, against native hand area.
The area fraction reaches almost none of ResNet-18's gain, $q=\BoneQFrac\%$, the shape indices $\BoneQShape\%$ and native hand area $\BoneQNat\%$, so the silhouette-only model reads the form of the hand rather than its share of the frame.
The silhouette-only model's MAE is $\BoneDTwin\iv{\BoneDTwinLo}{\BoneDTwinHi}$ months above ResNet-18's.
Split by sex with the same predictions, the silhouette-only model keeps $\BoneQTwinMale\%\iv{\BoneQTwinMaleLo}{\BoneQTwinMaleHi}$ of ResNet-18's gain on the \BoneNMale{} images of boys and $\BoneQTwinFemale\%\iv{\BoneQTwinFemaleLo}{\BoneQTwinFemaleHi}$ on the \BoneNFemale{} images of girls.
ResNet-18's size sensitivity on bone age is $\BoneBetaFull\iv{\BoneBetaFullLo}{\BoneBetaFullHi}$ months and its silhouette-only model's $\BoneBetaTwin\iv{\BoneBetaTwinLo}{\BoneBetaTwinHi}$, against \BoneOneBetaFull{} and \BoneOneBetaTwin{} under the recipe of the other benchmarks.
DINOv2 trained with the low-learning-rate recipe at $224\times224$ reaches an MAE of \StrBoneMae{} months, against \BoneMaeConst{} for the median baseline.

\section{Training recipes and model instances}
\label{sec:s-recipes}

\begin{table*}[t]
\centering
\caption{\textbf{Training recipes.}
Every learned method and its silhouette-only model follow the rows above the line, with seed 13 and further seeds where stated; the rows below give the variants of \cref{tab:s-instances}, which otherwise follow the same recipe.}
\label{tab:s-recipes}
\footnotesize
\begin{tabular}{@{}p{0.17\linewidth}p{0.79\linewidth}@{}}
\toprule
Setting & Recipe \\
\midrule
Networks & ResNet-18~\cite{he2016resnet} and ViT-B/16~\cite{dosovitskiy2021vit} with the torchvision ImageNet-1k weights, DINOv2 ViT-B/14~\cite{oquab2024dinov2} with its released weights; one linear output unit on the pooled feature (ResNet-18) or the class token; all weights are trained \\
Network input & the whole image resized to $224\times224$ without preserving aspect ratio, normalised by the ImageNet mean and standard deviation \\
Augmentation & rotation by a random angle up to $360^\circ$, horizontal flip, brightness and contrast jitter of 0.2 \\
Loss and optimiser & smooth L1 loss with threshold 1 on the label; AdamW~\cite{loshchilov2019adamw}, gradient-norm clipping at 1, linear warm-up over the first 5\% of the step cap and a constant rate after it, 32-bit floating point \\
Candidates and selection & learning rates $\{10^{-4}, 3{\times}10^{-4}, 10^{-3}\}$ crossed with weight decays $\{0, 10^{-4}\}$; each candidate keeps the epoch with the lowest validation MAE, and the candidate with the lowest validation MAE gives the test predictions \\
Batch and length & 8 images per batch (4 on the tree benchmarks), gradients accumulated over 64 images per step; at most 300 epochs and 3,000 steps on Greenland halibut and bone age, 2,000 on North Sea and Baltic cod and 1,200 on the tree benchmarks; training stops after 8 epochs without a lower validation MAE \\
Validation part & Greenland halibut and North Sea: units are dealt into five folds stratified by their youngest age (on North Sea also by the prefix of each image name); fold $i$ tests, fold $i+1$ validates and the other three train. Baltic cod: folds 1 to 6 each test one of the six sources with at least 75 images and validate on two other such sources; fold 7 tests the four smaller sources and validates on two large ones. UruDendro4: each of six folds tests four trees and validates on four others. UruDendro: each of five folds by tree splits its training trees into training and validation trees in the ratio 70:15. Bone age: within the four training folds, images are split into training and validation in the ratio 14:3 \\
Probes & class-token features of the frozen ViT-B/16 and DINOv2 ViT-B/14 at the network input, standardised on the training part; ridge regression with $\alpha\in\{10^{-1}, 1, \dots, 10^{5}\}$ chosen by validation MAE \\
T1, T2 & fixed parameters; each count uses its test image alone \\
Silhouette-only model & the full-input model's recipe, with the native-size silhouette in place of the image \\
\midrule
Minimum training length & early stopping only from epoch 38; DINOv2 (a) on UruDendro4 \\
Low-learning-rate recipe & learning rates $\{10^{-5}, 3{\times}10^{-5}\}$; DINOv2 of \cref{tab:protocol} on the otolith benchmarks; with the minimum training length for DINOv2 (b) on UruDendro4, without it on the otolith benchmarks and bone age \\
Larger input & $448\times448$ or $600\times600$ in place of $224\times224$, 64 images per step \\
Hand radiographs & $512\times512$ input, rotation by up to $20^\circ$, at most 6,000 steps, learning rates $\{10^{-4}, 3{\times}10^{-4}, 10^{-3}\}$ with weight decay $10^{-4}$; ResNet-18 and its silhouette-only model on bone age \\
Random-scale augmentation & as in \cref{sec:s-training} \\
Size-standardised input & as in \cref{sec:s-training} \\
\bottomrule
\end{tabular}

\end{table*}

\begin{table*}[t]
\centering
\caption{\textbf{Which trained instance on the original images enters which analysis.}
All instances share the benchmark's network input and folds; MAE on the original images. The first and second retrained ResNet-18 instances are two separate training runs, each with its own silhouette-only model. Models trained on other inputs or targets (silhouette-only, shape-only, shape-free, cross-section, paired-training and bias-only models) are described in their sections.}
\label{tab:s-instances}
\scriptsize
\setlength{\tabcolsep}{3pt}
\begin{tabular}{@{}>{\raggedright\arraybackslash}p{0.19\textwidth}>{\raggedright\arraybackslash}p{0.29\textwidth}c>{\raggedright\arraybackslash}p{0.36\textwidth}@{}}
\toprule
Benchmark, method & Instance & MAE & Used for \\
\midrule
Greenland halibut, ResNet-18 & benchmark model & \ValMaeFrozenGr & Tab.~\ref{tab:ladder}, Tab.~\ref{tab:protocol}, silhouette-only model share \\
 & retrained, first instance, seeds 13, 37, 101 & \ValMaeRetrainGr{} (13) & rescale, occluded interior, $224{\times}224$ reference for the larger inputs and the cue conflict, \cref{fig:inputs} top with its silhouette-only model, silhouette-only model seeds, method comparisons over seeds \\
 & larger input, as the first instance, seed 13 & \HrMaeFullFourFourEightGr, \HrMaeFullSixHundredGr & larger input at 448 and 600, cue conflict at 448 and 600 \\
 & retrained with its silhouette-only model, second instance, seed 13 & \AugMaeAGr & second instance, training changes, cue conflict (\cref{fig:inputs} bottom), shape-free and size-standardised inputs, shape-only model, held-out years \\
 & random-scale augmentation, as the second instance, seed 13 & \AugMaeBGr & training changes \\
Greenland halibut, DINOv2 & low-learning-rate recipe, seed 13 & \StrMaeGr & Tab.~\ref{tab:protocol}, most accurate model, rescale, occluded interior, cue conflict, size-standardised input, size spread per age \\
 & low-learning-rate recipe, seeds 37, 101 & \SeedsMaeGrDino & method comparisons over seeds (\cref{sec:s-seeds}) \\
 & original recipe, retrained, seed 13 & \ScaleMaeGrDinoOne & reversal under the rescale (Sec.~\ref{sec:scalepairs}), occluded interior \\
 & original recipe, retrained, seed 37 & \DtGrSevenMae & rescale pairings with seed 37 (\cref{tab:s-reversal}) \\
North Sea, Baltic cod, all methods but DINOv2 & benchmark models (MAE of ResNet-18) & \ValMaeFrozenNo, \ValMaeFrozenBa & Tab.~\ref{tab:ladder}, Tab.~\ref{tab:protocol}, rescale, occluded interior \\
North Sea, Baltic cod, DINOv2 & original recipe, benchmark models & \DinoMainMaeNo, \DinoMainMaeBa & occluded interior, silhouette-only models of each method \\
North Sea, Baltic cod, ResNet-18 & retrained, first instance, seeds 13, 37, 101 & \SeedMaeFullNo, \SeedMaeFullBa{} (13) & silhouette-only model seeds, method comparisons over seeds \\
North Sea, Baltic cod, ViT-B/16 and DINOv2 & seeds 37, 101; DINOv2 with the low-learning-rate recipe & \SeedsMaeMinNo--\SeedsMaeMaxNo, \SeedsMaeMinBa--\SeedsMaeMaxBa & method comparisons over seeds (\cref{sec:s-seeds}) \\
North Sea, ResNet-18 & retrained with its silhouette-only model, second instance, seed 13 & \AugMaeANo & training changes, cue conflict, counting readers, shape-free and size-standardised inputs, shape-only model, held-out species \\
 & random-scale augmentation, as the second instance, seed 13 & \AugMaeBNo & training changes \\
Baltic cod, ResNet-18 & retrained with its silhouette-only model, second instance, seed 13 & \AugMaeABa & training changes, counting readers, cue conflict, shape-free and size-standardised inputs, shape-only model \\
 & random-scale augmentation, as the second instance, seed 13 & \AugMaeBBa & training changes \\
North Sea, Baltic cod, DINOv2 & low-learning-rate recipe, seed 13 & \DinoLowMaeNo, \DinoLowMaeBa & Tab.~\ref{tab:protocol}, rescale, occluded interior, held-out species, size-standardised input \\
UruDendro4, ResNet-18 & benchmark model & \ValMaeFrozenUd & tables, ring removal, rescale, occluded interior \\
 & retrained at 224, seeds 13, 37, 101 & \HrMaeFullTwoTwoFourUd{} (13) & 448 comparison, silhouette-only model seeds \\
 & larger input at 448, as the first instance, seed 13 & \HrMaeFullFourFourEightUd & larger input \\
 & retrained with its silhouette-only model, second instance, seed 13 & \AugMaeAUd & training changes, shape-free and size-standardised inputs \\
 & random-scale augmentation, as the second instance, seed 13 & \AugMaeBUd & training changes \\
UruDendro4, DINOv2 & benchmark model & \SupPhDinoMae & Tab.~\ref{tab:protocol} \\
 & minimum training length, seed 13 & \SupPhPcOneMae & rescale (a), ring removal, occluded interior \\
 & low-learning-rate recipe, seed 13 & \SupPhLowMae & rescale (b), ring removal, occluded interior \\
 & low-learning-rate recipe without the minimum training length, seed 13 & \DinoLowMaeUd & size-standardised input \\
UruDendro, DINOv2 & retrained, seeds 13, 37, 101 & \ValMaeFrozenUe{} (mean) & Tab.~\ref{tab:ladder}, Tab.~\ref{tab:protocol}, silhouette-only model share \\
 & retrained, seeds 13, 37, 101 & \ValMaeRetrainUe{} (mean) & occluded interior, rescale, ring removal, size-standardised input (13) \\
 & low-learning-rate recipe, seed 13 & \DinoLowMaeUe & size-standardised input, ring removal \\
RSNA bone age, ResNet-18 & hand-radiograph recipe, seed 13 & \BoneMaeFull & Tab.~\ref{tab:ladder}, silhouette-only model share, rescale \\
 & recipe of the other benchmarks at $224\times224$, seed 13 & \BoneOneMaeFull & share under the recipe of the other benchmarks (\cref{sec:s-bone}) \\
RSNA bone age, DINOv2 & low-learning-rate recipe, seed 13 & \StrBoneMae & DINOv2 on bone age (\cref{tab:s-numbers}) \\
\bottomrule
\end{tabular}

\end{table*}

\Cref{tab:s-recipes} gives the training recipe of every learned method; training, early stopping and selection use only the training and validation folds.
On Greenland halibut, ResNet-18's out-of-fold mean squared error is \MseGrOne{} years$^2$ per image and \MseGrPair{} for the \MsePairsN{} fish whose two otolith predictions are averaged, above the \MoenMseOne{} and \MoenMsePair{} that \citet{moen2018otolith} report with Inception v3 at $400\times400$ pixels on \MoenPairs{} test pairs.
DINOv2 trained with the low-learning-rate recipe has a lower MAE than under the original recipe on every benchmark (\cref{tab:s-instances}); on Greenland halibut it reaches \DinoLowMaeGr{} years against \DinoMainMaeGr{} for the benchmark model of the original recipe.
\Cref{tab:protocol} uses it on the three otolith benchmarks and the original recipe on the tree discs.
Under the original recipe, DINOv2 selects a checkpoint inside the warm-up in all \CellsUe{} UruDendro runs and in \WarmBa{} of \CellsBa{} Baltic runs, and an endpoint of the learning-rate grid in \LrEndUe{} and \LrEndBa{} of these runs.
Retraining with a different stopping and selection rule and its own random seeds for the candidates changes mean MAE by $\StopMeanUe$ rings on UruDendro and $\StopMeanBa$ years on Baltic cod.

\label{sec:s-instances}
\Cref{tab:s-instances} maps each trained instance to the analyses that use it.
Tables~\ref{tab:ladder} and \ref{tab:protocol} of the main paper use the benchmark models' out-of-fold predictions, except for DINOv2 on the otolith benchmarks (low-learning-rate recipe) and on UruDendro (retrained with three seeds) and the bone-age models (recipe for hand radiographs); on Greenland halibut the rescale and the occluded interior use the first retrained ResNet-18 instance, whose MAE is nearly that of the benchmark model, and the cue conflict the second (\cref{tab:s-instances}).

Every analysis in the main paper follows rules written before its results, except these post hoc analyses: the changes of method pairs under the rescale, the plantation baseline and its combination with sampling height (\cref{sec:s-delta}), the split of ring removal by plantation, the cue conflict at 448 and 600 pixels (\cref{sec:s-cue}), the size sensitivities of the augmented silhouette-only models and the seed-by-seed comparison of paired training (\cref{sec:s-training}), and the checks of \cref{sec:s-sensitivity}.
The shape-free input and the radial cross-sections (\cref{sec:s-training}) were exploratory, and the reversal rule of \cref{tab:s-reversal} was fixed before the second original-recipe DINOv2 was trained.

\section{UruDendro4 under two further training recipes}
\label{sec:s-contract}

\begin{table*}[t]
\centering
\caption{\textbf{On UruDendro4, the sampling height has a lower MAE than every model under every training recipe.}
All rows score the same \SupPhImages{} images of \SupPhTrees{} trees in the same six folds with seed 13.
$\Delta$ is baseline MAE minus model MAE, in rings, with intervals over trees; $q$ is the share of the model's MAE gain over the median baseline that the shape indices reach.}
\label{tab:s-contract}
\scriptsize
\setlength{\tabcolsep}{4pt}
\begin{tabular}{@{}lccccc@{}}
\toprule
Model and recipe & MAE & $\Delta$ over median baseline & $\Delta$ over shape indices & $q$ of shape indices (\%) & $\Delta$ over sampling height \\
\midrule
ResNet-18, original recipe & 0.82 & 0.85{\scriptsize\,[0.68, 1.00]} & 0.34{\scriptsize\,[0.18, 0.49]} & 60.5 & \ensuremath{-}0.55{\scriptsize\,[\ensuremath{-}0.71, \ensuremath{-}0.40]} \\
ViT-B/16, original recipe & 0.87 & 0.80{\scriptsize\,[0.65, 0.94]} & 0.29{\scriptsize\,[0.16, 0.41]} & 64.2 & \ensuremath{-}0.60{\scriptsize\,[\ensuremath{-}0.74, \ensuremath{-}0.47]} \\
DINOv2, original recipe & 1.03 & 0.64{\scriptsize\,[0.42, 0.83]} & 0.12{\scriptsize\,[\ensuremath{-}0.07, 0.31]} & 80.7 & \ensuremath{-}0.77{\scriptsize\,[\ensuremath{-}0.97, \ensuremath{-}0.58]} \\
DINOv2, minimum training length & 1.01 & 0.65{\scriptsize\,[0.48, 0.83]} & 0.14{\scriptsize\,[\ensuremath{-}0.03, 0.30]} & 78.6 & \ensuremath{-}0.75{\scriptsize\,[\ensuremath{-}0.93, \ensuremath{-}0.57]} \\
DINOv2, low learning rate & 0.65 & 1.02{\scriptsize\,[0.87, 1.14]} & 0.50{\scriptsize\,[0.38, 0.63]} & 50.7 & \ensuremath{-}0.39{\scriptsize\,[\ensuremath{-}0.54, \ensuremath{-}0.23]} \\
\bottomrule
\end{tabular}

\end{table*}

On UruDendro4, the sampling height, with an MAE of \SupPhHeightMae{} rings, stays below every image model (\cref{tab:s-contract}), including the most accurate, DINOv2 trained with the low-learning-rate recipe and the minimum training length (\cref{tab:s-recipes}).
The shape indices still reach half of this DINOv2's MAE gain over the median baseline.
Under the minimum training length alone, ResNet-18 and ViT-B/16 give the same prediction as under the original recipe on every image, and DINOv2's MAE barely changes.

\section{Hand-crafted baselines}
\label{sec:s-delta}

\begin{table*}[t]
\centering
\caption{\textbf{Every hand-crafted baseline has a higher MAE than the full-input model, except the sampling height and the plantation on the tree discs.}
The hand-crafted baselines of \cref{tab:ladder} as $\Delta=\mathrm{MAE}_X-\mathrm{MAE}_\text{full}$ with a 95\% cluster-bootstrap interval, in years for otoliths and rings for trees.
$^\S$Sampling year on Greenland halibut, species on North Sea, sampling height on UruDendro4, plantation on UruDendro.
$^\dagger$MAEs averaged over three seeds.}
\label{tab:s-delta}
\scriptsize
\setlength{\tabcolsep}{3.2pt}
\begin{tabular}{@{}lllcc|cc|cccc@{}}
\toprule
 & & Full-input & \multicolumn{2}{c|}{MAE} & \multicolumn{2}{c|}{Network input} & \multicolumn{4}{c}{Outside the input} \\
Benchmark & Units & model & Full & Median & Area fraction & Shape indices & Native area & File $W{\times}H$ & File $W$, $H$ & Metadata$^\S$ \\
\midrule
Greenland halibut & 4,766 fish & ResNet-18 & 1.40 & 3.50 & 0.61 & 0.65 & 0.41 & 2.10 & 2.11 & 1.19 \\
 & & & & & {\tiny [0.57, 0.66]} & {\tiny [0.60, 0.70]} & {\tiny [0.37, 0.45]} & {\tiny [2.03, 2.18]} & {\tiny [2.03, 2.19]} & {\tiny [1.13, 1.25]} \\[1pt]
North Sea & 656 groups & ResNet-18 & 0.50 & 2.23 & 1.22 & 1.14 & 0.65 & 0.68 & 0.92 & 1.51 \\
 & & & & & {\tiny [1.13, 1.32]} & {\tiny [1.04, 1.24]} & {\tiny [0.58, 0.73]} & {\tiny [0.60, 0.75]} & {\tiny [0.84, 0.99]} & {\tiny [1.40, 1.62]} \\[1pt]
Baltic cod & 10 sources & ResNet-18 & 0.35 & 1.26 & 0.63 & 0.57 & 0.44 & 0.38 & 0.35 & -- \\
 & & & & & {\tiny [0.33, 0.96]} & {\tiny [0.35, 0.81]} & {\tiny [0.30, 0.52]} & {\tiny [0.26, 0.46]} & {\tiny [0.21, 0.44]} &  \\[1pt]
UruDendro4 & 24 trees & ResNet-18 & 0.82 & 1.67 & 0.76 & 0.34 & 0.90 & 0.92 & 0.89 & \ensuremath{-}0.55 \\
 & & & & & {\tiny [0.59, 0.91]} & {\tiny [0.18, 0.49]} & {\tiny [0.72, 1.04]} & {\tiny [0.74, 1.07]} & {\tiny [0.71, 1.05]} & {\tiny [\ensuremath{-}0.71, \ensuremath{-}0.40]} \\[1pt]
UruDendro$^\dagger$ & 14 trees & DINOv2 & 1.16 & 3.67 & 2.15 & 2.31 & 2.25 & 2.27 & 2.31 & \ensuremath{-}0.25 \\
 & & & & & {\tiny [1.65, 2.68]} & {\tiny [1.64, 2.90]} & {\tiny [1.81, 2.63]} & {\tiny [1.82, 2.66]} & {\tiny [1.88, 2.77]} & {\tiny [\ensuremath{-}0.47, \ensuremath{-}0.07]} \\[1pt]
\bottomrule
\end{tabular}

\end{table*}

\begin{table*}[t]
\centering
\caption{\textbf{\Cref{tab:ladder} with 95\% cluster-bootstrap intervals.}
Share $q$ of the full-input model's MAE gain over the median baseline in percent, with its interval on the second line. Columns and notes as in \cref{tab:ladder}.}
\label{tab:s-ladder-ci}
\scriptsize
\setlength{\tabcolsep}{3.4pt}
\begin{tabular}{@{}lllcc|c|cc|cccc@{}}
\toprule
 & & Full-input & \multicolumn{2}{c|}{MAE} & Silhouette & \multicolumn{2}{c|}{Network input} & \multicolumn{4}{c}{Outside the input} \\
Benchmark & Units & model & Full & Median & only & Area fraction & Shape indices & Native area & File $W{\times}H$ & File $W$, $H$ & Metadata$^\S$ \\
\midrule
Greenland halibut & 4,766 fish & ResNet-18 & 1.40 & 3.50 & 89.1 & 70.9 & 69.1 & 80.6 & \ensuremath{-}0.2 & \ensuremath{-}0.4 & 43.4 \\
 & & & & & {\tiny [87.7, 90.5]} & {\tiny [68.9, 72.9]} & {\tiny [67.0, 71.2]} & {\tiny [78.6, 82.5]} & {\tiny [\ensuremath{-}0.6, 0.2]} & {\tiny [\ensuremath{-}0.6, \ensuremath{-}0.2]} & {\tiny [40.9, 45.9]} \\[1pt]
North Sea & 656 groups & ResNet-18 & 0.50 & 2.23 & 48.8 & 29.5 & 34.2 & 62.3 & 61.0 & 47.1 & 12.8 \\
 & & & & & {\tiny [43.4, 54.0]} & {\tiny [23.9, 34.6]} & {\tiny [28.8, 39.4]} & {\tiny [57.5, 66.9]} & {\tiny [56.1, 65.6]} & {\tiny [42.9, 51.1]} & {\tiny [6.9, 18.3]} \\[1pt]
Baltic cod & 10 sources & ResNet-18 & 0.35 & 1.26 & 58.3 & 30.5 & 37.6 & 52.0 & 57.8 & 61.2 & -- \\
 & & & & & {\tiny [37.7, 71.1]} & {\tiny [5.4, 58.8]} & {\tiny [16.2, 55.5]} & {\tiny [29.4, 68.5]} & {\tiny [34.6, 72.5]} & {\tiny [40.3, 76.5]} &  \\[1pt]
UruDendro4 & 24 trees & ResNet-18 & 0.82 & 1.67 & 71.1 & 10.6 & 60.5 & \ensuremath{-}5.3 & \ensuremath{-}8.2 & \ensuremath{-}4.5 & 164.8 \\
 & & & & & {\tiny [51.4, 92.7]} & {\tiny [\ensuremath{-}4.7, 23.1]} & {\tiny [48.1, 75.3]} & {\tiny [\ensuremath{-}11.6, 0.4]} & {\tiny [\ensuremath{-}13.3, \ensuremath{-}4.2]} & {\tiny [\ensuremath{-}9.2, \ensuremath{-}0.2]} & {\tiny [142.5, 200.4]} \\[1pt]
UruDendro$^\dagger$ & 14 trees & DINOv2 & 1.16 & 3.67 & 1.0 & 14.4 & 8.1 & 10.5 & 9.7 & 7.9 & 110.1 \\
 & & & & & {\tiny [\ensuremath{-}102.2, 46.5]} & {\tiny [\ensuremath{-}36.2, 37.1]} & {\tiny [\ensuremath{-}61.8, 41.3]} & {\tiny [\ensuremath{-}39.8, 30.0]} & {\tiny [\ensuremath{-}39.8, 28.6]} & {\tiny [\ensuremath{-}54.3, 32.6]} & {\tiny [102.7, 125.2]} \\[1pt]
\midrule
RSNA bone age & 14,013 images & ResNet-18 & 8.8 & 32.9 & 51.3 & 0.1 & 4.2 & 29.8 & 16.1 & 13.9 & 6.4 \\
 & & & & & {\tiny [50.2, 52.5]} & {\tiny [\ensuremath{-}0.5, 0.7]} & {\tiny [3.3, 5.0]} & {\tiny [28.6, 31.0]} & {\tiny [15.0, 17.2]} & {\tiny [12.8, 14.9]} & {\tiny [5.4, 7.4]} \\[1pt]
\bottomrule
\end{tabular}

\end{table*}

The object masks are thresholded against the background colour, with the largest component kept and its holes filled; on bone age the published hand masks are used. The silhouette-only model receives the same mask as a native-size binary image, which then passes through the full-input model's resizing and normalisation.

Every hand-crafted baseline of \cref{tab:ladder} has a higher MAE than the full-input model except the sampling height and the plantation (\cref{tab:s-delta}).
On UruDendro, plantation and sampling height together predict the count better than either alone: the training median of each combination reaches \UeSourceXHeightMae{} rings, below the plantation alone (\UeSourceMae) and below DINOv2 with every seed.
Sampling height alone reaches \UeHeightMae{} rings, against \UeConstOofMae{} for the training median in the same fit.
On UruDendro4, eight shape measurements of the native-resolution mask together reach more than half of the full-input model's gain, $q=\GeoQ\%\iv{\GeoQLo}{\GeoQHi}$, and native area alone none of it ($q=\LadQUdNat\%$).
Single features are fitted by least squares on $\log x$ or by an increasing isotonic map, whichever has the lower validation MAE, several features by least squares, and sampling year, species, sampling height, plantation and sex by training medians.
On Baltic cod every test fold holds sources absent from its training folds, so a source median cannot be fitted.
Against the strongest baseline on the network input alone, every gain is larger than against the strongest of either kind, and significant for every method but DINOv2 on UruDendro4 (\cref{tab:s-protocol}).

\begin{table*}[t]
\centering
\caption{\textbf{\Cref{tab:protocol} with the strongest baseline on the network input.}
$\Delta$: baseline MAE minus method MAE in years for otoliths and rings for trees, with 95\% cluster-bootstrap intervals. Strongest baseline: lowest MAE on the other folds, per test fold, among the baselines on the network input (area fraction, shape indices), or among all hand-crafted ones (adding native area, file dimensions and the metadata of \cref{tab:ladder}). Bold: the interval reaches zero or below. $^\dagger$Mean over three seeds.}
\label{tab:s-protocol}
\scriptsize
\begin{tabular}{@{}lcccc@{}}
\toprule
 & & & \multicolumn{2}{c}{$\Delta$ over the strongest hand-crafted baseline} \\
\cmidrule(l){4-5}
Method & MAE & $\Delta$ over median baseline & on the network input & of either kind \\
\midrule
\multicolumn{5}{@{}l}{\emph{Greenland halibut}\quad strongest baselines: area fraction (network input); native area (either kind)} \\
\quad ResNet-18 & 1.40 & 2.10{\scriptsize\,[2.02, 2.18]} & 0.61{\scriptsize\,[0.57, 0.66]} & 0.41{\scriptsize\,[0.37, 0.45]} \\
\quad ViT-B/16 & 1.41 & 2.09{\scriptsize\,[2.01, 2.17]} & 0.60{\scriptsize\,[0.55, 0.65]} & 0.40{\scriptsize\,[0.35, 0.44]} \\
\quad DINOv2 & 1.38 & 2.12{\scriptsize\,[2.04, 2.20]} & 0.63{\scriptsize\,[0.58, 0.68]} & 0.43{\scriptsize\,[0.38, 0.47]} \\
\quad ViT-B/16 probe & 1.55 & 1.95{\scriptsize\,[1.88, 2.03]} & 0.47{\scriptsize\,[0.42, 0.51]} & 0.26{\scriptsize\,[0.22, 0.30]} \\
\quad DINOv2 probe & 1.53 & 1.97{\scriptsize\,[1.90, 2.05]} & 0.48{\scriptsize\,[0.44, 0.53]} & 0.28{\scriptsize\,[0.24, 0.32]} \\
\midrule
\multicolumn{5}{@{}l}{\emph{North Sea}\quad strongest baselines: shape indices (network input); native area (either kind)} \\
\quad ResNet-18 & 0.50 & 1.73{\scriptsize\,[1.63, 1.84]} & 1.14{\scriptsize\,[1.04, 1.24]} & 0.65{\scriptsize\,[0.58, 0.73]} \\
\quad ViT-B/16 & 0.49 & 1.74{\scriptsize\,[1.63, 1.86]} & 1.15{\scriptsize\,[1.05, 1.25]} & 0.66{\scriptsize\,[0.59, 0.74]} \\
\quad DINOv2 & 0.47 & 1.76{\scriptsize\,[1.64, 1.87]} & 1.16{\scriptsize\,[1.06, 1.26]} & 0.68{\scriptsize\,[0.60, 0.76]} \\
\quad ViT-B/16 probe & 0.70 & 1.53{\scriptsize\,[1.42, 1.65]} & 0.94{\scriptsize\,[0.84, 1.05]} & 0.45{\scriptsize\,[0.37, 0.54]} \\
\quad DINOv2 probe & 0.78 & 1.45{\scriptsize\,[1.34, 1.57]} & 0.86{\scriptsize\,[0.75, 0.96]} & 0.37{\scriptsize\,[0.29, 0.45]} \\
\midrule
\multicolumn{5}{@{}l}{\emph{Baltic cod}\quad strongest baselines: shape indices (network input); file $W$, $H$ (either kind)} \\
\quad ResNet-18 & 0.35 & 0.91{\scriptsize\,[0.62, 1.25]} & 0.57{\scriptsize\,[0.35, 0.81]} & 0.35{\scriptsize\,[0.21, 0.45]} \\
\quad ViT-B/16 & 0.47 & 0.79{\scriptsize\,[0.42, 1.23]} & 0.44{\scriptsize\,[0.09, 0.81]} & \textbf{0.23{\scriptsize\,[\ensuremath{-}0.06, 0.44]}} \\
\quad DINOv2 & 0.47 & 0.78{\scriptsize\,[0.42, 1.21]} & 0.44{\scriptsize\,[0.02, 0.78]} & \textbf{0.23{\scriptsize\,[\ensuremath{-}0.14, 0.47]}} \\
\quad ViT-B/16 probe & 0.59 & 0.67{\scriptsize\,[0.41, 0.88]} & 0.33{\scriptsize\,[0.08, 0.53]} & \textbf{0.11{\scriptsize\,[\ensuremath{-}0.16, 0.33]}} \\
\quad DINOv2 probe & 0.45 & 0.81{\scriptsize\,[0.56, 1.05]} & 0.47{\scriptsize\,[0.27, 0.66]} & 0.25{\scriptsize\,[0.06, 0.40]} \\
\midrule
\multicolumn{5}{@{}l}{\emph{UruDendro4}\quad strongest baselines: shape indices (network input); sampling height (either kind)} \\
\quad ResNet-18 & 0.82 & 0.85{\scriptsize\,[0.68, 1.00]} & 0.34{\scriptsize\,[0.18, 0.49]} & \textbf{\ensuremath{-}0.55{\scriptsize\,[\ensuremath{-}0.71, \ensuremath{-}0.40]}} \\
\quad ViT-B/16 & 0.87 & 0.80{\scriptsize\,[0.65, 0.94]} & 0.29{\scriptsize\,[0.16, 0.41]} & \textbf{\ensuremath{-}0.60{\scriptsize\,[\ensuremath{-}0.74, \ensuremath{-}0.47]}} \\
\quad DINOv2 & 1.03 & 0.64{\scriptsize\,[0.42, 0.83]} & \textbf{0.12{\scriptsize\,[\ensuremath{-}0.07, 0.31]}} & \textbf{\ensuremath{-}0.77{\scriptsize\,[\ensuremath{-}0.97, \ensuremath{-}0.57]}} \\
\midrule
\multicolumn{5}{@{}l}{\emph{UruDendro$^\dagger$}\quad strongest baselines: area fraction (4 folds), shape indices (1) (network input); plantation (either kind)} \\
\quad DINOv2 & 1.16 & 2.51{\scriptsize\,[1.36, 3.65]} & 2.31{\scriptsize\,[1.76, 2.84]} & \textbf{\ensuremath{-}0.25{\scriptsize\,[\ensuremath{-}0.46, \ensuremath{-}0.07]}} \\
\bottomrule
\end{tabular}

\end{table*}

\begin{table}[t]
\centering
\caption{\textbf{A gradient-boosted combination of the hand-crafted measurements and metadata lowers the baseline MAE on Greenland halibut and North Sea.}
MAE of the strongest single hand-crafted baseline of either kind (\cref{tab:protocol}), of the combination on the network-input measurements and on all measurements and metadata, and of the full-input model; $q$ and $\Delta$ with 95\% cluster-bootstrap intervals. $^\dagger$MAEs averaged over three seeds.}
\label{tab:s-comb}
\scriptsize
\setlength{\tabcolsep}{2.4pt}
\resizebox{\linewidth}{!}{%
\begin{tabular}{@{}lcccccc@{}}
\toprule
 & \multicolumn{4}{c}{MAE} & & $\Delta$ of the full-input model \\
\cmidrule(lr){2-5}
Benchmark & Strongest single & Combination, & Combination, & Full-input & $q$ of the & over the \\
 & baseline & network input & all & model & combination (\%) & combination \\
\midrule
Greenland halibut & 1.81 & 1.72 & 1.62 & 1.40 & 89.8\,[88.3, 91.2] & 0.22\,[0.18, 0.25] \\
North Sea & 1.15 & 1.55 & 0.91 & 0.50 & 76.2\,[72.3, 79.9] & 0.41\,[0.35, 0.47] \\
Baltic cod & 0.70 & 0.89 & 0.69 & 0.35 & 63.0\,[35.4, 81.4] & 0.34\,[0.19, 0.44] \\
UruDendro4 & 0.26 & 1.37 & 0.54 & 0.82 & 132.7\,[111.8, 164.3] & \ensuremath{-}0.28\,[\ensuremath{-}0.45, \ensuremath{-}0.11] \\
UruDendro$^\dagger$ & 0.91 & 4.04 & 1.01 & 1.16 & 105.9\,[97.5, 120.1] & \ensuremath{-}0.15\,[\ensuremath{-}0.36, 0.07] \\
\bottomrule
\end{tabular}
}

\end{table}

A gradient-boosted regressor~\cite{friedman2001greedy} on all hand-crafted measurements and metadata together, fitted on the training folds with its learning rate and leaf size chosen on the validation folds, lowers the baseline MAE on the two otolith releases with many units and reaches nine tenths of ResNet-18's gain on Greenland halibut (\cref{tab:s-comb}).
On the tree discs, with a few dozen training discs per fold, it stays above the sampling height and the plantation.
Against the combination alone, \CombBeyondAlone{} of the \ProtPairs{} gains of \cref{tab:protocol} are significant; against whichever of the combination and the strongest single baseline has the lower MAE in each draw, the same \ProtBeyond{} as in that table are.
Choosing the strongest single baseline by nested cross-validation instead, with every candidate refitted without the test fold, changes the choice in \NestChanged{} of \NestSlots{} fold--column cells, moves no $\Delta$ by more than \NestShift{} and keeps \ProtBeyond{} of the \ProtPairs{} gains significant.

\section{The silhouette-only model}
\label{sec:s-twin}

The silhouette-only model's share varies little across seeds on the otolith benchmarks: over three seeds for both networks it moves by at most \SeedRangeOtoMax{} percentage points there and by \SeedRangeUd{} on UruDendro4, where 24 trees leave each seed's interval more than \SeedCiWidthMinUd{} points wide.
With the training-fold mean in place of the median, it moves by at most \ValQTwinMeanCShiftOther{} points on three benchmarks and falls to \ValQTwinBaMeanC\% on Baltic cod, where the mean has MAE \ValMaeConstMeanBa{} against \ValMaeConstBa{} years for the median.
Against the first retrained ResNet-18 instance, it is \ValQTwinGrRe\% on Greenland halibut, \SeedQThirteenNo\% on North Sea, \SeedQThirteenBa\% on Baltic cod and \SeedQThirteenUd\% on UruDendro4.
The silhouette-only models of ViT-B/16 and of the original-recipe DINOv2, built the same way, reach less of their own model's gain, down to \VbMFiveNo\% and \VbDinoNo\% on North Sea; in every point estimate the order is ResNet-18, ViT-B/16, original-recipe DINOv2.
The silhouette-only model of the low-learning-rate DINOv2, the most accurate model on Greenland halibut, reaches $\StrQGr\%\iv{\StrQLoGr}{\StrQHiGr}$ of that model's gain (Sec.~\ref{sec:twin}).
Ranked by MAE and by the MAE gain over their own silhouette-only model, \VbRev{} of the \VbPairs{} method pairs on the four benchmarks come out in opposite orders with both differences significant: ResNet-18 and DINOv2 on Greenland halibut and North Sea, and ViT-B/16 and DINOv2 on North Sea.
In each, the original-recipe DINOv2 has the higher MAE and the larger gain over its own silhouette-only model.

A larger input lowers the share by a few points on Greenland halibut and by more on UruDendro4, where the drop is not significant.
At $448\times448$ pixels the share on UruDendro4 is $\HrQFourFourEightUd\%\iv{\HrQLoFourFourEightUd}{\HrQHiFourFourEightUd}$, $\HrDqFourFourEightUd\iv{\HrDqLoFourFourEightUd}{\HrDqHiFourFourEightUd}$ percentage points below the share with both models trained at 224 (MAEs in \cref{tab:s-instances}).
On Greenland halibut, ResNet-18's MAE does not change significantly at 448 or 600 pixels, and the share falls to \HrQFourFourEightGr\% and \HrQSixHundredGr\%.

In MAE, the silhouette-only model trails the full-input model most on North Sea, by $\ValDTwinNo\iv{\ValDTwinLoNo}{\ValDTwinHiNo}$ years, and least on Greenland halibut, by $\ValDTwinGr\iv{\ValDTwinLoGr}{\ValDTwinHiGr}$ years, where it reaches \ValMaeTwinGr{} years against \ValMaeFrozenGr{} for ResNet-18 and \ValMaeConstGr{} for the median baseline.
Against the strongest baseline outside the input, the silhouette-only model exceeds native area on Greenland halibut, trails it on North Sea, is level with file area on Baltic cod and trails sampling height on UruDendro4 (\cref{tab:ladder}).
Within an age, the silhouette-only model falls behind ResNet-18 most on the smallest and largest otoliths on Greenland halibut and North Sea.
The thirds by area fraction are formed within each age with at least nine images and pooled over ages; on North Sea the outer thirds exceed the middle by $\StEndsNo\iv{\StEndsLoNo}{\StEndsHiNo}$ years (\cref{tab:s-numbers}), and on Baltic cod the thirds do not differ significantly.

\paragraph{Shape without size.}
A \emph{shape-only model}, which sees only the outline's shape, is trained on the silhouette of the size-standardised input (\cref{sec:s-training}): each mask is cropped to its box, scaled to a long edge of 896 pixels by nearest neighbour and centred on a black canvas, so two objects of the same shape and different sizes give the same input up to a one-pixel edge.
Trained with the silhouette-only model's recipe alongside the second retrained ResNet-18 instance (\cref{tab:s-instances}), it reaches the shares of \cref{tab:s-shape}.
Removing the size lowers the share significantly on Greenland halibut and North Sea and not significantly on Baltic cod, and on Greenland halibut the shape-only model still reaches more than half of the gain.
The share that remains probably comes from the outline's aspect ratio, which the crop keeps, and from the change in an otolith's shape as the fish grows.

\begin{table}[t]
\centering
\caption{\textbf{The outline's shape without its size keeps most of the silhouette-only model's share.} The shape-only model receives the silhouette cropped to the object and scaled to one size. MAE in years and $q$ against the second retrained ResNet-18 instance, trained alongside both models, with 95\% intervals over units; difference: shape-only model minus silhouette-only model, in percentage points.}
\label{tab:s-shape}
\scriptsize
\setlength{\tabcolsep}{2.4pt}
\resizebox{\linewidth}{!}{%
\begin{tabular}{@{}lccccccc@{}}
\toprule
 & \multicolumn{4}{c}{MAE} & \multicolumn{3}{c}{$q$ (\%)} \\
\cmidrule(lr){2-5}\cmidrule(l){6-8}
Benchmark & Median & ResNet-18 & Silhouette & Shape only & Silhouette & Shape only & Difference \\
\midrule
Greenland halibut & 3.50 & 1.39 & 1.63 & 2.20 & 88.7\,[87.3, 90.1] & 61.7\,[59.6, 63.7] & \ensuremath{-}27.0\,[\ensuremath{-}29.3, \ensuremath{-}24.8] \\
North Sea & 2.23 & 0.52 & 1.36 & 1.56 & 51.2\,[45.8, 56.2] & 39.0\,[33.6, 44.2] & \ensuremath{-}12.2\,[\ensuremath{-}17.0, \ensuremath{-}7.4] \\
Baltic cod & 1.26 & 0.45 & 0.75 & 0.93 & 62.8\,[46.7, 81.2] & 41.1\,[16.3, 60.5] & \ensuremath{-}21.7\,[\ensuremath{-}56.0, 1.5] \\
\bottomrule
\end{tabular}
}

\end{table}

\paragraph{The interior without the outline.}
ResNet-18 trained on the shape-free input of Sec.~\ref{sec:shapefree} reaches about the whole gain on each of the four benchmarks it is built for (\cref{tab:s-on}).
That input keeps the size-at-age bias: it is $\OnAbGr\iv{\OnAbGrLo}{\OnAbGrHi}$ years on Greenland halibut, against \OnAbAGr{} for the second retrained ResNet-18 instance on the original images, probably because a larger otolith is shrunk more to fit the circle and its rings look finer.
On UruDendro4 its MAE is \OnMaeUd{} rings against \OnMaeAUd, and its response to removed rings before subtracting the sham control, \OnGamma{} against \OnGammaA, a difference of $\OnDGamma\iv{\OnDGammaLo}{\OnDGammaHi}$.

\begin{table}[t]
\centering
\caption{\textbf{Interior and outline each carry age: the shape-free input reaches about the whole gain, and its share and the silhouette-only model's add up to more than the whole.} Both shares are taken against the second retrained ResNet-18 instance on the original images (\cref{tab:s-instances}); against the benchmark models of \cref{tab:ladder}, the silhouette-only model's share on Greenland halibut is \ValQTwinGr\% instead of \AugQNoaugGr\%.}
\label{tab:s-on}
\scriptsize
\setlength{\tabcolsep}{3pt}
\resizebox{\linewidth}{!}{%
\begin{tabular}{@{}lccccccc@{}}
\toprule
 & \multicolumn{4}{c}{MAE} & \multicolumn{3}{c}{$q$ (\%)} \\
\cmidrule(lr){2-5}\cmidrule(l){6-8}
Benchmark & median & full & shape-free & silhouette & shape-free & silhouette & sum \\
\midrule
Greenland halibut & 3.50 & 1.39 & 1.52 & 1.63 & 94.0 & 88.7 & 182.7 \\
North Sea & 2.23 & 0.52 & 0.58 & 1.36 & 96.9 & 51.2 & 148.1 \\
Baltic cod & 1.26 & 0.45 & 0.40 & 0.75 & 105.9 & 62.8 & 168.8 \\
UruDendro4 & 1.67 & 0.79 & 0.67 & 1.09 & 113.9 & 66.4 & 180.3 \\
\bottomrule
\end{tabular}
}

\end{table}

\section{A species or a year held out of training}
\label{sec:s-shift}

\begin{table*}[t]
\centering
\caption{\textbf{Held out of training, saithe raises the silhouette-only model's MAE by more than a year and ResNet-18's by a fraction of that.}
One North Sea species or one Greenland halibut year is held out. MAE in years of the models that saw every species or year (out-of-fold predictions) and of the models trained without the held-out part, on the same images; $\Delta$MAE with a 95\% interval over recorded groups or fish; signed error: mean of prediction minus age on the held-out part; ratio: that signed error over native area's, given only where native area's mean signed error exceeds 0.3 years in absolute value.
DINOv2 with the low-learning-rate recipe; seed 13 throughout.}
\label{tab:s-shift}
\scriptsize
\setlength{\tabcolsep}{3.5pt}
\begin{tabular}{@{}llccccc@{}}
\toprule
Held out (test / train images) & Method & MAE, all seen & MAE, held out & $\Delta$MAE & Signed error & Ratio to native area \\
\midrule
\multicolumn{7}{@{}l}{\emph{North Sea, one species held out}} \\
Saithe (351 / 244); native area +1.39 & ResNet-18 & 0.48 & 0.64 & 0.15\,[0.11, 0.20] & \ensuremath{-}0.03 & \ensuremath{-}0.02\,[\ensuremath{-}0.09, 0.04] \\
 & Silhouette only & 1.33 & 2.56 & 1.23\,[1.06, 1.39] & +2.22 & 1.60\,[1.47, 1.73] \\
 & DINOv2 & 0.46 & 0.63 & 0.18\,[0.12, 0.24] & \ensuremath{-}0.12 & \ensuremath{-}0.08\,[\ensuremath{-}0.16, \ensuremath{-}0.02] \\
Whiting (37 / 495); native area \ensuremath{-}1.85 & ResNet-18 & 0.74 & 0.76 & 0.01\,[\ensuremath{-}0.15, 0.18] & \ensuremath{-}0.54 & 0.29\,[0.17, 0.39] \\
 & Silhouette only & 1.40 & 1.33 & \ensuremath{-}0.07\,[\ensuremath{-}0.25, 0.10] & \ensuremath{-}1.01 & 0.54\,[0.38, 0.67] \\
 & DINOv2 & 0.57 & 0.61 & 0.04\,[\ensuremath{-}0.09, 0.16] & \ensuremath{-}0.26 & 0.14\,[0.01, 0.26] \\
Cod (194 / 370); native area +0.07 & ResNet-18 & 0.52 & 0.73 & 0.22\,[0.13, 0.30] & +0.25 & -- \\
 & Silhouette only & 1.24 & 1.51 & 0.27\,[0.14, 0.40] & \ensuremath{-}0.87 & -- \\
 & DINOv2 & 0.49 & 0.65 & 0.16\,[0.09, 0.22] & +0.04 & -- \\
Haddock (78 / 460); native area \ensuremath{-}1.30 & ResNet-18 & 0.62 & 0.84 & 0.22\,[0.11, 0.34] & \ensuremath{-}0.57 & 0.44\,[0.32, 0.60] \\
 & Silhouette only & 1.75 & 1.82 & 0.08\,[\ensuremath{-}0.11, 0.26] & \ensuremath{-}0.43 & 0.33\,[\ensuremath{-}0.06, 0.57] \\
 & DINOv2 & 0.47 & 0.48 & 0.01\,[\ensuremath{-}0.07, 0.09] & +0.02 & \ensuremath{-}0.02\,[\ensuremath{-}0.15, 0.07] \\
\midrule
\multicolumn{7}{@{}l}{\emph{Greenland halibut, one year held out}} \\
2006 (957 / 6,305); native area +0.67 & ResNet-18 & 0.94 & 1.59 & 0.65\,[0.57, 0.73] & \ensuremath{-}1.36 & \ensuremath{-}2.03\,[\ensuremath{-}2.99, \ensuremath{-}1.48] \\
 & Silhouette only & 1.14 & 1.72 & 0.59\,[0.47, 0.71] & \ensuremath{-}0.38 & \ensuremath{-}0.57\,[\ensuremath{-}1.16, \ensuremath{-}0.23] \\
2017 (399 / 6,766); native area \ensuremath{-}0.62 & ResNet-18 & 1.67 & 1.70 & 0.03\,[\ensuremath{-}0.05, 0.11] & \ensuremath{-}0.59 & 0.95\,[0.73, 1.27] \\
 & Silhouette only & 1.77 & 1.77 & 0.004\,[\ensuremath{-}0.05, 0.06] & \ensuremath{-}0.47 & 0.76\,[0.48, 0.96] \\
\bottomrule
\end{tabular}

\end{table*}

Held out of training, saithe raises the silhouette-only model's MAE by more than a year and ResNet-18's by a fraction of that, and the silhouette-only model then overestimates saithe's age by more than native area does, while ResNet-18's mean signed error stays near zero (\cref{tab:s-shift}).
Each North Sea species of the authors' species map is held out in turn: the models train on the other three species, validate on the training groups in the test part of the first fold, and predict every image of the held-out species.
The scores with every species seen are the out-of-fold predictions of the same images by the second retrained ResNet-18 instance and its silhouette-only model and by the low-learning-rate DINOv2 (\cref{tab:s-instances}).
Native area is fitted on the training part by the rule of the hand-crafted baselines.
Holding out saithe leaves \ShiftTrainSaithe{} training images, whose mean age, \ShiftAgeTrainSaithe{} years, is two years below saithe's \ShiftAgeTestSaithe.
On cod, where native area has no mean bias, ResNet-18 overestimates age by \ShiftOverMOneCod{} years, and the MAE of ResNet-18 and DINOv2 rises by \ShiftDMOneCod{} and \ShiftDDinoCod.
On haddock, ResNet-18's signed error is \ShiftRMOneHaddock{} times native area's; on the \ShiftTestWhiting{} whiting images no method's MAE changes significantly.

Of the two held-out Greenland halibut years, only 2006, which also removes an age range from training, raises the MAE.
Images of 2006 or of 2017, the first and last years, are held out in the same way, with fish as units.
Fish of 2006 are \ShiftYrAgeTest{} years old on average against \ShiftYrAgeTrain{} in the other years, so holding out 2006 also removes most young fish from training: ResNet-18 then underestimates their age while native area overestimates it, and its MAE rises by about two thirds of a year.
Holding out 2017, whose ages match those of the other years, leaves the MAE of ResNet-18 and of the silhouette-only model unchanged within their intervals (\cref{tab:s-shift}).

Applied to the other release's cod, the silhouette-only model's MAE rises more than ResNet-18's in both directions, and its signed error follows the area-fraction baseline fitted on the source release.
Cod are compared across the two releases with the same models: the five North Sea fold models predict all \XcodImagesNb{} Baltic images and the seven Baltic fold models the \XcodImagesBn{} North Sea cod, each image taking the mean over the fold models, against the out-of-fold predictions of the same images within their own release.
From North Sea to Baltic, the silhouette-only model's MAE rises by \XcodTwinNb{} years and ResNet-18's by \XcodMOneNb, a difference of $\XcodTwinMOneNb\iv{\XcodTwinMOneLoNb}{\XcodTwinMOneHiNb}$ over the ten sources; from Baltic to North Sea they rise by \XcodTwinBn{} and \XcodMOneBn, a difference of $\XcodTwinMOneBn\iv{\XcodTwinMOneLoBn}{\XcodTwinMOneHiBn}$ over recorded groups.
DINOv2 rises about as much as ResNet-18 in both directions.
The silhouette-only model's mean signed error, \XcodSeTwinNb{} and \XcodSeTwinBn{} years, has the sign of the area-fraction baseline fitted on the source release.

\section{File dimensions}
\label{sec:s-file}

\begin{figure}[t]
\centering
\includegraphics[width=\linewidth]{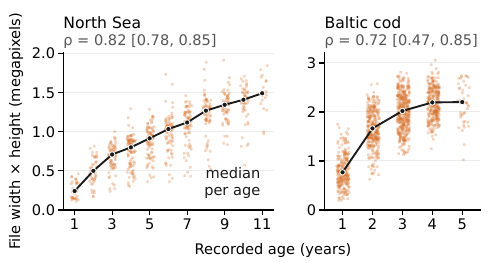}
\caption{\textbf{In the North Sea and Baltic releases, older fish come with larger image files.}
Each point is one released image, jittered horizontally, and the black line joins the median file area of each recorded age.
$\rho$ is the Spearman correlation of file area with age, with a 95\% interval over groups (North Sea) or sources (Baltic cod).}
\label{fig:s-filesize}
\end{figure}

In the North Sea and Baltic releases, the file dimensions of Sec.~\ref{sec:file} grow with recorded age (\cref{fig:s-filesize}).
Every image we use from these releases is the released file, neither cropped nor resized.
Native area reaches more than the area fraction on these two releases because the area fraction divides the mask's area by the frame's, which tracks the otolith.
Across the ten Baltic sources, DINOv2 and the ViT-B/16 probe are level with the file-area baseline: they differ from it by $\FileDBaDino\iv{\FileDLoBaDino}{\FileDHiBaDino}$ and $\FileDBaPOne\iv{\FileDLoBaPOne}{\FileDHiBaPOne}$ years.
On Baltic cod native area adds nothing to file area: adding it changes the file-area baseline's MAE by $\FdNatAddBa\iv{\FdNatAddLoBa}{\FdNatAddHiBa}$ years, against $\FdNatAddNo\iv{\FdNatAddLoNo}{\FdNatAddHiNo}$ on North Sea.

\section{Occluding the interior}
\label{sec:s-p1r}

Occluding the interior with its mean colour gives every North Sea model and ResNet-18 on Greenland halibut an MAE above the median baseline's, while DINOv2 on Greenland halibut keeps $\ValRhoFlatGrDinoRe\%\iv{\ValRhoFlatLoGrDinoRe}{\ValRhoFlatHiGrDinoRe}$ of its gain.
The share kept is $q$ of the occluded model against the same model on the original images, negative for an MAE above the median baseline's: from \ValRhoFlatNoMin{} to \ValRhoFlatNoMax\% for the \ValRhoFlatNoN{} North Sea methods, significantly negative for \ValRhoFlatNoSig{} of them, and \ValRhoFlatGrMOneRe\% for ResNet-18 on Greenland halibut.
The occluded models are the benchmark models of all five methods on North Sea and Baltic cod and of ResNet-18 and ViT-B/16 on UruDendro4, ResNet-18 and the original-recipe DINOv2 retrained on Greenland halibut, the two further DINOv2 recipes on UruDendro4, and DINOv2 retrained with three seeds on UruDendro (\cref{tab:s-instances}).
On UruDendro, occlusion raises DINOv2's MAE from \ValuMaeOrig{} to \ValuMaeFlat{} rings, against \ValMaeConstUe{} for the median baseline.
On Baltic cod the DINOv2 probe keeps $\ValRhoFlatBaPTwo\%\iv{\ValRhoFlatLoBaPTwo}{\ValRhoFlatHiBaPTwo}$, and the other four methods \ValRhoFlatBaMin{} to \ValRhoFlatBaMax\%, each with an interval that includes zero.
On UruDendro4 the DINOv2 trained with the minimum training length keeps $\ValRhoFlatUdPcOne\%\iv{\ValRhoFlatLoUdPcOne}{\ValRhoFlatHiUdPcOne}$, and ResNet-18, ViT-B/16 and the low-learning-rate DINOv2 fall below the median baseline.

\begin{table*}[t]
\centering
\caption{\textbf{Occluding the object interior returns UruDendro models to the median baseline and leaves Greenland halibut models more than half of their gain.}
DINOv2 models trained with a separate recipe on group-disjoint splits; a run is one split and seed.
Median, Original and Occluded are MAEs (years for otoliths, rings for trees) averaged over runs.
$q$ after occlusion: the share of the gain on the original images that remains, in percent; median and range over runs with a positive denominator.
Each Baltic test fold holds one source, so its intervals are not estimable.}
\label{tab:s-p1r}
\scriptsize
\setlength{\tabcolsep}{4pt}
\begin{tabular}{@{}lccccccc@{}}
\toprule
Dataset & Runs & Test units per run & Median & Original & Occluded & $q$ after occlusion (\%), median [min, max] & $\le0$ denominators \\
\midrule
Greenland halibut, seed 13 & 1 & 708 & 3.48 & 1.58 & 2.29 & 62.6 & 0 \\
Greenland halibut, seed 37 & 1 & 708 & 3.48 & 1.52 & 2.37 & 56.4 & 0 \\
Greenland halibut, seed 101 & 1 & 708 & 3.48 & 1.60 & 2.43 & 55.6 & 0 \\
North Sea & 15 & 83 & 2.16 & 0.59 & 2.75 & \ensuremath{-}26.6 [\ensuremath{-}115.8, 2.8] & 0 \\
Baltic cod & 15 & 1 & 1.06 & 0.75 & 1.64 & \ensuremath{-}39.0 [\ensuremath{-}533.4, 70.8] & 4 \\
UruDendro & 15 & 2--6 & 3.78 & 1.14 & 3.79 & 4.7 [\ensuremath{-}257.6, 35.8] & 0 \\
\bottomrule
\end{tabular}

\end{table*}

The same occlusion on separately trained DINOv2 models returns UruDendro to the median baseline and leaves Greenland halibut more than half of its gain (\cref{tab:s-p1r}).
These are DINOv2 regressors trained with a separate recipe on group-disjoint splits, one split with three seeds on Greenland halibut and five splits with three seeds each on the other datasets, \SupPrImages{} test predictions in \SupPrCells{} runs.
Here the median baseline is the training-split median.
On UruDendro the occluded MAE averaged over runs equals the median baseline's.
On Greenland halibut, where the three seeds share one split, each seed keeps more than half of its gain.
On North Sea, the occluded MAE is above the median baseline's in all but one of the \SupPrNoPos{} runs.
On Baltic cod, \SupPrBaNonPos{} of \SupPrBaCells{} original models have a higher MAE than the median baseline, and the share is negative in \SupPrBaNeg{} of the other \SupPrBaPos.

\section{Cue conflict}
\label{sec:s-cue}

\begin{table*}[t]
\centering
\caption{\textbf{In the cue conflict, the otolith that gives the outline takes most of the weight in the prediction on Greenland halibut, less than half between otoliths of the same size, and almost none on North Sea.}
The interior of otolith A is warped into the outline of otolith B. Least-squares weights of A's and B's ages in the prediction, B's share of their sum with a 95\% interval from 20,000 draws of fish or recorded groups, in which a pair counts as often as both its otoliths' units are drawn, the weight of B's age in the control that warps A into its own outline, and B's share in a fit on the predictions for A and B instead of their ages.
Matched size: native mask areas within 5\%. DINOv2 with the low-learning-rate recipe. $^*$\CueBaSameSourceN{} of the \CueBaPairs{} Baltic cod pairs lie within one of \CueBaSources{} sources, and resampling sources leaves the fit on ages without a usable interval.}
\label{tab:s-cue}
\scriptsize
\setlength{\tabcolsep}{3pt}
\begin{tabular}{@{}lllrccccc@{}}
\toprule
Pairs & Benchmark & Model & $n$ & $w_\text{in}$ & $w_\text{out}$ & Outline share (\%) & Control $w_\text{out}$ & Share from predictions (\%) \\
\midrule
Any size & Greenland halibut & ResNet-18 & 1,500 & 0.19 & 0.64 & 77.3\,[72.3, 82.6] & 0.01\,[\ensuremath{-}0.03, 0.04] & 77.0\,[73.1, 80.8] \\
 &  & DINOv2 & 1,500 & 0.17 & 0.54 & 76.3\,[71.8, 81.0] & 0.01\,[\ensuremath{-}0.03, 0.04] & 75.8\,[72.5, 79.2] \\
 & North Sea & ResNet-18 & 655 & 0.79 & 0.01 & 1.8\,[\ensuremath{-}3.6, 6.3] & \ensuremath{-}0.02\,[\ensuremath{-}0.05, 0.01] & 4.1\,[0.7, 7.3] \\
\midrule
Matched size & Greenland halibut & ResNet-18 & 1,500 & 0.51 & 0.39 & 43.1\,[36.4, 49.9] & 0.13\,[0.09, 0.18] & 46.9\,[37.0, 57.3] \\
 &  & DINOv2 & 1,500 & 0.47 & 0.35 & 42.9\,[36.2, 50.3] & 0.13\,[0.08, 0.18] & 46.5\,[36.0, 57.7] \\
 & North Sea & ResNet-18 & 238 & 0.82 & 0.02 & 2.4\,[\ensuremath{-}5.5, 9.4] & 0.03\,[\ensuremath{-}0.02, 0.09] & \ensuremath{-}1.5\,[\ensuremath{-}7.3, 3.7] \\
\midrule
Any size & Baltic cod & ResNet-18 & 206 & 0.38 & \ensuremath{-}0.16 & \ensuremath{-}74.3$^*$ & \ensuremath{-}0.27\,[\ensuremath{-}0.43, \ensuremath{-}0.06] & 7.8\,[\ensuremath{-}7.6, 20.4] \\
\bottomrule
\end{tabular}

\end{table*}

In the cue conflict of Sec.~\ref{sec:follow}, the age of the otolith that gives the outline takes about three quarters of the weight in the predictions of ResNet-18 and the low-learning-rate DINOv2 on Greenland halibut and almost none in ResNet-18's on North Sea (\cref{tab:s-cue}).
The interior of a test otolith A is warped along rays from its centre into the outline of a test otolith B of the same fold, at least three years apart in age and from another fish or recorded group (\CuePairsGr{} pairs on Greenland halibut, \CuePairsNo{} on North Sea); each fold's second retrained ResNet-18 instance (\cref{tab:s-instances}) predicts the result.
A least-squares fit of the prediction on both ages gives each age a weight, and the outline's share is B's weight over the sum of the two.
In the control, which warps A into its own outline, B's age receives almost no weight.

The warp also scales A's ring spacing to B's size, so the outline's share includes B's size.
Pairing only otoliths whose native mask areas differ by at most 5\% (\CueEqPairsGr{} pairs on Greenland halibut, \CueEqPairsNo{} on North Sea) keeps the ring spacing nearly unchanged, so that B enters through the shape of its outline and its background.
The outline's share then falls by $\CueEqDropGr\iv{\CueEqDropLoGr}{\CueEqDropHiGr}$ percentage points for ResNet-18 and $\CueEqDropDinoGr\iv{\CueEqDropLoDinoGr}{\CueEqDropHiDinoGr}$ for DINOv2 on Greenland halibut, with both pair sets weighted by the same draws, and is \CueEqShareNo\% on North Sea.
Between otoliths of the same size, B's age also predicts A's size, so the control already gives B's age a weight of \CueEqCtrlWoutGr{} (a share of \CueEqCtrlShareGr\%), and the fit on the two otoliths' own predictions gives about the same share as the fit on their ages (\cref{tab:s-cue}).
Matching B's size thus lowers the outline's share by \CueEqDropGr{} points, and \CueEqShareGr\% remains against the control's \CueEqCtrlShareGr\%; this remainder goes with the shape of B's outline, its background and the uneven stretch of the warp.

Over pairs of any size the outline keeps most of the weight at every input size, less at the larger inputs, and between otoliths of the same size less than half, significantly so at 448 and 600 pixels.
With ResNet-18 trained at $448\times448$ and $600\times600$ pixels and, for comparison, at $224\times224$ with the same setup (\cref{tab:s-instances}), the outline's share on the same pairs falls from \CueResShareTwoTwoFour\% at 224 to \CueResShareSixHundred\% at 600, and between otoliths of the same size from \CueResEqShareTwoTwoFour\% to \CueResEqShareSixHundred\%.

On Baltic cod the fit on predictions shows ResNet-18 responding mainly to the interior, as on North Sea (\cref{tab:s-cue}).
The fit on ages is unusable there: the \CueBaPairs{} pairs, \CueBaSameSource\% of them within one collection source, carry only ages 1, 2, 4 and 5, the gap of at least three years makes the two ages correlate at \CueBaAgeCorr{}, and the control receives a negative weight.

\section{Ring removal}
\label{sec:s-remove}

Ring removal and the sham warp are geometric edits of the photograph.
In a disc with $n$ annotated rings, removal takes out rings $a+1$ to $a+j$, with $a=\lfloor(n-j)/2\rfloor$, by stretching the band between ring $a+j$ and ring $n$ over the band between ring $a$ and ring $n$; the sham warp stretches the inner half of the same band by the same factor.
The annotated ring boundaries, sampled at 3,600 angles around the pith, give on each ray the radii of rings $a$, $a+j$ and $n$; each pixel between ring $a$ and ring $n$ takes, by bilinear interpolation, the colour at the radius that a piecewise-linear radial map assigns to it, and every other pixel is copied unchanged.
At test the label is kept, and changes are measured from the identity edit, which passes each disc through the same resampling without moving any pixel; only the paired training of \cref{sec:s-training} lowers the label of a disc with removed rings.

Ring removal uses the discs whose outermost annotated ring has at least 99\% of its points within 5 pixels of the disc's mask, \VfAdmitUd{} of 102 on UruDendro4 and \VfAdmitUe{} of 64 on UruDendro, and of these the main set keeps the discs whose remaining count stays within the training labels of their fold.
UruDendro releases no pith, and the centroid of the innermost ring takes its place; on UruDendro4 this centroid lies a median of \VfPithProxy{} innermost-ring radii from the released pith.
Removing four rings stretches the band by a median factor of \VfStretchUd{} on UruDendro4 and \VfStretchUe{} on UruDendro (median over rays per disc, then over discs).
On UruDendro4 the sham warp compresses the outer half of the band by the same factor, and at $j=4$ CS-TRD loses \VfDropFourUdCs{} rings under removal and \VfShamFourUdCs{} under the sham warp, so the ring edits are evaluated on UruDendro (Sec.~\ref{sec:known}).
At the $224\times224$ input CS-TRD misses many rings: its MAE on the unmodified discs rises from \CsTwoMaeNative{} to \CsTwoMaeTwo{} rings on the \VfImgUd{} UruDendro4 discs of the main set and from \CsTwoBMaeNative{} to \CsTwoBMaeTwo{} on UruDendro.

DINOv2 responds far less to inner removal, which leaves the outer band unchanged, than to removal and insertion, while CS-TRD follows insertion and inner removal.
Inner removal stretches the band from the innermost annotated ring to ring $a$ outward to ring $a+j$, so rings $a+1$ to $a+j$ disappear and everything outside ring $a+j$ is unchanged.
Insertion fills the band from ring $a$ to ring $n$ with a copy of the band from ring $a$ to ring $a+j$ followed by the band from ring $a$ to ring $n$, compressed, so rings $a+1$ to $a+j$ appear twice.
Each has a sham warp with the same factor that keeps every ring, and $\gamma$ for insertion is the slope on $+j$.
On the \CfxGateDiscs{} discs that pass the annotation check, CS-TRD's $\gamma$ at native resolution is $\CfxGateIn\iv{\CfxGateInLo}{\CfxGateInHi}$ for inner removal and $\CfxGateIns\iv{\CfxGateInsLo}{\CfxGateInsHi}$ for insertion, both above zero.
The main set keeps the edited count within the fold's training labels, so insertion falls mostly on the younger plantation and removal on the older; DINOv2's response to inner removal is below its response to insertion in each plantation (\CfxInAF{} against \CfxInsAF{} on the older, \CfxInAL{} against \CfxInsAL{} on the younger).

The bias-only model responds to removal and insertion as DINOv2 does and to inner removal slightly less.
It is DINOv2 trained with the recipe, seeds and folds of the DINOv2 of Sec.~\ref{sec:remove}, with the training and validation labels replaced by the median label of the disc's plantation among the training and validation discs of its fold.
Every disc receives a prediction nearer its own plantation's median than the other's, and its MAE on the true labels is \PlMae{} rings, against \UeSourceMae{} for the plantation baseline.
Its $\gamma$ minus that of DINOv2 is $\PlDGc\iv{\PlDGcLo}{\PlDGcHi}$ under removal, $\CfxInsPD\iv{\CfxInsPDLo}{\CfxInsPDHi}$ under insertion and $\CfxInPD\iv{\CfxInPDLo}{\CfxInPDHi}$ under inner removal; at $j=4$ on the older plantation the sham warp lowers its prediction by \PlShamFour{} rings.
On the older plantation alone, the bias-only model's $\gamma$ under removal is \PlFGcP{} against DINOv2's \PlFGcA, both averaged over three seeds, higher by $\PlFDGc\iv{\PlFDGcLo}{\PlFDGcHi}$.

Within each UruDendro plantation, DINOv2's predictions on unmodified discs follow the label weakly (Pearson correlation \UeCorrF{} and \UeCorrL): DINOv2 responds to four removed rings but barely separates natural discs one or two rings apart.
DINOv2 trained with the low-learning-rate recipe (\cref{tab:s-instances}), with an MAE of \DinoLowMaeUe{} rings against \ValMaeRetrainUe, responds the same way on the same discs: its $\gamma$ differs from the three-seed DINOv2's by $\LowDGc\iv{\LowDGcLo}{\LowDGcHi}$, and within each plantation its predictions correlate with the label at \LowCorrF{} and \LowCorrL.
On the younger plantation, where four rings cannot be removed within the training labels, the sham warp itself raises the prediction by \UeLShamFourAll{} rings at $j=4$, averaged over all \UeLImagesAll{} of its discs that pass the annotation check.

\section{Synthetic positive and negative controls}
\label{sec:s-synth}

\begin{table*}[t]
\centering
\caption{\textbf{On synthetic discs the tests recognise a model that tracks the ring count, also when the disc grows with it.}
ResNet-18 and its silhouette-only model on \SynTest{} test discs per set; IND: disc size independent of the count; COR: disc size grows with the count.
$q$: share of the full-input model's MAE gain over the training median that the silhouette-only model reaches; $\beta$: size sensitivity in rings for a disc that looks 10\% larger; $\gamma$: response to removal, insertion and inner removal after the sham control; 95\% intervals over test discs. --: not trained at $448{\times}448$.}
\label{tab:s-synth}
\scriptsize
\setlength{\tabcolsep}{3.5pt}
\begin{tabular}{@{}llccccccccc@{}}
\toprule
 & & \multicolumn{3}{c}{MAE (rings)} & & \multicolumn{4}{c}{Full-input model} & Silhouette \\
\cmidrule(lr){3-5}\cmidrule(lr){7-10}
Discs & Input & Full & Silhouette & Median & $q$ (\%) & $\beta$ & $\gamma$, removal & $\gamma$, insertion & $\gamma$, inner & $\beta$ \\
\midrule
IND & $224{\times}224$ & 0.19 & 4.22 & 4.23 & 0.1\,{\tiny[\ensuremath{-}0.2, 0.4]} & \ensuremath{-}0.06 & 0.91\,{\tiny[0.90, 0.92]} & 0.90\,{\tiny[0.88, 0.92]} & 1.01\,{\tiny[1.01, 1.02]} & 0.08 \\
COR & $224{\times}224$ & 0.15 & 1.55 & 4.12 & 64.8\,{\tiny[62.8, 66.7]} & 0.11 & 0.86\,{\tiny[0.85, 0.87]} & 0.93\,{\tiny[0.92, 0.94]} & 1.00\,{\tiny[0.99, 1.00]} & 2.31 \\
IND & $448{\times}448$ & 0.09 & -- & -- & -- & 0.02 & 1.00\,{\tiny[0.99, 1.01]} & 0.93\,{\tiny[0.92, 0.94]} & 1.01\,{\tiny[1.01, 1.01]} & -- \\
COR & $448{\times}448$ & 0.08 & -- & -- & -- & 0.03 & 1.00\,{\tiny[1.00, 1.01]} & 0.89\,{\tiny[0.88, 0.90]} & 1.01\,{\tiny[1.00, 1.01]} & -- \\
\bottomrule
\end{tabular}

\end{table*}

On synthetic tree discs whose label is their ring count, the tests of Secs.~\ref{sec:twin}--\ref{sec:scale} separate the positive control, a ResNet-18 that tracks the ring count, from the negative control, its silhouette-only model, also when the disc grows with its count (\cref{tab:s-synth}).
ResNet-18 with its training recipe and its silhouette-only model are trained on these discs.
Each disc, on a $1024{\times}1024$ black canvas, has 8 to 24 rings that narrow outward, each bright in early wood and dark in late wood, a wavy outline, low-frequency and pixel noise, up to two radial cracks and random brightness and contrast; the generator is deterministic and records every ring boundary, so the edits of Sec.~\ref{sec:known} apply unchanged.
In the IND set the disc radius is drawn independently of the count, so only the rings carry it; in the COR set the radius grows with the count, as an otolith or a trunk grows with age.
Each set has \SynTrain{} training, \SynVal{} validation and \SynTest{} test discs, one split and seed 13, and the full-input model is also trained at $448{\times}448$.
The rescale pads the shrunk disc with black; removal, insertion and inner removal use $j\in\{1,2,4\}$ with their sham controls and keep the edited count within 8 to 24; intervals resample test discs (20,000 draws).

On IND the full-input model tracks the count: its silhouette-only model reaches none of its gain, and the full-input model barely responds to size and follows all three edits almost one for one.
On COR the silhouette-only model reaches about two thirds of the gain and responds to size, with $\gamma$ below 0.01 for every edit, while the full-input model still tracks the count, as both full-input models do at $448{\times}448$.
The silhouette-only model's share thus measures how much of the gain the outline offers, and the edits measure what the full-input model takes from the image.

\section{The rescale}
\label{sec:s-rescale}

\begin{figure}[t]
\centering
\includegraphics[width=\linewidth]{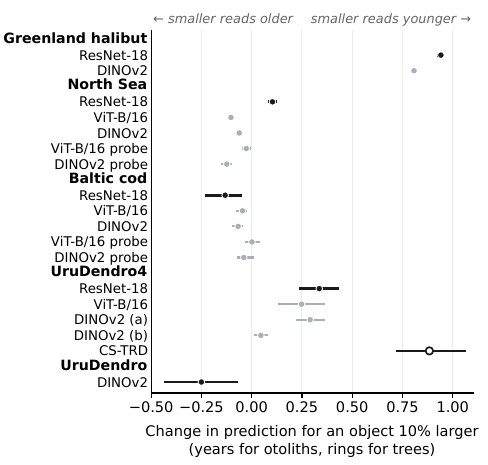}
\caption{\textbf{Shrinking the object moves the predictions, and methods with nearly the same MAE move in opposite directions.}
Each row is one method on one benchmark: the mean change in prediction for an object that looks 10\% larger, with a 95\% cluster-bootstrap interval, from rescaled test images with every ring and label unchanged.
Black: the full-input model (ResNet-18; DINOv2 on UruDendro, mean over three seeds); grey: the other learned methods; open circle: CS-TRD on the same rescaled discs.
DINOv2 (a) and (b) are DINOv2 trained with the minimum training length and with the low-learning-rate recipe on UruDendro4 (\cref{sec:s-contract}).}
\label{fig:s-scale}
\end{figure}

On Greenland halibut a 10\% shrink keeps an otolith within the sizes of its recorded age, and a 20\% shrink takes it to their small end.
Within each age with at least 20 images, the 90th percentile of the area fraction is \SrGrRatioFrac{} times the 10th (median over ages, weighted by images), and an otolith of the age's median area fraction, shrunk to 90\% and 80\% of its size, lies at the \SrGrFracNine{} and \SrGrFracEight{} percentile of its age.
On North Sea and Baltic cod, whose images are cropped to the otolith, the area fraction varies less within an age, \SrNoRatioFrac{} and \SrBaRatioFrac{} times, than native area does, \SrNoRatioNat{} and \SrBaRatioNat{} times, and a 10\% shrink already moves the median otolith to the \SrNoFracNine{} and \SrBaFracNine{} percentile of its age and a 20\% shrink below nearly every image of its age.

The size sensitivity $\beta$ of Sec.~\ref{sec:scale} (\cref{fig:s-scale}) changes little with how the shrunk image is rendered.
Shrinking in one resampling step instead of two changes $\beta$ by at most \RenderPadScaleMax{} years or rings.
A native round trip, down to the reduced resolution and back at native size, gives a size sensitivity of at most \RenderRoundtripMax{} in absolute value.
Filling the whole background with the border colour at every $s$, so that the padded margin leaves no edge, changes $\beta$ by at most \RenderBgMax{} years or rings, and every significantly positive $\beta$ stays significantly positive.
Enlarging the Greenland halibut otolith by 25\% moves ResNet-18's predictions by $+\ScaleShiftGrMOneUp\iv{\ScaleShiftLoGrMOneUp}{\ScaleShiftHiGrMOneUp}$ years on the \ScaleUpNGr{} images whose otolith stays in frame, and the original-recipe DINOv2's by $\ScaleShiftGrDinoEight$ and $+\ScaleShiftGrDinoUp$ years under the 20\% shrink and the enlargement.
On all 102 UruDendro4 discs, CS-TRD's $\beta$ is $\CstrdSlopeB\iv{\CstrdSlopeLoB}{\CstrdSlopeHiB}$ rings at a full-size MAE of \CstrdMaeB{} rings.

On Greenland halibut, occluding the interior removes about four fifths of ResNet-18's size sensitivity, from \GrPadMOne{} to $\GrFlatPadMOne\iv{\GrFlatPadLoMOne}{\GrFlatPadHiMOne}$ years, and about half of the low-learning-rate DINOv2's, from \GrPadDino{} to $\GrFlatPadDino\iv{\GrFlatPadLoDino}{\GrFlatPadHiDino}$, while the round trip at the $224\times224$ input alone gives ResNet-18 $\beta_\text{rt}=\GrRtMOne$ and DINOv2 $\GrRtDino$.
In \RtNegSizeBelow{} of the \RtNegN{} negative size sensitivities of \cref{tab:s-negcells}, the part left after the resolution round trip, $\beta-\beta_\text{rt}$ with $\beta$ from the one-step rendering, is below zero, and with the interior occluded by its mean colour at every $s$, \ScaleNegKept{} stay significantly negative.
DINOv2's size sensitivity on UruDendro of $\ValuScale\iv{\ValuLoScale}{\ValuHiScale}$ rings becomes $\ValuFlatPad\iv{\ValuLoFlatPad}{\ValuHiFlatPad}$ with the interior occluded, and the round trip at the same apparent size lowers its predictions, $\beta_\text{rt}=\ValuRtTwo\iv{\ValuLoRtTwo}{\ValuHiRtTwo}$.

\begin{table}[t]
\centering
\caption{\textbf{Five of the eight negative size sensitivities are no longer significantly negative once the interior is occluded.} Size sensitivity $\beta$ (label units for a 10\% larger-looking object) with 95\% cluster-bootstrap intervals, on the original images and with the interior occluded by its mean colour at every $s$. Bold: a negative size sensitivity that stays significant.}
\label{tab:s-negcells}
\scriptsize
\resizebox{\linewidth}{!}{%
\begin{tabular}{@{}llcc@{}}
\toprule
Benchmark & Method & $\beta$ & $\beta$, interior occluded \\
\midrule
Baltic cod & DINOv2 & \ensuremath{-}0.07\,[\ensuremath{-}0.09, \ensuremath{-}0.05] & \ensuremath{-}0.03\,[\ensuremath{-}0.06, 0.01] \\
Baltic cod & ResNet-18 & \ensuremath{-}0.13\,[\ensuremath{-}0.22, \ensuremath{-}0.05] & \textbf{\ensuremath{-}0.08\,[\ensuremath{-}0.14, \ensuremath{-}0.03]} \\
Baltic cod & ViT-B/16 & \ensuremath{-}0.05\,[\ensuremath{-}0.07, \ensuremath{-}0.03] & \ensuremath{-}0.03\,[\ensuremath{-}0.07, 0.03] \\
North Sea & DINOv2 & \ensuremath{-}0.06\,[\ensuremath{-}0.07, \ensuremath{-}0.05] & \textbf{\ensuremath{-}0.01\,[\ensuremath{-}0.02, \ensuremath{-}0.001]} \\
North Sea & ViT-B/16 & \ensuremath{-}0.10\,[\ensuremath{-}0.11, \ensuremath{-}0.09] & \ensuremath{-}0.01\,[\ensuremath{-}0.02, 0.002] \\
North Sea & ViT-B/16 probe & \ensuremath{-}0.03\,[\ensuremath{-}0.04, \ensuremath{-}0.01] & 0.08\,[0.05, 0.11] \\
North Sea & DINOv2 probe & \ensuremath{-}0.12\,[\ensuremath{-}0.15, \ensuremath{-}0.10] & \textbf{\ensuremath{-}0.20\,[\ensuremath{-}0.23, \ensuremath{-}0.17]} \\
UruDendro & DINOv2 & \ensuremath{-}0.25\,[\ensuremath{-}0.43, \ensuremath{-}0.07] & 0.02\,[\ensuremath{-}0.03, 0.06] \\
\bottomrule
\end{tabular}
}

\end{table}

\section{Method pairs under the rescale}
\label{sec:s-reversal}

\begin{table}[t]
\centering
\caption{\textbf{A 20\% smaller otolith lowers DINOv2's MAE relative to ResNet-18's in all six pairings on Greenland halibut, and reverses their order under the original recipe.}
DINOv2 minus ResNet-18 in MAE (years) on the same \DtGrImages{} images, at full size, with the otolith 20\% smaller, and the change between the two.
DINOv2: original recipe with seeds 13 and 37, and the low-learning-rate (LR) recipe with seed 13; ResNet-18: the first and second retrained instances (\cref{tab:s-instances}).}
\label{tab:s-reversal}
\scriptsize
\setlength{\tabcolsep}{3pt}
\resizebox{\linewidth}{!}{%
\begin{tabular}{@{}llccc@{}}
\toprule
DINOv2 & ResNet-18 & $s=1$ & $s=0.8$ & change \\
\midrule
seed 13 & first & $\DtGrThirteenValOne\iv{\DtGrThirteenValOneLo}{\DtGrThirteenValOneHi}$ & $\DtGrThirteenValEight\iv{\DtGrThirteenValEightLo}{\DtGrThirteenValEightHi}$ & $\DtGrThirteenValInt\iv{\DtGrThirteenValIntLo}{\DtGrThirteenValIntHi}$ \\
seed 13 & second & $\DtGrThirteenAugOne\iv{\DtGrThirteenAugOneLo}{\DtGrThirteenAugOneHi}$ & $\DtGrThirteenAugEight\iv{\DtGrThirteenAugEightLo}{\DtGrThirteenAugEightHi}$ & $\DtGrThirteenAugInt\iv{\DtGrThirteenAugIntLo}{\DtGrThirteenAugIntHi}$ \\
seed 37 & first & $\DtGrSevenValOne\iv{\DtGrSevenValOneLo}{\DtGrSevenValOneHi}$ & $\DtGrSevenValEight\iv{\DtGrSevenValEightLo}{\DtGrSevenValEightHi}$ & $\DtGrSevenValInt\iv{\DtGrSevenValIntLo}{\DtGrSevenValIntHi}$ \\
seed 37 & second & $\DtGrSevenAugOne\iv{\DtGrSevenAugOneLo}{\DtGrSevenAugOneHi}$ & $\DtGrSevenAugEight\iv{\DtGrSevenAugEightLo}{\DtGrSevenAugEightHi}$ & $\DtGrSevenAugInt\iv{\DtGrSevenAugIntLo}{\DtGrSevenAugIntHi}$ \\
low LR & first & $\LrrRowValOne\iv{\LrrRowValOneLo}{\LrrRowValOneHi}$ & $\LrrRowValEight\iv{\LrrRowValEightLo}{\LrrRowValEightHi}$ & $\LrrRowValInt\iv{\LrrRowValIntLo}{\LrrRowValIntHi}$ \\
low LR & second & $\LrrRowAugOne\iv{\LrrRowAugOneLo}{\LrrRowAugOneHi}$ & $\LrrRowAugEight\iv{\LrrRowAugEightLo}{\LrrRowAugEightHi}$ & $\LrrRowAugInt\iv{\LrrRowAugIntLo}{\LrrRowAugIntHi}$ \\
\bottomrule
\end{tabular}}

\end{table}

On Greenland halibut, a 20\% smaller otolith lowers DINOv2's MAE relative to ResNet-18's in all six pairings (\cref{tab:s-reversal}): DINOv2 minus ResNet-18 falls by \DtGrIntMin{} to \DtGrIntMax{} years, and under the original recipe the order reverses with both ResNet-18.
The low-learning-rate DINOv2 matches both ResNet-18 at full size and is better at 80\%.
The two DINOv2 instances differ in MAE at full size by $\DtGrMaeDiff\iv{\DtGrMaeDiffLo}{\DtGrMaeDiffHi}$ years and have size sensitivities of \DtGrBetaThirteen{} and \DtGrBetaSeven{} years, against \DtGrBetaMVal{} and \DtGrBetaMAug{} for the two ResNet-18.
The 20\% shrink also separates ResNet-18 from ViT-B/16 on North Sea: ResNet-18 minus ViT-B/16 in MAE goes from $\ScaleNoMOneMFiveOne\iv{\ScaleNoMOneMFiveLoOne}{\ScaleNoMOneMFiveHiOne}$ years at full size to $\ScaleNoMOneMFiveEight\iv{\ScaleNoMOneMFiveLoEight}{\ScaleNoMOneMFiveHiEight}$ at 80\%.

\paragraph{Three seeds.}
\label{sec:s-seeds}
Over three seeds of every learned method on the otolith benchmarks, the counts of Secs.~\ref{sec:scalepairs} and~\ref{sec:resolution} move by at most two pairs.
ViT-B/16 and the low-learning-rate DINOv2 are retrained with seeds 37 and 101, ResNet-18 enters with the retrained seeds of \cref{tab:s-instances}, and the probes do not depend on the seed.
With seeds 13, 37 and 101, \SeedsChThirteen, \SeedsChThirtySeven{} and \SeedsChOneOhOne{} of the \SeedsPairs{} otolith method pairs change their MAE difference significantly when the object is 10 or 20\% smaller, none reverses its order, and \SeedsSame{} pairs give the same result with all three seeds.
On Greenland halibut, DINOv2 minus ResNet-18 changes at 80\% by $\SeedsGrThirteen\iv{\SeedsGrLoThirteen}{\SeedsGrHiThirteen}$, $\SeedsGrThirtySeven\iv{\SeedsGrLoThirtySeven}{\SeedsGrHiThirtySeven}$ and $\SeedsGrOneOhOne\iv{\SeedsGrLoOneOhOne}{\SeedsGrHiOneOhOne}$ years.
On Baltic cod, \SeedsBaImgThirteen, \SeedsBaImgThirtySeven{} and \SeedsBaImgOneOhOne{} of the \ResPairsBa{} method differences are significant when images are resampled and \SeedsBaSrcThirteen, \SeedsBaSrcThirtySeven{} and \SeedsBaSrcOneOhOne{} when sources are, \HolmBaUnit{} after a Holm correction with every seed; \SeedsBaSameImg{} and \SeedsBaSameSrc{} of the \ResPairsBa{} pairs give the same result with all three seeds.
The six UruDendro4 pairs have one trained instance per method.

\section{Size strata, units and label versions}
\label{sec:s-strata}

\begin{figure}[t]
\centering
\includegraphics[width=\linewidth]{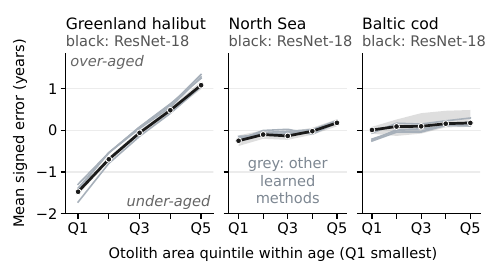}
\caption{\textbf{Among Greenland halibut otoliths of the same recorded age, the learned methods' signed error rises with otolith size.}
Within each recorded age with at least ten images, test images are split into five equal groups by native otolith area, from the smallest (Q1) to the largest (Q5).
Each point is the mean signed error (prediction minus recorded age) of one group, each age weighted by its share of these images.
Black: the full-input model, with a 95\% cluster-bootstrap band; grey: the other four learned methods.}
\label{fig:s-sizebias}
\end{figure}

Among Greenland halibut otoliths of one recorded age, every learned method's signed error rises from the smallest to the largest fifth by native area (\cref{fig:s-sizebias}), the size-at-age bias of \cref{tab:s-notation}, which Sec.~\ref{sec:strata} discusses.
Within each recorded age with at least ten images, the test images are split into five equal groups by native area, and each age is weighted by its share of the images in these ages.
On Greenland halibut the two ages with fewer than ten images (\AbExclGr{} images) are left out, and intervals use the \AbValidGr{} of \AbDraws{} draws in which every age is represented in both the smallest and the largest fifth; fifths of age-centred area pooled over ages give a size-at-age bias of \AthreeMinGr--\AthreeMaxGr{} years.
The radial counters' size-at-age biases there have intervals $[\AbGrLoTOne, \AbGrHiTOne]$ (T1) and $[\AbGrLoTTwo, \AbGrHiTTwo]$ (T2).

Scored by size within age, the rankings change little.
One score takes the largest of a method's three MAEs over area-fraction thirds, formed within each age with at least nine images and averaged with the same age weights.
Under it \WgRev{} of the \WgPairs{} method pairs on the four benchmarks reverses: ResNet-18 and DINOv2 on Greenland halibut differ significantly with opposite signs under this score and under the MAE.
The two rankings agree with Kendall's $\tau\ge\WgTauMin$.
Scored only on the \HsShareMin--\HsShareMax\% of test images whose age the silhouette-only model misses after rounding, each learned method's MAE skill score against the median baseline changes by \HsDgMin{} to \HsDgMax, none of the \HsPairs{} method pairs reverses, and the rankings agree with $\tau\ge\HsTauMin$.

The unit and the label version also change what a score states.
On Baltic cod, ViT-B/16 minus ResNet-18 in MAE is \AggPooled\iv{\AggLoPooled}{\AggHiPooled} years with images weighted equally and \AggMacro\iv{\AggLoMacro}{\AggHiMacro} years with sources weighted equally; their $\pm1$-year agreement is \PmPooledMOne\% and \PmPooledMFive\% under image weighting and \PmMacroMOne\% and \PmMacroMFive\% under source weighting.
On UruDendro, the number of ring boundaries annotated in the release differs from \LabChanged{} of the \LabTotal{} labels we score, by \LabAbsSum{} rings in total, and scoring the DINOv2 predictions of \cref{tab:ladder}, three seeds averaged, against these counts raises the MAE by \LabDeltaMae{} rings.

\section{Reading error and the size-at-age bias}
\label{sec:s-readerr}

A predictor that returns the true age shows ResNet-18's size-at-age bias once the recorded ages carry a reading error with a coefficient of variation of \LnCvNeeded\%, below the \LnCvAdv\% among advanced Greenland halibut readers~\cite{heggebakken2022smartdots}.
We simulate a predictor that returns the true age and score it against recorded ages that add to the true age a normal reading error whose standard deviation is $c$ times the true age, rounded and at least one year.
For each $c$, the distribution of true ages is deconvolved from the recorded-age counts of Greenland halibut by expectation maximisation, and the log native area at each true age is modelled as normal, with its mean and spread fitted to the observed mean and spread of log area at each recorded age.
Two hundred synthetic sets of the size of the benchmark are scored with the size-at-age bias of \cref{sec:s-strata}, at $c$ from 0 to 0.36.

The predictor's size-at-age bias is \SupLnBiasTen, \SupLnBiasFifteen{} and \SupLnBiasTwenty{} years at $c=0.10$, $0.15$ and $0.20$; linear interpolation between neighbouring grid values gives the $c$ at which it equals ResNet-18's.
Among all readers of the reading exchange~\cite{heggebakken2022smartdots}, the coefficient of variation is \LnCvAll\%.
Adding the reading error to the recorded ages directly, without the deconvolution, gives \SupLnPlugFifteen{} years at $c=0.15$.
Predicted ages tie size to age more tightly than recorded ages.
On Greenland halibut the within-age spread of size per predicted age is \SdRMinGr--\SdRMaxGr{} times that per recorded age for the learned methods and \SdRTwinGr{} for the silhouette-only model; errors unrelated to size widen it, by \SdRConstMin--\SdRConstMax{} times for the median baseline.
At $c=0.15$ the size spread per true age is \SupLnSpreadFifteen{} times that per recorded age.
Under ResNet-18's ages on Greenland halibut the slope of log area on age is \SdSlopeMOneGr{} times that under recorded ages, and on North Sea ResNet-18's spread ratio is $\SdRMOneNo\iv{\SdRMOneNoLo}{\SdRMOneNoHi}$.
The fit to the observed within-age means and spreads stays as close as without reading error up to $c=0.15$ and worsens beyond.

\section{Significant method differences under source resampling}
\label{sec:s-resolution}

\begin{figure}[t]
\centering
\includegraphics[width=\linewidth]{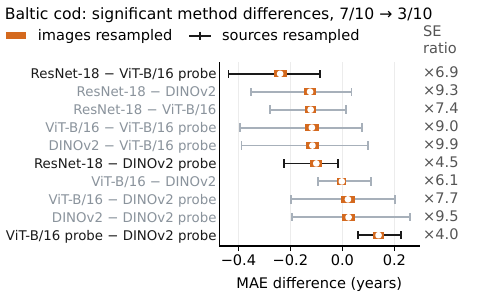}
\caption{\textbf{On Baltic cod, resampling the ten sources instead of the 1,155 images leaves \ResUnitBa{} of \ResPairsBa{} method differences significant instead of \ResImageBa.}
Each row is one method pair and its pooled MAE difference.
Thick orange bars: 95\% intervals from resampling images; thin lines: from resampling sources, black when the interval excludes zero.
The number on the right is the ratio of the source-level to the image-level standard error.}
\label{fig:s-resolution}
\end{figure}

\Cref{fig:s-resolution} shows each Baltic method pair behind the counts of Sec.~\ref{sec:resolution}; source-level standard errors are \SupResRatioMin{} to \SupResRatioMax{} times the image-level ones.
On North Sea and Greenland halibut, \ResUnitNo{} of \ResPairsNo{} and \ResUnitGr{} of \ResPairsGr{} method differences are significant whether images or units are resampled, and on UruDendro4 resampling trees instead of discs raises the method pairs with a significant difference from \ResImageUd/\ResPairsUd{} to \ResUnitUd/\ResPairsUd.

Every Baltic test fold holds sources absent from its training folds, and the sources differ in how large their otoliths look.
Within each age, the mean log area fraction at the network input of the seven sources with at least 20 images lies \SupBsOffMin{} to \SupBsOffMax{} from the mean over all sources.
Across these sources, the mean age-centred signed error rises with this offset for both area baselines, ViT-B/16, DINOv2, both probes and T2, whose 95\% intervals over 20,000 draws of the seven sources lie above zero; for ResNet-18, T1 and the silhouette-only model the intervals include zero.
The slope is $\SupBsMOne\iv{\SupBsMOneLo}{\SupBsMOneHi}$ years per unit of log area for ResNet-18, $\SupBsFrac\iv{\SupBsFracLo}{\SupBsFracHi}$ for the area-fraction baseline and $\SupBsFile\iv{\SupBsFileLo}{\SupBsFileHi}$ for the file-area baseline.

\section{Agreement between the two otoliths of one fish}
\label{sec:s-pairs}

\begin{table}[t]
\centering
\caption{\textbf{The two otoliths of one Greenland halibut receive predictions that differ by most of a year.}
\SupPairsN{} fish with both otoliths imaged (\SupPairsImages{} images); predictions of the main paper; intervals over fish.
Integer age: prediction rounded and clipped at 0. Percent agreement: share of fish whose two integer ages are equal. APE: average percent error between the two integer ages, $100\,|a-b|/(a+b)$ per fish~\cite{campana2001accuracy}; up to \SupPairApeExcl{} fish with both ages 0 are left out.}
\label{tab:s-pairs}
\scriptsize
\setlength{\tabcolsep}{2.5pt}
\resizebox{\linewidth}{!}{%
\begin{tabular}{@{}lcccc@{}}
\toprule
Method & MAE on paired fish & Mean absolute difference & Percent agreement (\%) & APE (\%) \\
\midrule
ResNet-18 & 1.41{\scriptsize\,[1.37, 1.44]} & 0.85{\scriptsize\,[0.83, 0.87]} & 37.6{\scriptsize\,[36.1, 39.1]} & 4.7{\scriptsize\,[4.4, 4.9]} \\
ViT-B/16 & 1.42{\scriptsize\,[1.38, 1.45]} & 0.79{\scriptsize\,[0.77, 0.82]} & 40.3{\scriptsize\,[38.9, 41.8]} & 4.1{\scriptsize\,[3.9, 4.2]} \\
DINOv2 & 1.38{\scriptsize\,[1.35, 1.42]} & 0.80{\scriptsize\,[0.78, 0.82]} & 40.3{\scriptsize\,[38.7, 41.8]} & 3.9{\scriptsize\,[3.8, 4.1]} \\
ViT-B/16 probe & 1.54{\scriptsize\,[1.51, 1.58]} & 1.12{\scriptsize\,[1.09, 1.15]} & 26.7{\scriptsize\,[25.4, 28.1]} & 6.5{\scriptsize\,[6.2, 6.7]} \\
DINOv2 probe & 1.53{\scriptsize\,[1.49, 1.56]} & 1.12{\scriptsize\,[1.09, 1.15]} & 28.7{\scriptsize\,[27.3, 30.1]} & 6.7{\scriptsize\,[6.4, 7.1]} \\
T1 & 8.10{\scriptsize\,[7.97, 8.23]} & 1.33{\scriptsize\,[1.29, 1.37]} & 29.3{\scriptsize\,[27.9, 30.7]} & 19.9{\scriptsize\,[19.4, 20.5]} \\
T2 & 6.46{\scriptsize\,[6.35, 6.57]} & 2.46{\scriptsize\,[2.39, 2.54]} & 14.6{\scriptsize\,[13.6, 15.7]} & 22.9{\scriptsize\,[22.3, 23.5]} \\
\bottomrule
\end{tabular}
}

\end{table}

The two otoliths of one Greenland halibut share one age label, yet on the \SupPairsN{} fish with both imaged the learned methods' two predictions differ by about a year, and their two integer ages agree for fewer than half of the fish (\cref{tab:s-pairs}).
On these fish ViT-B/16 matches ResNet-18 in MAE (ResNet-18 minus ViT-B/16: $\SupPairMae\iv{\SupPairMaeLo}{\SupPairMaeHi}$ years), but its two predictions lie $\SupPairDelta\iv{\SupPairDeltaLo}{\SupPairDeltaHi}$ years closer together.

\section{Survey coding}
\label{sec:s-survey}

\begin{table*}[t]
\centering
\caption{\textbf{Few of the \SurN{} core papers state the units or ring-free baselines that show what a score rests on.}
-- : not stated, or none.
Ring-free baseline: size = a predictor from the object's silhouette, size or shape.
Ravindran et al.\ and Zambrano-Su\'arez et al.\ state that one individual never appears on both sides of a split; $^*$the individual-level split of Moen et al.\ 2018 follows from the design, and $^\ddagger$its count follows from the reported numbers of paired and single otoliths.
Errors are stratified by age, source or readability, and by individual size in none of the papers.
Label reliability is measured on the paper's own labels, described as a review process, or cited from earlier work.
The task column gives the words the title and abstract use for what the method does; human readers: quant.\ = a measured human reading precision beside the model's, claim = parity or superiority stated without one.}
\label{tab:s-survey-main}
\scriptsize
\setlength{\tabcolsep}{2.2pt}
\resizebox{\textwidth}{!}{%
\begin{tabular}{@{}llllllllll@{}}
\toprule
Study & Split unit & Individuals & $>$1 image per & Ring-free & Errors & Test data & Label & Task named as & Human \\
 & & reported & individual & baseline & stratified by & in selection & reliability & (title, abstract) & readers \\
\midrule
\multicolumn{10}{@{}l}{\emph{Otolith}} \\
Moen et al. 2018~\cite{moen2018otolith} & individual$^*$ & 4,766$^\ddagger$ & yes & -- & age, other & yes & cited & reading, estim. & quant. \\
Moore et al. 2019~\cite{moore2019feasibility} & -- & -- & -- & -- & age, source & -- & -- & estim. & claim \\
Ordo\~nez et al. 2020~\cite{ordonez2020explaining} & image & -- & -- & size & age & -- & -- & estim. & -- \\
Politikos et al. 2021~\cite{politikos2021multitask} & image & -- & -- & -- & age & -- & review & reading, estim. & -- \\
Moore et al. 2021~\cite{moore2021hoki} & image & 1,068 + 520 & yes & size & age, source & no & review & estim. & -- \\
Martinsen et al.~\cite{martinsen2022age} & image & -- & -- & fish length & age, other & yes & cited & estim. & -- \\
Ordo\~nez et al. 2022~\cite{ordonez2022domain} & source & -- & yes, no & -- & age, source & -- & measured & reading, estim. & -- \\
Politikos et al. 2022~\cite{politikos2022deepotolith} & -- & -- & yes & -- & age, source, other & -- & cited & reading, estim. & -- \\
Moen et al. 2023~\cite{moen2023cod} & image & -- & yes & size & age & yes & -- & reading, estim. & quant. \\
Bojesen et al.~\cite{bojesen2024annotating} & -- & -- & -- & -- & age, readability & -- & measured & detect., count & claim \\
Ma et al.~\cite{ma2024bluefin} & image & 3,261 & no & -- & age & yes & review & reading, estim. & quant. \\
Cayetano et al. (detection)~\cite{cayetano2024fish} & image, source, other & -- & -- & -- & age, source, other & yes & review & reading, estim., detect., count & quant. \\
Cayetano et al. (platform)~\cite{cayetano2024interactive} & image & -- & -- & -- & age, source & -- & -- & reading & -- \\
Kone et al.~\cite{kone2024framework} & -- & -- & -- & -- & -- & -- & -- & estim., detect., count & claim \\
Zheng et al.~\cite{zheng2025wacvw} & image & -- & -- & metadata & age, source & -- & -- & reading, estim. & -- \\
You and Oh~\cite{you2026jackmackerel} & image & -- & no & -- & age & no & measured & estim. & quant. \\
T\"urko\u{g}lu et al.~\cite{turkoglu2026swin} & image & -- & -- & -- & age & no & measured & estim. & -- \\
\midrule
\multicolumn{10}{@{}l}{\emph{Tree ring}} \\
Fabija\'nska and Danek~\cite{fabijanska2018deepdendro} & image & -- & -- & -- & source & yes & -- & detect. & -- \\
Habite et al.~\cite{habite2021annual} & other & -- & yes & -- & other & -- & -- & estim., detect. & -- \\
Fabija\'nska and Cahalan~\cite{fabijanska2023resin} & image & 54 & yes & -- & source & -- & -- & detect. & claim \\
Ge et al.~\cite{ge2023dafnet} & image & 1 & yes & -- & -- & -- & -- & detect. & -- \\
Gillert et al. (INBD)~\cite{gillert2023inbd} & image, source & -- & -- & -- & source & yes & -- & detect. & -- \\
Kim et al.~\cite{kim2023boundary} & image & -- & yes & -- & source & -- & -- & detect. & -- \\
Pol\'a\v{c}ek et al.~\cite{polacek2023automation} & image, source & -- & -- & -- & other & yes, no & review & detect. & -- \\
Garc\'ia-Hidalgo et al.~\cite{garciahidalgo2024unetr} & image & -- & -- & -- & -- & -- & measured & detect. & claim \\
Wu et al.~\cite{wu2024hardwood} & -- & -- & yes & -- & source, readability & yes & -- & detect. & -- \\
Marichal et al. (DeepCS-TRD)~\cite{marichal2025deepcstrd} & image & -- & -- & -- & source & -- & review & detect. & -- \\
Marichal et al. (UruDendro4)~\cite{marichal2025urudendro4} & image, source & -- & yes & -- & source & yes & -- & detect. & -- \\
Katzenmaier et al.~\cite{katzenmaier2025roxasai} & image, external & -- & -- & -- & source, other & -- & review & detect. & -- \\
Wang et al.~\cite{wang2025yolo} & image & -- & yes & -- & readability & yes & -- & detect., count & claim \\
Marichal et al. (TRAS)~\cite{marichal2026tras} & external & -- & -- & -- & -- & -- & review & detect. & -- \\
Zambrano-Su\'arez et al.~\cite{zambranosuarez2026disturbed} & individual & 64 & yes & -- & source, other & yes & -- & detect. & -- \\
Ravindran et al.~\cite{ravindran2026softwoods} & image, individual & 70 & yes & -- & source, other & -- & -- & detect. & claim \\
\bottomrule
\end{tabular}
}

\end{table*}

\Cref{tab:s-survey-main} gives the coded table.
The core set was found through Google Scholar, Web of Science, arXiv and CVF Open Access, citation tracing, and an assisted literature search whose candidates were all checked against their full text; it holds \SurOto{} otolith and \SurTree{} tree-ring papers and closed on 20 October 2026.
Of the \SurHuman{} papers that compare the model with human readers, \SurHumanQuant{} do so beside a measured human reading precision and \SurHumanClaim{} by stating parity or superiority.
\SurGroupDesign{} papers split by individual, \SurNInd{} report or let one derive how many individuals they used, and test data enter model selection or tuning in \SurTune.
Errors are broken down by age in \SurAge{} papers, all on otoliths, and label reliability is measured on the paper's own labels in \SurRelMeasured{} papers and not reported in \SurRelNone.

\begin{table}[t]
\centering
\caption{\textbf{The two independent codings agree on about four in five entries.}
Cohen's $\kappa$ takes each distinct set of codes as one category.}
\label{tab:s-survey}
\footnotesize
\resizebox{\linewidth}{!}{%
\begin{tabular}{@{}lccc@{}}
\toprule
Field & Entries coded twice & Passes agree & Cohen's $\kappa$ \\
\midrule
Split unit & 33 & 17 & 0.20 \\
Individual-level split stated & 33 & 24 & 0.05 \\
Number of individuals & 33 & 30 & 0.64 \\
Several images per individual & 33 & 25 & 0.57 \\
Ring-free baseline & 33 & 32 & 0.89 \\
Error strata & 33 & 26 & 0.76 \\
Test data in selection & 20 & 16 & 0.66 \\
Label reliability & 33 & 26 & 0.72 \\
Task named as & 33 & 28 & 0.79 \\
Human readers & 33 & 26 & 0.58 \\
\midrule
All fields & 317 & 250 &  \\
\bottomrule
\end{tabular}
}

\end{table}

The survey table holds \SupSurCells{} entries, ten fields for each of \SurN{} papers.
Each paper was coded twice by AI coders (Claude and Codex), the second coding blind to the first, with a quote and page for every value; the two codings agree on about four in five entries (\cref{tab:s-survey}).
Six coding rules apply to every paper.
A value the paper does not state is coded as not reported, several splits or datasets in one paper receive several values, a count of images without a count of individuals leaves the number of individuals as not reported, and label reliability has four levels: measured on the paper's own labels, a described review process, cited from other work, or none.
A human-reader comparison counts as quantitative only when a measured human reading precision stands beside the model's, and a paper that uses its evaluation data for model selection is coded as tuning on test data.
The authors resolved every disagreement against the paper's text.

\section{The framework applied}
\label{sec:s-decisions}

\begin{table*}[t]
\centering
\caption{\textbf{Read with an item of the framework, the same predictions support a different statement.}
Each row gives the same predictions read without and with one item of the framework.
Intervals are 95\% cluster-bootstrap percentiles.}
\label{tab:s-decisions}
\footnotesize
\begin{tabular}{@{}p{0.13\linewidth}p{0.36\linewidth}p{0.38\linewidth}l@{}}
\toprule
Item & Score read without it & Score read with it & Sec. \\
\midrule
Label version & One UruDendro label set & The release's annotated ring count differs from \LabChanged/\LabTotal{} labels and raises the MAE of fixed predictions by \LabDeltaMae{} rings & \cref{sec:s-strata} \\
Network input & Native otolith area, outside the network input, reaches $q=\LadQNoNat\%$ on North Sea & The same area as a fraction of the frame, inside the network input, reaches $q=\LadQNoFrac\%$ & \cref{sec:ladder} \\
Ring-free baselines & DINOv2 reaches MAE \DinoMaeBa{} on Baltic cod, against \ConstMaeBa{} for the median baseline & The file-area baseline reaches \FileMaeBa; DINOv2 differs from it by \FileDBaDino\iv{\FileDLoBaDino}{\FileDHiBaDino} & \cref{sec:file} \\
Label-preserving rescale & On Greenland halibut, DINOv2 trained with the original recipe minus ResNet-18 is $+\ScaleGrDinoMOneOne\iv{\ScaleGrDinoMOneLoOne}{\ScaleGrDinoMOneHiOne}$ years & With the otolith 20\% smaller, it is $\ScaleGrDinoMOneEight\iv{\ScaleGrDinoMOneLoEight}{\ScaleGrDinoMOneHiEight}$ years & \cref{sec:scalepairs} \\
Independent unit & \ResImageBa/\ResPairsBa{} Baltic method pairs differ (image bootstrap) & \ResUnitBa/\ResPairsBa{} differ (source bootstrap) & \cref{sec:resolution} \\
Unit weighting & On Baltic cod with images weighted equally, ViT-B/16 minus ResNet-18 in MAE is \AggPooled\iv{\AggLoPooled}{\AggHiPooled} years; $\pm1$-year agreement \PmPooledMOne\% for ResNet-18, \PmPooledMFive\% for ViT-B/16 & With sources weighted equally, it is \AggMacro\iv{\AggLoMacro}{\AggHiMacro} years; $\pm1$-year agreement \PmMacroMOne\% for ResNet-18, \PmMacroMFive\% for ViT-B/16 & \cref{sec:s-strata} \\
\bottomrule
\end{tabular}

\end{table*}

\begin{table}[t]
\centering
\caption{\textbf{$\pm1$-year agreement of the methods of \cref{tab:protocol} is lowest on Greenland halibut and highest on Baltic cod.}
Percent of test images whose rounded prediction is within one year (otoliths) or ring (trees) of the label~\cite{campana2001accuracy}, on the predictions of \cref{tab:protocol}.
$^\dagger$Mean over three seeds.}
\label{tab:s-pm1}
\scriptsize
\setlength{\tabcolsep}{4pt}
\begin{tabular}{@{}lccccc@{}}
\toprule
Benchmark & ResNet-18 & ViT-B/16 & DINOv2 & \shortstack{ViT-B/16\\probe} & \shortstack{DINOv2\\probe} \\
\midrule
Greenland halibut & 63.8 & 63.0 & 63.4 & 58.1 & 58.5 \\
North Sea & 95.8 & 96.7 & 97.6 & 90.8 & 88.2 \\
Baltic cod & 99.0 & 99.0 & 99.2 & 97.9 & 99.0 \\
UruDendro4 & 84.3 & 86.3 & 74.5 & -- & -- \\
UruDendro$^\dagger$ & -- & -- & 69.8 & -- & -- \\
\bottomrule
\end{tabular}

\end{table}

Read with an item of the framework of Sec.~\ref{sec:protocolitems}, the same predictions support a different statement (\cref{tab:s-decisions}); \cref{tab:s-pm1} gives the $\pm1$-year agreement that fisheries age reading reports next to the MAE of \cref{tab:protocol}.
The supplementary code computes \cref{tab:ladder,tab:protocol} from the benchmark labels and per-image features, and applies the framework to a new method's predictions on the same folds and units.

\section{Changes to the input and to the training target}
\label{sec:s-training}

\begin{figure*}[t]
\centering
\IfFileExists{figures/figS_generative.pdf}{\includegraphics[width=\textwidth]{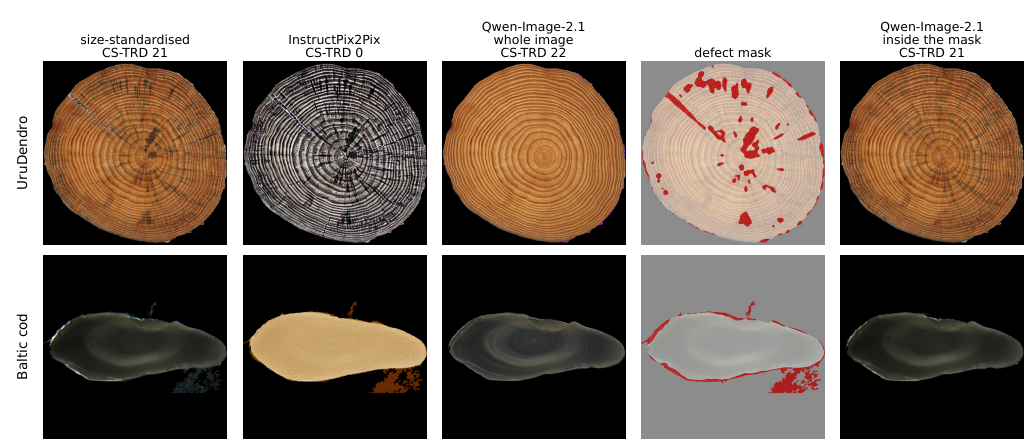}}{\fbox{\parbox[c][2.6in][c]{0.95\textwidth}{\centering \texttt{\detokenize{figS_generative}}}}}
\caption{\textbf{Generative editors asked to keep every ring and the outline: InstructPix2Pix and Qwen-Image-2.1's whole-image edit change the disc's ring count.} The size-standardised input, InstructPix2Pix's edit, Qwen-Image-2.1's whole-image edit, the defect mask and Qwen-Image-2.1's edit inside it, for a UruDendro disc (top) and an otolith (bottom), each the first by identifier among the images that all three edits were run on. Titles give CS-TRD's count on the disc.}
\label{fig:s-generative}
\end{figure*}

\paragraph{A larger input.}
A larger input lowers neither model's MAE on Greenland halibut at 448 or 600 pixels (\cref{sec:s-twin}) but lowers ResNet-18's size sensitivity.
It falls from \HrBetaFullTwoTwoFourGr{} years at 224 to \HrBetaFullSixHundredGr{} at 600, while its silhouette-only model's falls less, from \HrcBetaTwinTwoTwoFourGr{} to \HrBetaTwinSixHundredGr.
On UruDendro4, $448\times448$ pixels lower ResNet-18's MAE by $\HrDFullFourFourEightUd\iv{\HrDFullLoFourFourEightUd}{\HrDFullHiFourFourEightUd}$ rings but not its size sensitivity, which lies just above the range of five instances trained at 224.

\paragraph{Random-scale augmentation.}
Random-scale augmentation~\cite{moen2018otolith} shrinks each training object by a random factor between 0.6 and 1.
Trained as the second instance with and without it (\cref{tab:s-instances}), ResNet-18 on Greenland halibut has a size sensitivity of \AugBetaBGr{} years against \AugBetaAGr, at a cost of $\AugDMaeGr\iv{\AugDMaeLoGr}{\AugDMaeHiGr}$ years of MAE.
A silhouette-only model trained the same way still reaches $q=\AugQAugGr\%\iv{\AugQAugLoGr}{\AugQAugHiGr}$, against \AugQNoaugGr\% without augmentation.
On North Sea and Baltic cod the augmentation moves ResNet-18's $\beta$ to \AugBetaBNo{} and \AugBetaBBa{} years, so the negative size sensitivity on Baltic cod does not survive training on shrunk and padded otoliths; the silhouette-only model's $q$ falls from \AugQNoaugNo\% to \AugQAugNo\% on North Sea and does not change significantly on Baltic cod.
On UruDendro4 ResNet-18's $\beta$ falls from \AugBetaAUd{} to \AugBetaBUd{} rings, yet the augmented model still responds more to the sham warp than to removal: removing four rings lowers its predictions by \AcDropFourB{} rings and the sham warp by \AcShamFourB.
The augmented silhouette-only model did not train in \AugBadUd{} of its \AugFoldsUd{} folds, whose test MAE is at least \AugBadMae{} rings against at most \AugBadConst{} for the median baseline, so its share on UruDendro4 is not reported.

\paragraph{Weighting by the silhouette-only model's error.}
Weighting each training image by the silhouette-only model's error raises ResNet-18's error on the images that model misses by $\DbHGr\iv{\DbHGrLo}{\DbHGrHi}$ years on Greenland halibut and moves its size sensitivity from \DbBetaAGr{} to \DbBetaGr; on North Sea and Baltic cod neither that error nor the size-at-age bias changes significantly.

\paragraph{Size-standardised input.}
The size-standardised input (\cref{tab:s-notation}) removes apparent size and background from the input, as for the standardised images of \citet{ordonez2020explaining}.
Trained on it with its recipe, the full-input model's network reaches \RnQBa{} to \RnQUd\% of the MAE gain of the same network trained on the original images with the same setup (\cref{tab:s-instances}) on the five benchmarks; on Greenland halibut its MAE rises from \RnMaeAGr{} to \RnMaeRGr{} years, and its size-at-age bias is $\RnBiasRGr\iv{\RnBiasRGrLo}{\RnBiasRGrHi}$ years against \RnBiasAGr{} on the original images.
The input carries no apparent size, but a larger otolith is shrunk more to fit, so its rings look finer.
DINOv2 trained with the low-learning-rate recipe on the same inputs reaches \RnDinoQMin{} to \RnDinoQMax\% of the gain of DINOv2 trained the same way on the original images, on all five benchmarks.
On UruDendro, DINOv2 (seed 13) on the original images and on these inputs has $\gamma$ of \RnGammaCAUe{} and \RnGammaCRUe, a difference of $\RnGammaCDUe\iv{\RnGammaCDUeLo}{\RnGammaCDUeHi}$.

\paragraph{Radial cross-sections.}
A radial cross-section is read as a dendrochronologist reads a core.
From the centre used for the shape-free input on the otoliths, the released pith on UruDendro4 and the centre of the innermost ring on UruDendro, the native image is sampled along rays and unwrapped so that the rings run as horizontal lines.
The \emph{native strip} is a $10^\circ$ wedge sampled at native scale up to a length fixed per benchmark (the 99th percentile of the outer radius), the \emph{scaled strip} the same wedge with each ray scaled to the outline, and the \emph{unwrapped} input the whole object with each ray scaled to the outline.
Each image gives eight wedges, or eight shifts of the unwrapped input, at $45^\circ$ steps; training draws one of them per epoch in place of the rotation augmentation, and the prediction is the mean over the eight.
The full-input model of each benchmark is retrained on each input with its recipe, and a silhouette-only model is trained on the binary mask of the native strip, which holds only the strip's length (\cref{tab:s-strip}).

The unwrapped input keeps about the whole gain on all five benchmarks and the single strips most of it on the otolith benchmarks, while the native strip's silhouette-only model alone reaches more than half of it on Greenland halibut and Baltic cod (\cref{tab:s-strip}).
On UruDendro, where Sec.~\ref{sec:remove} reads ring removal, no radial input raises DINOv2's $\gamma$ over that on the original images (seed 13): the differences are $\StripDGcUeSOne\iv{\StripDGcLoUeSOne}{\StripDGcHiUeSOne}$, $\StripDGcUeSTwo\iv{\StripDGcLoUeSTwo}{\StripDGcHiUeSTwo}$ and $\StripDGcUeU\iv{\StripDGcLoUeU}{\StripDGcHiUeU}$ for the native strip, the scaled strip and the unwrapped input.
On UruDendro4, where the sham warp itself narrows the outer rings (\cref{sec:s-remove}), the scaled strip and the unwrapped input raise ResNet-18's $\gamma$ from \StripGcUdA{} to \StripGcUdSTwo{} and \StripGcUdU.
The radial inputs keep the size-at-age bias on Greenland halibut and raise it on North Sea by \StripBiasUpMinNo{} to \StripBiasUpMaxNo{} years (\cref{tab:s-strip}).
Under the rescale, applied to the native image before the cross-section is taken, the native strip keeps a size sensitivity of \StripBetaSOneGr{} years on Greenland halibut, against \StripBetaAGr{} on the original images and \StripBetaTwinGr{} for its silhouette-only model; the scaled strip and the unwrapped input scale each ray to the outline, so the rescale reaches them only as a lower resolution, and their size sensitivities are \StripBetaSTwoGr{} and \StripBetaUGr{} years.
With a North Sea species held out of training as in \cref{sec:s-shift}, the cross-section models' MAE on it rises by up to \StripShiftMax{} years, against \ShiftMOneMax{} for ResNet-18 on the original images.
In fold 4 of UruDendro4's six, every candidate of the scaled strip stopped after its first epoch, and the table keeps its test MAE of \StripFoldFailMae{} rings; on the \StripFoldXImages{} discs of the other five folds, the scaled strip has an MAE of \StripFoldXMae{} rings against \StripFoldXMaeA{} on the original images ($q=\StripFoldXQ\%$).

\begin{table*}[t]
\centering
\caption{\textbf{A radial cross-section as the network input keeps most of the gain on the otolith benchmarks, and none raises DINOv2's $\gamma$ on UruDendro.} $q$ against the full-input model retrained on the original images in the same recipe (the second retrained ResNet-18 instance, DINOv2 with seed 13 on UruDendro; \cref{tab:s-instances}), with 95\% intervals over units; native-strip silhouette: the silhouette-only model on the binary mask of the native strip. Right: size-at-age bias (years) on the otoliths and $\gamma$ on the trees, for the original images and each input. $^*$One fold failed to train (text).}
\label{tab:s-strip}
\scriptsize
\setlength{\tabcolsep}{3pt}
\begin{tabular}{@{}llccccl cccc@{}}
\toprule
 & & \multicolumn{4}{c}{$q$ (\%)} & & \multicolumn{4}{c}{Original images and radial inputs} \\
\cmidrule(lr){3-6}\cmidrule(l){8-11}
Benchmark & Model & Native strip & Scaled strip & Unwrapped & Native-strip silhouette & Quantity & Original & Native & Scaled & Unwrapped \\
\midrule
Greenland halibut & ResNet-18 & 85.7\,{\tiny[84.3, 87.1]} & 83.8\,{\tiny[82.3, 85.2]} & 94.8\,{\tiny[93.8, 95.9]} & 59.3\,{\tiny[57.2, 61.3]} & size-at-age bias & 2.71 & 2.60 & 2.61 & 2.56 \\
North Sea & ResNet-18 & 86.1\,{\tiny[83.4, 88.8]} & 81.8\,{\tiny[78.9, 84.6]} & 99.3\,{\tiny[97.1, 101.4]} & 29.4\,{\tiny[23.9, 34.8]} & size-at-age bias & 0.47 & 0.85 & 0.95 & 0.68 \\
Baltic cod & ResNet-18 & 60.3\,{\tiny[17.8, 79.5]} & 65.5\,{\tiny[35.4, 81.9]} & 94.5\,{\tiny[78.5, 118.0]} & 68.3\,{\tiny[55.8, 91.0]} & size-at-age bias & 0.08 & 0.19 & 0.24 & 0.29 \\
UruDendro4 & ResNet-18 & 63.4\,{\tiny[39.4, 91.0]} & \ensuremath{-}229.6\,{\tiny[\ensuremath{-}566.5, 30.1]}$^*$ & 110.8\,{\tiny[92.6, 135.2]} & \ensuremath{-}12.1\,{\tiny[\ensuremath{-}24.8, \ensuremath{-}0.3]} & $\gamma$ & \ensuremath{-}0.11 & \ensuremath{-}0.05 & 0.15 & 0.15 \\
UruDendro & DINOv2 & 32.7\,{\tiny[\ensuremath{-}13.6, 65.2]} & 88.7\,{\tiny[65.4, 103.6]} & 94.9\,{\tiny[79.7, 121.4]} & 1.3\,{\tiny[\ensuremath{-}97.5, 44.3]} & $\gamma$ & 0.75 & 0.08 & 0.59 & 0.60 \\
\bottomrule
\end{tabular}

\end{table*}

\paragraph{Generative cleaning.}
Generative editors asked to keep every ring and the outline change the ring count of the tree discs (\cref{fig:s-generative}).
Each editor received the size-standardised input with the instruction ``remove debris, scratches, glare and stains; keep every growth ring and the outline unchanged'' with one fixed setting, and its output was masked back to the object's outline.
InstructPix2Pix~\cite{brooks2023instructpix2pix} edited \GenIpImages{} images at $512\times512$ pixels; on the \GenIpDiscs{} tree discs among them, CS-TRD finds a different number of rings than on the unedited input for all but one, by up to \GenIpMax{} rings.
Qwen-Image-2.1, a later release of the model in~\cite{zhao2026qwenimage}, edited \GenQwImages{} of these images at up to 2,048 pixels.
CS-TRD's count changes on all but one of its \GenQwDiscs{} discs, by up to \GenQwMax{} rings, and the UruDendro discs come back as evenly spaced concentric rings without their cracks and marks.
On the otoliths, where the mean number of intensity peaks along eight rays from the centre measures texture rather than age, the edit changes it by \GenQwPeakMin{} to \GenQwPeakMax{} peaks per image on average.
Confined to a mask of defects that covers a median \GenLocDMin{} to \GenLocDMax\% of the object, the same model keeps CS-TRD's count within \GenLocMax{} rings on every disc, but inside the patches it draws texture that the photograph does not have, their edges leave visible seams, and many of the defects remain.

\paragraph{Training with ring edits.}
Training with pairs of tree discs edited by ring removal and by the sham warp at other positions, with $j\in\{1,2,3\}$ and the label lowered by $j$ for removal only, raises $\gamma$ on the edited test discs from \CfGcAUe{} to \CfGcCfUe{} for DINOv2 on UruDendro, each averaged over three seeds, and from \CfGcAUd{} to \CfGcCfUd{} for ResNet-18 at $448\times448$ on UruDendro4.
On UruDendro4 the sham warp costs CS-TRD as many rings as the removal (Sec.~\ref{sec:known}), so a model can raise $\gamma$ there by telling the two warps apart.
The test edits, on discs never seen in training, are of the same kind as the training edits but at the position of Sec.~\ref{sec:known} and with $j\in\{1,2,4\}$.
On UruDendro the paired-trained DINOv2 has three seeds per fold, as the DINOv2 of Sec.~\ref{sec:remove}, and two, seeds 13 and 101, in fold 4.
Compared seed by seed with that DINOv2 of the same seed, on the discs both predict, the rise is significant for \CfSeedSig{} of the three seeds, with differences of $\CfSeedDThirteen\iv{\CfSeedDLoThirteen}{\CfSeedDHiThirteen}$, $\CfSeedDThirtySeven\iv{\CfSeedDLoThirtySeven}{\CfSeedDHiThirtySeven}$ and $\CfSeedDOneOhOne\iv{\CfSeedDLoOneOhOne}{\CfSeedDHiOneOhOne}$ for seeds 13, 37 and 101 (seed 37 without fold 4).
On edits that training never used, the paired-trained model differs from that DINOv2 by $\CfxInD\iv{\CfxInDLo}{\CfxInDHi}$ under inner removal, mostly on the older plantation, and by $\CfxInsD\iv{\CfxInsDLo}{\CfxInsDHi}$ under insertion (\cref{sec:s-remove}).
The MAE on unedited discs does not change significantly; on UruDendro4 it stays \CfRefUd{} rings above that of the sampling height, and on UruDendro it is level with the plantation.
The correlation of prediction and label within a UruDendro plantation goes from \CfCorrA{} to \CfCorrCf.
Paired training also lowers ResNet-18's size sensitivity on UruDendro4 from \CfBetaAUd{} to \CfBetaCfUd{} rings, and to \CfsBetaUd{} with random-scale augmentation added.

\paragraph{Counting readers.}
The published Mask R-CNN and U-Net otolith readers of \citet{cayetano2024fish} read a larger-looking otolith as older on both releases.
We run them with the authors' code and weights on every North Sea and Baltic cod image under the rescale of Sec.~\ref{sec:scale}, with the centre of our otolith mask as the counting centre.
Their size sensitivity is \CayBetaNoMr{} and \CayBetaNoUn{} years on North Sea, about that of the second retrained ResNet-18 instance on the same images (\CayResBetaNo), and \CayBetaBaMr{} and \CayBetaBaUn{} on Baltic cod, where that ResNet-18's is \CayResBetaBa.
On the images outside the readers' training sets, their MAE is \CayMaeNoMr{} and \CayMaeNoUn{} years on North Sea, against \CayMaeResNo{} for that ResNet-18, and \CayMaeBaMr{} and \CayMaeBaUn{} on Baltic cod, against \CayMaeResBa.

\section{Sensitivity of the counts and of ring removal}
\label{sec:s-sensitivity}

\begin{table*}[p]
\centering
\caption{\textbf{Point estimates and intervals behind the summary statements of Section 4 of the main paper.}}
\label{tab:s-numbers}
\small
\begin{tabular}{@{}p{0.53\linewidth}p{0.44\linewidth}@{}}
\toprule
Quantity & Value [95\% interval] \\
\midrule
\multicolumn{2}{@{}l}{\emph{Secs.~\ref{sec:twin}--\ref{sec:follow}}} \\
Silhouette-only MAE below the strongest baseline on the network input: Greenland halibut, North Sea, Baltic cod (years) & $\TwinRefDGr\iv{\TwinRefDLoGr}{\TwinRefDHiGr}$, $\TwinRefDNo\iv{\TwinRefDLoNo}{\TwinRefDHiNo}$, $\TwinRefDBa\iv{\TwinRefDLoBa}{\TwinRefDHiBa}$ \\
\quad UruDendro4 (rings) & $\TwinRefDUd\iv{\TwinRefDLoUd}{\TwinRefDHiUd}$ \\
Silhouette-only model minus ResNet-18 in MAE by area-fraction third within age, Greenland halibut: smallest, largest (years) & \StSmallGr, \StLargeGr \\
\quad middle third & $\StMidGr\iv{\StMidLoGr}{\StMidHiGr}$ \\
\quad North Sea, outer thirds minus middle third & $\StEndsNo\iv{\StEndsLoNo}{\StEndsHiNo}$ \\
Low-learning-rate DINOv2 below the benchmark ResNet-18 of \cref{tab:protocol} in MAE, Greenland halibut (years) & $\StrLeadGr\iv{\StrLeadLoGr}{\StrLeadHiGr}$ \\
\quad its silhouette-only model's MAE (years) and share of its gain (\%) & \StrMaeTwinGr, $\StrQGr\iv{\StrQLoGr}{\StrQHiGr}$ \\
Bone age: MAE of the silhouette-only model, ResNet-18 and the median baseline (months) & \BoneMaeTwin, \BoneMaeFull, \BoneMaeConst \\
\quad silhouette-only model's share of ResNet-18's gain (\%) & $\BoneQTwin\iv{\BoneQTwinLo}{\BoneQTwinHi}$ \\
\quad DINOv2 with the low-learning-rate recipe and its silhouette-only model, MAE (months) & \StrBoneMae, \StrBoneMaeTwin \\
\midrule
\multicolumn{2}{@{}l}{\emph{Sec.~\ref{sec:file}}} \\
Spearman $\rho$ of file area with age: North Sea, Baltic cod & $\RhoNo\iv{\RhoLoNo}{\RhoHiNo}$, $\RhoBa\iv{\RhoLoBa}{\RhoHiBa}$ \\
\quad within each North Sea species & \NorthRhoMin{} to \NorthRhoMax \\
Change in MAE from adding log file area to log native area, least squares: North Sea, Baltic cod (years) & $\FdAddNo\iv{\FdAddLoNo}{\FdAddHiNo}$, $\FdAddBa\iv{\FdAddLoBa}{\FdAddHiBa}$ \\
RSNA file-area share (\%) & $\BoneQFile\iv{\BoneQFileLo}{\BoneQFileHi}$ \\
\midrule
\multicolumn{2}{@{}l}{\emph{Sec.~\ref{sec:remove}}} \\
CS-TRD's $\gamma$ on UruDendro4 at native resolution & $\VfGammaCUdCs\iv{\VfGammaCLoUdCs}{\VfGammaCHiUdCs}$ \\
\quad learned methods' $\gamma$ on UruDendro4 & \VfGammaCMinUd{} to \VfGammaCMaxUd \\
UruDendro, MAE within plantation: DINOv2 and the plantation's median, older; younger (rings) & \UeWithinFDino, \UeWithinFMed; \UeWithinLDino, \UeWithinLMed \\
CS-TRD's $\gamma$ on UruDendro at $224\times224$ & $\CsTwoBGammaC\iv{\CsTwoBGammaCLo}{\CsTwoBGammaCHi}$ \\
DINOv2's slope on removed rings without subtracting the sham warp's change, older plantation & $\UeFGamma\iv{\UeFGammaLo}{\UeFGammaHi}$ \\
Fall in CS-TRD's count at $j=4$ on UruDendro4: removal, sham warp (rings) & \VfDropFourUdCs, \VfShamFourUdCs \\
UruDendro, retrained DINOv2's MAE on the original and the occluded discs; median baseline (rings) & \ValuMaeOrig, \ValuMaeFlat; \ValMaeConstUe \\
DINOv2's $\gamma$ on the older plantation & $\UeFGammaC\iv{\UeFGammaCLo}{\UeFGammaCHi}$ \\
CS-TRD's $\gamma$ at native resolution on the \VfImgUe{} UruDendro discs of both plantations & $\VfGammaCUeCs\iv{\VfGammaCLoUeCs}{\VfGammaCHiUeCs}$ \\
\quad DINOv2's $\gamma$ on the same discs, mean of three seeds & $\VfGammaCUeDino\iv{\VfGammaCLoUeDino}{\VfGammaCHiUeDino}$ \\
Older plantation, fall in DINOv2's mean prediction at $j=4$: removal, sham warp (rings) & \UeFDropFour, \UeFShamFour \\
DINOv2's $\gamma$ under inner removal and under insertion & $\CfxInA\iv{\CfxInALo}{\CfxInAHi}$, $\CfxInsA\iv{\CfxInsALo}{\CfxInsAHi}$ \\
\quad CS-TRD's $\gamma$ under inner removal on the same discs & $\CfxInCs\iv{\CfxInCsLo}{\CfxInCsHi}$ \\
Bias-only model, both plantations: $\gamma$ under removal, insertion and inner removal; older plantation: fall in prediction at $j=4$ (rings) & $\PlGc\iv{\PlGcLo}{\PlGcHi}$, \CfxInsP, \CfxInP; \PlDropFour \\
\bottomrule
\end{tabular}

\end{table*}

\begin{table*}[tp]
\centering
\caption{\textbf{Point estimates and intervals behind the summary statements of Sections 5 and 6.2 of the main paper.}}
\label{tab:s-numbers5}
\small
\begin{tabular}{@{}p{0.53\linewidth}p{0.44\linewidth}@{}}
\toprule
Quantity & Value [95\% interval] \\
\midrule
\multicolumn{2}{@{}l}{\emph{Secs.~\ref{sec:scale} and \ref{sec:scalepairs}}} \\
Mean shift of the retrained ResNet-18 at a 20\% shrink, Greenland halibut (years) & $\ScaleShiftGrMOneEight\iv{\ScaleShiftLoGrMOneEight}{\ScaleShiftHiGrMOneEight}$ \\
North Sea: ResNet-18 minus ViT-B/16 in MAE (years) & $\ScaleNoMOneMFiveOne\iv{\ScaleNoMOneMFiveLoOne}{\ScaleNoMOneMFiveHiOne}$ \\
\quad $\beta$ of ResNet-18 and of ViT-B/16 (years) & $\ScaleBetaNoMOne\iv{\ScaleBetaLoNoMOne}{\ScaleBetaHiNoMOne}$, $\ScaleBetaNoMFive\iv{\ScaleBetaLoNoMFive}{\ScaleBetaHiNoMFive}$ \\
Fall in CS-TRD's count on UruDendro4 with the disc 20\% smaller (rings) & \CstrdLossEightB \\
$\beta_\text{rt}$ for the \RtPosN{} methods with a positive $\beta$: largest upper interval end & \RtPosMax \\
$\beta$ (one-step rendering) minus $\beta_\text{rt}$ for the methods with a positive $\beta$ & \RtPosSizeMin{} to \RtPosSizeMax \\
Method pairs whose MAE difference changes significantly at 90 or 80\% & \ScalePairsInter{} of \ScalePairs \\
Method pairs whose difference is significant at full size but not at 90 or 80\%, or the reverse & \ScalePairsSig \\
Greenland halibut MAE at full size and at 80\%: ResNet-18; DINOv2, original recipe (years) & \ValMaeRetrainGr, \ScaleMaeGrMOneEight; \ScaleMaeGrDinoOne, \ScaleMaeGrDinoEight \\
Original-recipe DINOv2 against the second retrained ResNet-18 instance: higher at full size, lower at 80\% (years) & \ScaleGrRepOne, \ScaleGrRepEight \\
Original-recipe DINOv2 with seed 37 against the first retrained ResNet-18 instance: above at full size, below at 80\% (years) & \DtGrSevenValOne, \DtGrSevenLeadEight \\
Change at 80\% of DINOv2 minus ResNet-18, low-learning-rate minus original recipe (years) & $\LrrRecipe\iv{\LrrRecipeLo}{\LrrRecipeHi}$ \\
Separately trained fold pairs (original-recipe DINOv2, ResNet-18) with DINOv2 higher at full size; lower at 80\% & \ScaleGrFolds{} of \ScaleGrFolds; \ScaleGrRevFolds{} of \ScaleGrFolds \\
\midrule
\multicolumn{2}{@{}l}{\emph{Sec.~\ref{sec:strata}}} \\
Size-at-age bias of the learned methods: Greenland halibut; North Sea; Baltic cod (years) & \AbMinGr--\AbMaxGr; \AbMinNo--\AbMaxNo; \AbMinBa--\AbMaxBa \\
ResNet-18 on Greenland halibut: MAE; mean signed error of the smallest and largest fifth (years) & \GrMOneMae; \AbGrMOneQOne, $+$\AbGrMOneQFive \\
Size-at-age bias of the radial counters T1, T2 (years) & \AbGrTOne, \AbGrTTwo \\
Size spread per predicted age over that per recorded age, learned methods & \SdRMinGr{} to \SdRMaxGr \\
\bottomrule
\end{tabular}

\end{table*}

Holm's correction within each family, applied to normal-approximation tests from the intervals, leaves significant \HolmCells{} of the \ScaleCells{} size sensitivities, \HolmPairs{} of \ScalePairs{} method pairs with a change under the rescale (\HolmPairTests{} tests), and \HolmBaImage{} and \HolmBaUnit{} of the \ResPairsBa{} Baltic method differences under image and source resampling.
On the older UruDendro plantation, leaving out any one of the \UeFTrees{} trees keeps $\gamma$ between \LotoGammaCMin{} and \LotoGammaCMax{} and the drop for four removed rings between \LotoDropMin{} and \LotoDropMax{} rings.
The delete-one-unit jackknife, with $t$ intervals on $G-1$ degrees of freedom for $G$ units~\cite{cameron2008bootstrap}, keeps every share and $\gamma$ that rests on few units above zero: silhouette-only share on Baltic cod $\JackBaQTwin\%\iv{\JackBaQTwinLo}{\JackBaQTwinHi}$ (10 sources), file width and height there $\JackBaQFile\%\iv{\JackBaQFileLo}{\JackBaQFileHi}$, silhouette-only share on UruDendro4 $\JackUdQTwin\%\iv{\JackUdQTwinLo}{\JackUdQTwinHi}$ (24 trees), $\gamma$ on the older UruDendro plantation $\JackFGammaC\iv{\JackFGammaCLo}{\JackFGammaCHi}$ (7 trees), and \JackBaPairs{} of \ResPairsBa{} Baltic method differences significant by source.
A wild cluster bootstrap-$t$ over the ten Baltic sources, with the null imposed~\cite{cameron2008bootstrap}, leaves \WildBaWebb{} of the \ResPairsBa{} differences significant with six-point weights~\cite{webb2023reworking} and \WildBaRad{} with all 1,024 sign patterns, none after a Holm correction.

\end{document}